\documentclass[11pt]{article}
\pdftrailerid{}

\usepackage[T1]{fontenc}
\usepackage{lmodern}
\usepackage{microtype}
\usepackage[margin=1in]{geometry}
\usepackage{amsmath,amssymb,amsthm,mathtools}
\usepackage{booktabs,array,tabularx,longtable}
\usepackage{xcolor}
\usepackage{tikz}
\usepackage{graphicx}
\usepackage[numbers,sort&compress]{natbib}
\usepackage{url}
\usepackage[hidelinks,pdfauthor={},
pdftitle={On Learning Rates and Convergence of Muon via Integral Quadratic Constraints}]{hyperref}
\usepackage[font=small,labelfont=bf,labelsep=period]{caption}

\definecolor{navy}{RGB}{29,61,104}
\definecolor{teal}{RGB}{23,109,103}
\definecolor{softgray}{RGB}{245,246,248}

\newtheorem{theorem}{Theorem}[section]
\newtheorem{proposition}[theorem]{Proposition}
\newtheorem{lemma}[theorem]{Lemma}
\newtheorem{corollary}[theorem]{Corollary}
\theoremstyle{definition}

\newtheorem{example}[theorem]{Example}
\theoremstyle{remark}

\newcommand{\ip}[2]{\langle #1,#2\rangle}
\newcommand{\norm}[1]{\lVert #1\rVert}
\newcommand{\nF}[1]{\lVert #1\rVert_{\!F}}
\newcommand{\nuc}[1]{\lVert #1\rVert_*}
\newcommand{\op}[1]{\lVert #1\rVert_{\rm op}}
\newcommand{\R}{\mathbb R}

\DeclareMathOperator{\tr}{tr}
\DeclareMathOperator{\rank}{rank}
\DeclareMathOperator{\diag}{diag}

\title{On Learning Rates and Convergence of Muon\\
via Integral Quadratic Constraints}
\author{Mohit Sinha}
\date{}

\begin{document}
\maketitle

\begin{abstract}
How large a step can Muon take when training a neural network? We study
two variants with Nesterov momentum ($0<\beta<1$) and five
Newton--Schulz iterations per update. For losses bounded below with
$L$-Lipschitz gradients, we bound the largest interval of constant
learning rates for which the gradient tends to zero from every starting
point with zero initial momentum. Accounting for the normalization
before the Newton--Schulz iterations strictly enlarges the interval
guaranteed by a sector bound. Yet for $\beta$ close to one, the iterates
can approach a regular polygonal orbit even at rates below the threshold
for local exponential stability on a quadratic of curvature $L$. At that
threshold, we use an integral quadratic constraint (IQC) on successive
gradients to prove local convergence for convex losses in this class
that attain their minimum and satisfy the Polyak--\L{}ojasiewicz
inequality. After $k$ Muon updates, the loss gap is $O(k^{-2})$, and a
scalar example attains this order.

In a transformer, rescaling the query and key matrices can rule out a
global Lipschitz bound on the gradient. How then should we choose the
learning rate? Our line search uses the loss and gradient at both ends
of a trial step to enforce an IQC that tracks how the gradient change
affects the error in the moving average. If the loss is bounded below
and its gradient is locally Lipschitz, the smallest gradient norm seen
so far tends to zero and every finite accumulation point is stationary,
even if the iterates are unbounded. For one bilinear classifier, every
sufficiently small constant rate admits initial weights from which the
gradient stays away from zero. From the same weights, however, the line
search drives the loss to its infimum when each step is tested
separately. To assess the cost of the search, we count the extra
gradient evaluations in full-batch training of a small transformer.
\end{abstract}

\section{Introduction}\label{ch:training}

A language model sees a prefix of a sentence and assigns probabilities to
the next token. If it gives the correct token too little probability,
backpropagation tells us how the loss would change under a small
perturbation of each weight. How should we turn these derivatives into
changes of the weight matrices? And how far can we trust their prediction
once all the layers move together?

For a prefix $t_i$ and next token $y_i$, let $z_X(t_i)$ be the vector
of logits. The components of $X$ are all the trainable parameters. Taking
the negative logarithm of the softmax probability gives the empirical
training problem
\begin{equation}\label{eq:train}
 \inf_X f(X),\qquad
 f(X)=\frac1n\sum_{i=1}^n\left[
       \log\sum_j\exp z_{X,j}(t_i)-z_{X,y_i}(t_i)\right].
\end{equation}
The sum over $j$ runs through the vocabulary. We write an infimum
because minimizing weights need not exist. Even for one observation
with logits $(a,0)$ and label $1$, the loss $\log(1+e^{-a})$ tends to
zero only as $a\to\infty$. Its derivative tends to zero as well.
Convergence of the gradient and convergence of the weights are different
questions from the outset.

\subsection{Steepest descent in the spectral norm}

Consider one of the layers, $h\mapsto Wh$. Write $G$ for the derivative
of the training loss with respect to $W$, with the other parameters
at their current values. If the layer changes by $\Delta W$, its output
changes by $\Delta W h$. A change in one token's query can alter which
other tokens it attends to. The gradient was computed with the old
attention weights. If we limit the change in the query, which
$\Delta W$ gives the largest predicted decrease in loss?

For a scalar weight the calculation is immediate. If $|h|\le1$, the
largest change in output is $|\Delta w|$. Subject to
$|\Delta w|\le\eta$, the smallest value of $g\Delta w$ occurs at
$-\eta\operatorname{sign}(g)$ for $g\ne0$. If $g=0$ we choose zero.
For a matrix the corresponding measure of output change is
\[
 \max_{\norm h_2\le1}\norm{\Delta W h}_2=\op{\Delta W}.
\]
This choice limits the action of the layer on every unit input. A bound
on the sum of the squared entries would pose a different problem.
Neither bound by itself guarantees a reduction in the full loss.

Use $\ip A B=\tr(A^\top B)$ and $\nF A^2=\ip A A$.
To minimize the linear approximation to the loss, solve
\begin{equation}\label{eq:oracle}
       \min_{\op{\Delta W}\le\eta}\ip G{\Delta W}.
\end{equation}
Write a reduced singular value decomposition
$G=\sum_{i=1}^r\sigma_i u_i v_i^\top$ with $\sigma_i>0$.
Since $u_i^\top\Delta Wv_i\ge-\eta$, the value in
\eqref{eq:oracle} is at least $-\eta\sum_i\sigma_i$.
Can we attain every one of these lower bounds at once?
Send each $v_i$ to $-\eta u_i$ and send their orthogonal complement
to zero. Orthogonality ensures that the resulting matrix has operator
norm at most $\eta$. Thus one solution is
\begin{equation}\label{eq:polar-choice}
 \Delta W=-\eta\,\mathcal P(G),\qquad
 \mathcal P(G)=\sum_{i=1}^r u_i v_i^\top,\qquad
 \ip G{\mathcal P(G)}=\nuc G .
\end{equation}
Here $\nuc G=\sum_i\sigma_i$ is the nuclear norm. This is the
canonical polar factor, which vanishes on the kernel~\cite[Theorem~8.3]{higham2008}.
Problem~\eqref{eq:oracle} is the linear minimization problem on a
spectral norm ball~\cite[Table~2]{eScion}. Kovalev~\cite[Sec.~3.1]{kovalev2025trust}
uses this ball as a trust region. Carlson et al.~\cite{eCarlson}
use spectral descent. Bernstein and Newhouse~\cite[Proposition~5]{eOld}
derive the same direction with a gradient-dependent length.
Other minimizers may act differently on the kernel. The stated choice
is intrinsic since it equals $G((G^\top G)^{1/2})^\dagger$, where
the dagger denotes the Moore--Penrose inverse.

\begin{figure}[htbp]\centering
\includegraphics[width=.96\linewidth]{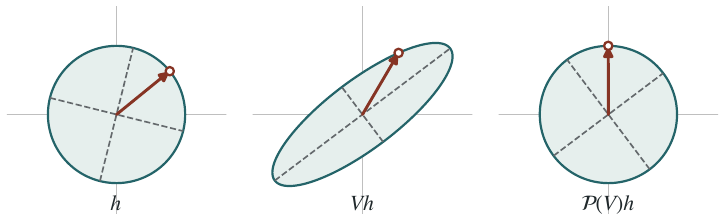}
\caption{The same unit circle under three maps. In the middle the two
principal directions stretch by different factors. The polar factor
retains their new directions and removes both stretches. The marked
input is the same in all three panels.}\label{fig:action}
\end{figure}

\subsection{Muon with Nesterov momentum}

Suppose several estimates of the gradient disagree in a direction
where the gradient is small. Should we average the estimates or the
resulting steps? Consider
\[
 G_1=G_2=\diag(1,\delta),\qquad G_3=\diag(1,-2\delta),\qquad \delta>0.
\]
The mean gradient has second diagonal entry zero, so its polar factor
does too. The mean of the three polar factors has second diagonal entry
$1/3$, however small $\delta$ is. Averaging first lets the three
components cancel before the polar factor discards their magnitudes.
In training this choice has a cost. The older gradients in the average describe the
loss at older weights.

Tuddenham et al.~\cite{eTuddenham} studied orthogonalization of
gradients before the introduction of Muon. Muon~\cite{eJordan}
applies Newton--Schulz iterations to a momentum estimate. We use an exponential moving average $M_k$ and
Nesterov momentum in the convention of Ma and
Yarats~\cite[Sec.~4.1]{ma}, with $0\le\beta<1$.
\begin{align}
 G_k&=\nabla f(X_k),&
 M_{k+1}&=\beta M_k+(1-\beta)G_k,\nonumber\\
 V_k&=(1-\beta)G_k+\beta M_{k+1},&
 U_{k,b}&=\Phi(V_{k,b}),\qquad X_{k+1}=X_k-\eta_k U_k .
 \label{eq:muon}
\end{align}
The index $b$ identifies one matrix. Each $X_k$ is a tuple of matrices
and $\ip X Y=\sum_b\tr(X_b^\top Y_b)$. We use $\norm X$ for the
resulting norm, including the single-matrix case. The map $\Phi$ acts
on the blocks separately. The gradient couples them. Unless specified
otherwise, $M_0=0$ in applications. The reference
implementation~\cite{muonCode} multiplies the update of an $m\times n$
matrix by $\sqrt{\max(1,m/n)}$. We omit this factor throughout.

\begin{figure}[htbp]\centering
\def\bufferformula{$\beta M_k+(1-\beta)G_k$}
\def\directionformula{$(1-\beta)G_k+\beta M_{k+1}$}
% One step of Muon. Coordinates are in points.
\begingroup
\setlength{\unitlength}{1pt}
\small
\resizebox{.96\linewidth}{!}{%
\begin{picture}(450,78)(0,0)
  \put(0,46){\makebox(16,10)[r]{$X_k$}}
  \put(19,51){\vector(1,0){26}}
  \put(30,51){\circle*{2.8}}
  \put(30,51){\line(0,1){26}}
  \put(30,77){\line(1,0){356}}
  \put(386,77){\vector(0,-1){16}}
  \put(45,41){\framebox(33,20){$\nabla f$}}
  \put(78,51){\vector(1,0){80}}
  \put(88,54){\makebox(17,9){$G_k$}}
  \put(114,51){\circle*{2.8}}
  \put(114,51){\vector(0,-1){30}}
  \put(158,41){\framebox(105,20){\directionformula}}
  \put(263,51){\vector(1,0){34}}
  \put(263,54){\makebox(34,9){$V_k$}}
  \put(297,41){\framebox(25,20){$\Phi$}}
  \put(322,51){\vector(1,0){36}}
  \put(322,54){\makebox(36,9){$U_k$}}
  \put(358,41){\framebox(56,20){$X_k-\eta U_k$}}
  \put(414,51){\vector(1,0){15}}
  \put(432,46){\makebox(18,10)[l]{$X_{k+1}$}}
  \put(0,6){\makebox(16,10)[r]{$M_k$}}
  \put(19,11){\vector(1,0){49}}
  \put(68,1){\framebox(92,20){\bufferformula}}
  \put(160,11){\vector(1,0){92}}
  \put(210,11){\circle*{2.8}}
  \put(210,11){\vector(0,1){30}}
  \put(257,6){\makebox(26,10)[l]{$M_{k+1}$}}
\end{picture}%
}
\endgroup
\caption{One step with a common learning rate $\eta$. Nesterov momentum
extrapolates the moving average by a fraction $\beta$ of its last change,
$V_k=M_{k+1}+\beta(M_{k+1}-M_k)$. The two paths from $G_k$ to $V_k$
give a total coefficient of $1-\beta^2$.}
\label{fig:iteration}
\end{figure}
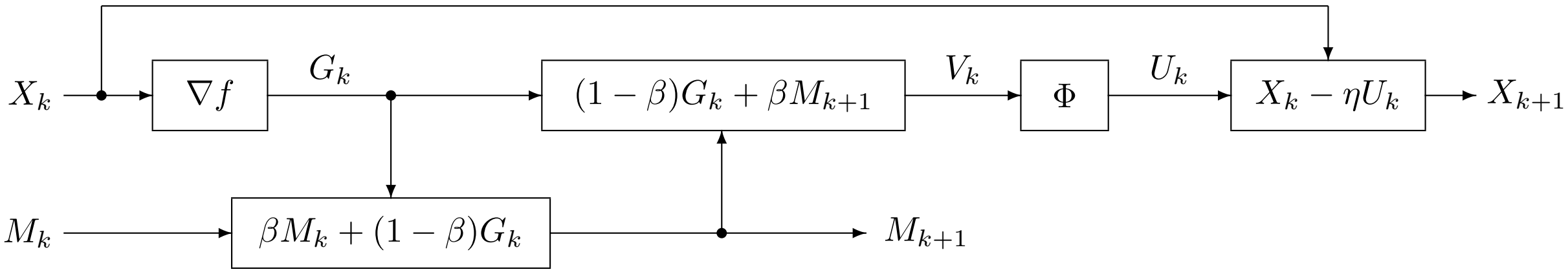

A singular value decomposition would evaluate $\mathcal P$ directly.
Classical iterations use matrix products~\cite{kovarik,bjorck1971}.
Start
each block at $Z=V_b/(\varepsilon+\nF{V_b})$, with $\varepsilon>0$,
and apply Muon's quintic variant of the Newton--Schulz iteration
five times~\cite{eJordan}.
\begin{equation}\label{eq:five}
 Z\gets 3.4445 Z-4.775 Z(Z^\top Z)+2.0315 Z(Z^\top Z)^2.
\end{equation}
Use the last $Z$ as $\Phi(V_b)$. Jordan et al.~\cite{eJordan}
chose these coefficients for a finite computation. A singular value of
one becomes $0.701$, so further iterations need not improve the approximation. The stabilizer
$\varepsilon$ keeps the normalization defined at zero and affects local stability.

A scalar gradient of
$10^{-9}$ and one of $10^{-3}$ have the same sign. A finite polynomial
with zero constant term, applied after the normalization above, must
return a value tending to zero as the gradient tends to zero. Can
replacing the polar factor by a computation intended to approximate it
change whether the method converges at all?

\begin{samepage}
\begin{example}[Polar and Newton--Schulz updates on a scalar quadratic]\label{ex:scalar}
Set $\beta=0$ and take $f(x)=x^2/2$. With the polar factor,
\[
 x_{k+1}=x_k-\eta\operatorname{sign}(x_k).
\]
Start at $x_0>0$ and divide by $\eta$, writing $x_0=m\eta+r$ with
$m$ a nonnegative integer and $0\le r<\eta$. After $m$ steps the
iterate is $r$. If $r>0$ the next two iterates are $r-\eta$ and $r$.
Making the step smaller narrows this oscillation. Only $r=0$ ends it.

For the polynomial let $p(t)=3.4445t-4.775t^3+2.0315t^5$.
The scalar step uses $p^{\circ5}(x/(\varepsilon+|x|))$. Its derivative
at zero is $\kappa=3.4445^5/\varepsilon$, so near zero
\[
                  x_{k+1}=(1-\eta\kappa)x_k+O(x_k^2).
\]
For $0<\eta\kappa<2$ sufficiently small initial conditions converge
geometrically. At $\eta\kappa=2$ the linear term reverses the sign
without changing the magnitude. Does the oscillation persist?
To decide, we will need the next term.
\end{example}
\end{samepage}

\begin{figure}[htbp]\centering
\includegraphics[width=.96\linewidth]{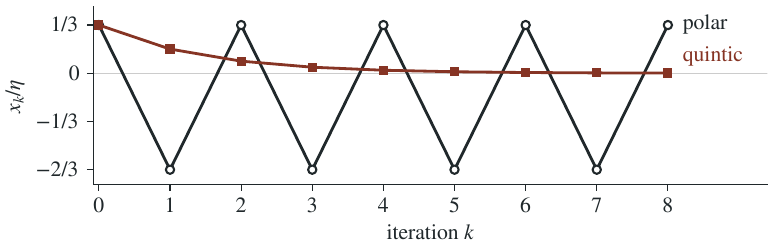}
\caption{Same step and same starting point $x_0=\eta/3$. The polar
factor gives a two-cycle. Five Newton--Schulz iterations with
$\eta\kappa=1/2$ give successively smaller corrections.}
\label{fig:scalar}
\end{figure}

\subsection{Query--key symmetry and smoothness of the loss}

On a scalar quadratic of curvature $L$, the dimensionless step is
$z=\eta\kappa L$. Which $L$ should one use for a transformer?
For one attention head with input rows $H$ and key dimension $d$,
the output on the allowed positions is~\cite{vaswani2017attention}
\[
 \operatorname{softmax}_{\rm row}
 \left(\frac{(HW_Q)(HW_K)^\top}{\sqrt d}\right)(HW_V)W_O .
\]
Under $W_Q\mapsto cW_Q$ and $W_K\mapsto W_K/c$, $c>0$, every
score stays the same. The training loss has this symmetry if the
two matrices enter only through these scores. It need not survive
weight tying or a penalty on the individual matrices. Wang and
Wang~\cite{attentionGauge} describe the query--key symmetry.
Dinh et al.~\cite{dinh} study the effect of rescaling in rectified networks.

\begin{proposition}\label{prop:attention}
Suppose the loss is differentiable and bounded below, has the preceding
symmetry, and for fixed values of the other blocks and $W_Q$ takes
different values at two key matrices. Then its gradient has no finite
global Lipschitz constant in these parameters.
\end{proposition}
\begin{proof}
Write $u<v$ for the two loss values. The rescaled points still have
these values, and their distance is $d_c=\nF{K_1-K_2}/c$. A globally
$L$-Lipschitz gradient, $L>0$, would give
\begin{equation}\label{eq:descent}
 f(Y)\le f(X)+\ip{\nabla f(X)}{Y-X}+\tfrac L2\norm{Y-X}^2
\end{equation}
by integration along the segment~\cite[Lemma~1.2.3]{bNesterov}. Taking $Y=X-\nabla f(X)/L$ shows
$\norm{\nabla f(X)}^2\le2L(f(X)-\inf f)$. Applying \eqref{eq:descent}
between the rescaled points now gives
\[
       0<v-u\le\sqrt{2L(u-\inf f)}\,d_c+\tfrac L2d_c^2.
\]
The right side tends to zero as $c$ tends to infinity.
\end{proof}

\begin{figure}[htbp]\centering
\includegraphics[width=.96\linewidth]{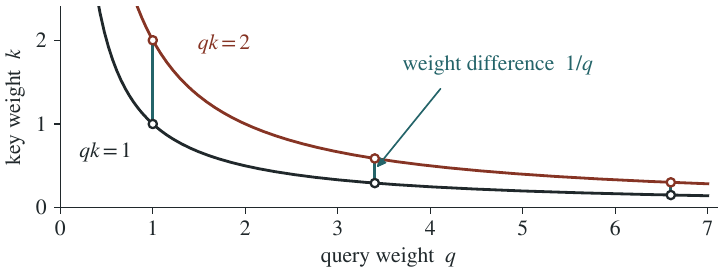}
\caption{A two-key head with scores $(qk,0)$. Along each curve the
probability of choosing the first key is fixed. At large $q$, two
different probabilities occur at increasingly close key weights.
The proof uses the same geometry in the full parameter space.}
\end{figure}

A global bound lets us pose a precise question. If a proof guarantees
convergence up to a certain learning rate, what happens just above it?
We can try to construct a cycle. Each step must obey the Muon equations,
and the gradients at \emph{all} the points must come from one loss.
Sections~\ref{ch:fixed} and~\ref{ch:memory} show how much each of these
requirements restricts the possible cycles.

What can we measure during training when no global bound exists?
Write $D_k=M_k-G_k$. The next error is
$D_{k+1}=\beta D_k-(G_{k+1}-G_k)$. Two changes of the gradient of
equal length can have opposite effects on this error. An
\emph{integral quadratic constraint} (IQC)~\cite{mMR,mLRP} bounds a sum
of quadratic forms over a sequence of steps. It can retain the inner
product of the gradient change with $D_k$. In Sections~\ref{ch:filter}
and~\ref{ch:search} we use this information first to assess a sequence
of steps and then to choose the next one.

We first use full gradients of a fixed loss and omit weight decay. In the experiment all trainable
parameters use \eqref{eq:muon}. A training run that updates some
parameters with AdamW~\cite{adamw,eMoon} or samples new minibatches
has different equations. Section~\ref{ch:survey} treats noisy
gradients and changes of direction separately.

\clearpage
\section{The polar factor and Newton--Schulz iterations}\label{ch:matrices}

The sign of a scalar tells us which way to move and discards the
magnitude. What does the polar factor discard for a matrix?
Suppose $V=Q\diag(\sigma_i)W^\top$ is a reduced singular value
decomposition. The polar factor carries a unit vector $w_i$ to $q_i$.
The polar factor need not be a rotation. For instance,
\[
 V=\begin{pmatrix}0&3\\1&0\end{pmatrix},\qquad
 \mathcal P(V)=\begin{pmatrix}0&1\\1&0\end{pmatrix}.
\]
The two coordinate axes are interchanged, a reflection in the line
$x_1=x_2$. In three dimensions the matrix $\diag(2,1,0)$ sends the
unit sphere to a filled ellipse in a plane. Its polar factor sends
the sphere to a filled disk. Giving the last diagonal entry any
positive value, however small, changes the polar image to the sphere.
A direction can disappear abruptly.

\subsection{Finite termination and diminishing step sizes}

Can a fixed learning rate give a sequence of ever smaller polar
steps as the gradient approaches zero? The step length depends on
the rank through the identities
\[
     \mathcal P(V)^\top\mathcal P(V)=WW^\top,\qquad
     \nF{\mathcal P(V)}^2=\tr(WW^\top)=\rank V.
\]
Suppose we use $\mathcal P$ in~\eqref{eq:muon} with a fixed positive
learning rate. Every nonzero step then has length at least $\eta$.
If the parameters converge, their successive differences must tend to
zero. The sequence must therefore stop moving after finitely many
steps. At the resulting constant position the average tends to its
gradient, so $V_k=0$ eventually forces the gradient to vanish.
Gonon, Mu\c{s}at and Boumal~\cite[Sec.~3.1, (4)--(6)]{gonon2026quadratics}
derive the signed scalar recurrence and the two-cycle for an isotropic
quadratic. We take the polar factor to be zero on the kernel.

\begin{example}[A common grid]\label{prop:grid}
On $f(X)=\nF X^2/2$ with $\beta=0$ and fixed $\eta>0$, the polar
iteration converges exactly when every singular value of $X_0$ is an
integer multiple of $\eta$. Every other initialization eventually
enters a two-cycle.

Take $X_0=A\diag(s_{i,0})B^\top$ with orthonormal columns and
$s_{i,0}>0$. Keep $A,B$ fixed. A diagonal coefficient $s_i$ may now
be negative. Absorbing its sign into the corresponding left singular
vector and omitting zero coefficients gives
\[
 \mathcal P(A\diag(s_i)B^\top)=
              A\diag(\operatorname{sign}s_i)B^\top.
\]
Thus $s_{i,k+1}=s_{i,k}-\eta\operatorname{sign}(s_{i,k})$.
The division with remainder in Example~\ref{ex:scalar} applies
to each coordinate. Once the last coordinate reaches zero or its
two-cycle, the entire matrix has period dividing two.
\end{example}

For one scalar we could have chosen $\eta=|x_0|/2$.
For $X_0=\diag(1,\sqrt2)$ there is no common choice, since the
ratio of two nonzero integers is rational. This obstruction comes
from requiring a single step length at every iteration. Can we choose
one sequence of step sizes in advance that works for every $X_0$?

\begin{example}[Convergence on the isotropic quadratic]\label{thm:schedule}
Keep $\beta=0$ and $f(X)=\nF X^2/2$. Choose $\eta_k>0$ independently
of $X_0$. For a given nonempty matrix shape, the iterates converge
to zero from every $X_0$ exactly when
\[
                    \eta_k\longrightarrow0,\qquad
                    \sum_{k=0}^\infty\eta_k=\infty.
\]

Each signed coordinate follows the scalar iteration, and every scalar
start occurs in a matrix with at most one nonzero entry.
If the sum is finite, a start larger than the sum cannot reach zero
even in the limit. To see why the individual steps must vanish, first
exclude all starts which hit zero. At the first hit at step $N$,
$x_0=\sum_{k<N}\epsilon_k\eta_k$ with $\epsilon_k\in\{-1,1\}$.
There are at most $2^N$ such starts. Some sign choices are inconsistent
with the path. Taking a countable union still leaves a start which
never hits zero. For this start $|x_{k+1}-x_k|=\eta_k$ at every step.
Convergence therefore forces $\eta_k\to0$.

For sufficiency, fix $e>0$ and choose $K$ with $\eta_k<e$ for $k\ge K$.
The interval $[-e,e]$ is then invariant. While outside, the distance
to zero decreases by $\eta_k$ at each step, so the divergent tail
forces entry. Apply this to every $e$ and to each signed coordinate.
\end{example}

\subsection{A bound on the average nuclear norm of the gradient}

If the weights oscillate, can we still bound the size of the gradients?
For one $m\times n$ block set $d=\min(m,n)$. Suppose $f\ge f_{\inf}$
has $L$-Lipschitz gradient in Frobenius norm. Keep the momentum
in~\eqref{eq:muon} and use $U_k=\mathcal P(V_k)$ with a fixed
learning rate $\eta>0$. Write $D=M-G$ and use $+$ for the next value.

\begin{proposition}\label{prop:polar-average}
With arbitrary initial momentum, set
\[
 W=f(X)-f_{\inf}
       +\frac{\eta\beta^2}{1-\beta}\big(\nuc D+\nuc M\big).
\]
Then for every $N\ge1$,
\[
 \frac1N\sum_{k=0}^{N-1}\nuc{G_k}
 \le\frac{W_0}{\eta N}
       +L\eta d\left(\frac12+\frac{\beta^2}{1-\beta}\right).
\]
\end{proposition}
\begin{proof}
Smoothness and the identity for the step length give
\[
 f(X^+)\le f(X)-\eta\ip GU + L\eta^2d/2,\qquad
 \nuc{D^+}\le\beta\nuc D+L\eta d.
\]
For the second inequality use $D^+=\beta D+G-G^+$ and
$\nuc A\le\sqrt d\,\nF A$.

We know $\ip VU=\nuc V$, but need $\ip GU$.
Replacing $V$ by $G$ in both expressions costs up to
$\beta^2\nuc D$ twice. Can we avoid one of these charges?
The moving average satisfies
\[
 M^+=\frac{V+\beta M}{1+\beta},\qquad
 G=V+\frac{\beta^2}{1-\beta}(M^+-M).
\]
Pair the first identity with $U$. Since $\op U\le1$,
\[
 \ip{M^+-M}U \ge \frac{\nuc V-\nuc M}{1+\beta}
                         \ge \nuc{M^+}-\nuc M,
\]
where the second inequality is convexity of the nuclear norm.
Substituting in the identity for $G$ gives
\[
 \ip GU\ge\nuc G-\beta^2\nuc D+
       \frac{\beta^2}{1-\beta}\big(\nuc{M^+}-\nuc M\big).
\]
Combine the three estimates and sum $W_k-W_{k+1}$.
\end{proof}

Shen et al.~\cite[Algorithm~1 and Theorem~4.1]{shen2025muon} bound the
average expected nuclear norm using the polar factor of the updated
moving average $M_{k+1}$. Here we take the polar factor of
$V_k=(1-\beta)G_k+\beta M_{k+1}$.

At $\beta=0$ the term $L\eta d/2$ cannot be reduced even in the
limit. On a square block with $f(X)=L\nF X^2/2$ start at $X_0=(\eta/2)I_d$.
Every iterate has gradient nuclear norm $L\eta d/2$.
The factor $\eta$ in this error comes directly from steps that
keep their length. The polynomials used in training change that
length as the input shrinks.

\subsection{Five Newton--Schulz iterations}

For a quintic $p_j(t)=a_jt+b_jt^3+c_jt^5$, the matrix operation
\[
             Z\longmapsto a_jZ+b_jZ(Z^\top Z)+c_jZ(Z^\top Z)^2
\]
acts on each singular coefficient by $p_j$~\cite[Proposition~2.1]{mPeng}.
This follows by inserting
the decomposition and cancelling the inner orthogonal factors.
Consequently a whole list of iterations can be studied using the scalar
composition $\psi=p_5\circ\cdots\circ p_1$. In particular, within a
block of norm $x$ each singular value $\sigma$ of $V$ becomes
\begin{equation}\label{eq:response}
           y=\psi\left(\frac{\sigma}{\varepsilon+\nu x}\right).
\end{equation}
Every singular value in the block sees the same denominator. A large
one can thus affect the response to a small one.

We take $\nu=1$ for the repeated quintic~\eqref{eq:five}.
For the first five stages of Polar Express~\cite{ePolar} we set
$\nu=1.01$ in~\eqref{eq:response} and include a further division
of the input by $1.01$ in each $p_j$.
Do, Dereich and Jentzen~\cite[Lemmas~5.1--5.2]{lkns}
verify positivity of the gains for the repeated quintic and for
a different choice of Polar Express coefficients.
Appendix~\ref{app:formulas} gives the coefficients and verifies the
only scalar bounds needed below. For $A=\prod_{j=1}^5 a_j$ and some
$l>0$,
\begin{equation}\label{eq:scalar-range}
       lt\le\psi(t)\le At\quad (0\le t\le1/\nu),\qquad
       \psi(t)=At+O(t^3)\quad(t\to0).
\end{equation}
The upper slope is exact. Attaining a value close to one over much of
the interval does not make the function constant there.

\begin{figure}[htbp]\centering
\includegraphics[width=.96\linewidth]{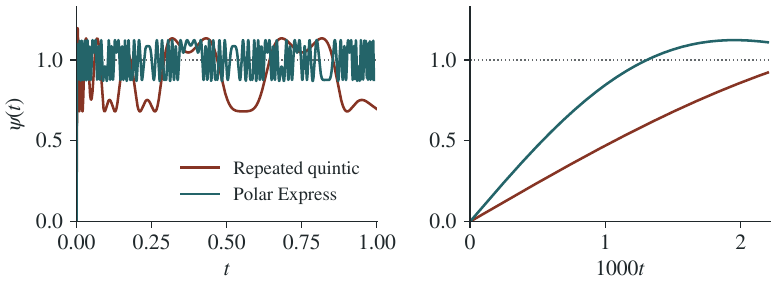}
\caption{Response to a normalized singular value. The left panel
shows the full interval for each map. The right panel magnifies the
origin, where the two slopes differ by about a factor of two. A polar
factor would return one for every positive input.}\label{fig:response}
\end{figure}

\begin{example}[Two heads stored in one matrix]
For $0<t\le1$ the columns of
\[
     V(t)=\frac{1}{\sqrt{1+t^2}}\begin{pmatrix}1&1\\t&-t\end{pmatrix}
\]
have unit norm. Applying the polar factor to each column separately
leaves them unchanged. The whole matrix has orthogonal rows.
Its polar factor has rows $(1,1)/\sqrt2$ and $(1,-1)/\sqrt2$.
The second row has unit norm however small $t$ is.
Under~\eqref{eq:response} its norm instead tends to zero with $t$.
Thus even the decision to store two heads as one block enters the
definition of the update. For the choice of norms across layers,
see Bernstein and Newhouse~\cite{bernstein2025modular} and
Crawshaw et al.~\cite{eMax}.
\end{example}

\subsection{A sector bound for the Newton--Schulz update}

How can we use the scalar bounds without following the singular
vectors as they change from step to step?
Let $U=\Phi(V)$ in one block and let $s=\varepsilon+\nu\norm V$.
For each pair of corresponding singular values we have
$l\sigma\le sy\le A\sigma$. Multiply the two nonnegative differences
and sum. The result is the \emph{sector inequality}
\begin{equation}\label{eq:sector}
  \ip{sU-lV}{AV-sU}\ge0 .
\end{equation}
Completing the square shows that $sU$ lies in the ball with diameter
$[lV,AV]$. The sector keeps track of orientation as well as length.
For the following simpler bounds we can even remove the dependence
of the upper gain on $V$.

\begin{proposition}\label{prop:gain}
For blocks with the same map and $\varepsilon>0$, let $\kappa=A/\varepsilon$.
Then
\[
 \norm U^2\le\kappa\ip VU,\qquad
 l\norm V^2\le(\varepsilon+\nu\norm V)\ip VU,\qquad
 \Phi'(0)=\kappa I.
\]
The first inequality remains valid with the largest $\kappa$ when
the blocks use different maps.
\end{proposition}
\begin{proof}
For each coefficient, $y^2\le(A/\varepsilon)\sigma y$ and
$l\sigma^2\le s\,\sigma y$. Sum and use the joint norm to bound each
block denominator from above. For the derivative, $\sigma\le x$ gives,
uniformly in the singular directions of each block,
\begin{equation}\label{eq:slope}
 \frac{y}{\kappa\sigma}=1-\frac{\nu}{\varepsilon}x+O(x^2).
\end{equation}
Use the continuous value of the ratio at $\sigma=0$. Multiplying by
$\sigma$ and summing squares bounds the norm of the remainder after
the linear term by $O(\norm V^2)$, including at changes of rank.
\end{proof}

For the repeated quintic on one block, the two inequalities are
Li and Tan's~\cite[Lemma~3.2]{llitan}.
The loss of gain in~\eqref{eq:slope} is proportional to the norm of
the block. It comes from the denominator. The quintics themselves
contribute only at the next order to the ratio. This distinction will
determine the convergence rate in Section~\ref{ch:memory}.
Li and Tsuchiya~\cite{li2026finite} use the smoothing effect of
finite iterations for a different purpose, to study nonsmooth losses.

\subsection{Projection onto the update direction}
\enlargethispage{8pt}

If we multiply a proposed direction $U$ by two and halve the learning
rate, the step stays the same. To compare directions independently of
their length, choose the multiple of $U$ closest to $V$:
\[
       P=\rho U,\qquad \rho=\underset{s\in\R}{\operatorname{argmin}}\,\norm{V-sU}^2
                       =\frac{\ip VU}{\norm U^2}.
\]
The formula assumes $U\ne0$. Set $\rho=0$ and $P=0$ otherwise. The letter $P$ denotes this projection onto a
line, whereas $\mathcal P$ denotes the polar factor. In the special
case $U=\mathcal P(V)$ for one nonzero matrix,
$\rho=\nuc V/\rank V$ is the mean nonzero singular value.

\begin{figure}[!htbp]\centering
\includegraphics[width=.71\linewidth]{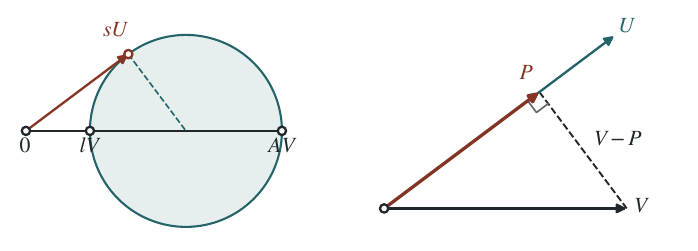}
\caption{Left, a tangent to the sector ball gives the largest possible
angle. Right, projecting $V$ onto the line through $U$ gives
$\norm P=\norm V\cos\angle(V,U)$.}
\end{figure}

\begin{proposition}[Angle after projection]
For $m$ blocks with common normalization and coefficients we have
\begin{equation}\label{eq:projection}
      \ip VP=\norm P^2,\qquad \norm P\ge c\norm V,\qquad
      c=\frac{l}{\sqrt m\,A}>0 .
\end{equation}
If we choose a separate multiplier in each block, the same two
relations hold with $c=2\sqrt{lA}/(l+A)$. In this case the positive
stabilizers may differ.
\end{proposition}
\begin{proof}
Orthogonality of $V-P$ to $P$ gives the identity. For one common
multiplier set $x=\norm V$. Each block satisfies
$\norm{U_b}\le A\norm{V_b}/(\varepsilon+\nu\norm{V_b})
\le Ax/(\varepsilon+\nu x)$ by monotonicity.
Thus $\norm U\le\sqrt m\,Ax/(\varepsilon+\nu x)$. Divide the second
estimate of Proposition~\ref{prop:gain} by this upper bound and by
$\varepsilon+\nu x$ to get $\norm P=\ip VU/\norm U\ge cx$ for $x>0$.

With separate multipliers we use the classical angle bound for
positive definite operators~\cite[(2.7)]{angle}. Expand~\eqref{eq:sector} in each block.
The arithmetic--geometric mean inequality gives
\[
 (l+A)s\ip VU\ge lA\norm V^2+s^2\norm U^2
                 \ge 2\sqrt{lA}\,s\norm V\norm U.
\]
Project in each nonzero block, square and add. A zero output block
has zero input by the lower gain estimate.
\end{proof}

The fixed step bound uses the largest gain, which grows like
$1/\varepsilon$. The angle estimates are independent of $\varepsilon$.
How restrictive is the fixed step bound?

\section{Convergence with a constant learning rate}\label{ch:fixed}

Consider a scalar quadratic of curvature $L$. Close to the minimum,
increasing the momentum allows a larger step. Now ask for the gradient
to tend to zero from \emph{every} starting point on \emph{every}
lower-bounded loss with $L$-Lipschitz gradient. The simplest sufficient
step bound decreases as the momentum increases. How much of this
discrepancy comes from the proof?

Use exact gradients, a constant $\eta>0$, no weight decay and
$0<\beta<1$. All blocks take part in the same step. The inner product
and norm are the joint Frobenius ones. With a superscript $+$ denoting
the next iterate, the equations are
\begin{equation}\label{eq:fixed-loop}
 \begin{aligned}
 G&=\nabla f(X), & D&=M-G, & M^+&=\beta M+(1-\beta)G,\\
 V&=(1-\beta)G+\beta M^+=G+\beta^2D,
 & U&=\Phi(V), & X^+&=X-S,\qquad S=\eta U .
 \end{aligned}
\end{equation}
Write $\kappa$ for the upper gain, which for either stabilized
polynomial is also the slope at zero. We will compare
\begin{equation}\label{eq:fixed-limits}
 z=\eta\kappa L,\qquad
 z_G=\frac{2(1-\beta)}{1-\beta+2\beta^2},\qquad
 z_S=\frac{2(1+\beta)}{(1-\beta)(1+2\beta)} .
\end{equation}
The first threshold $z_G$ suffices globally. The second, $z_S$, is
the exact threshold for exponential stability at a nondegenerate
minimum when $L$ is the largest curvature there. For the two
polynomials we will prove that the global guarantee extends strictly
past $z_G$, and that it must fail somewhere before $z_S$ whenever
$z_S>4$.

\begin{figure}[htbp]\centering
\includegraphics[width=.96\linewidth]{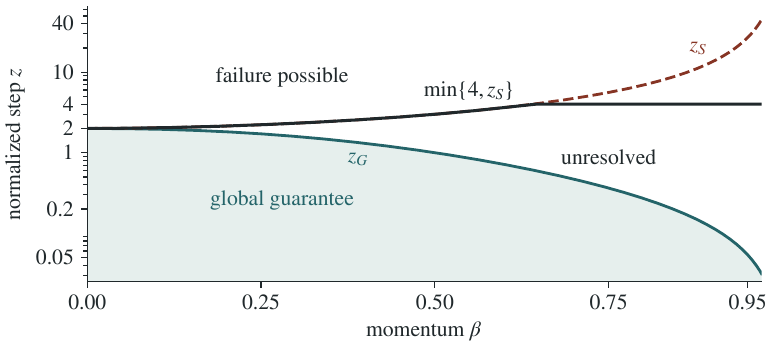}
\caption{The local limit $z_S$ and the global question, on a logarithmic scale.
The shaded region gives a sufficient bound. For either polynomial
and $0<\beta<1$, the guarantee extends strictly above $z_G$.
Above the solid black curve, a loss with $L$-Lipschitz gradient can
prevent stationarity from rest. The exact boundary remains open.}\label{fig:thresholds}
\end{figure}

\subsection{Local linear stability}

An eigenvector of the Hessian need have no special relation to the
singular vectors used by Muon. Nevertheless, the first-order dynamics
split into independent pairs of scalar equations. The reason is the
isotropic derivative of $\Phi$ at zero. Li and Tan~\cite[Proposition~B.4]{llitan}
give the scalar stability test. For $\Phi(V)=\kappa V$ it reduces
to the test for quasi-hyperbolic momentum of Gitman et al.%
~\cite[Theorems~3 and~6]{gitman2019} with $\nu=\beta$ and step $\eta\kappa$.

\begin{proposition}[Local exponential stability]\label{thm:fixed-local}
Suppose $\nabla f(X_\star)=0$, $\nabla f$ is differentiable at
$X_\star$ with positive definite Hessian, and
$L=\lambda_{\max}(\nabla^2 f(X_\star))$. Suppose also that
$\Phi(0)=0$ and $\Phi'(0)=\kappa I$, $\kappa>0$.
There exist $C<\infty$ and $0<\rho<1$ such that
\[
 \norm{(X_k-X_\star,M_k)}
 \le C\rho^k\norm{(X_0-X_\star,M_0)}
\]
for every $k\ge0$ and all initial states sufficiently near
$(X_\star,0)$ if and only if $0<z<z_S$.
\end{proposition}

\begin{proof}
Along an eigenvector of curvature $\ell>0$, let $x$ be the coordinate
of the position error and $m$ the coordinate of the momentum divided
by $\ell$. Set $t=\eta\kappa\ell$. The derivative of one iteration
acts on $(x,m)$ by
\[
 A(t)=
 \begin{pmatrix}1-(1-\beta^2)t&-\beta^2t\\1-\beta&\beta\end{pmatrix},
 \]
\[
 P_t(r)=\det(rI-A(t))
 =r^2-\big[1+\beta-(1-\beta^2)t\big]r+\beta[1-(1-\beta)t].
\]
Both roots lie in the open unit disk exactly when
$P_t(1),P_t(-1),1-\det A(t)$ are positive. For a conjugate pair,
the determinant is the squared modulus. For real roots the first
two tests put both between $-1$ and $1$ or both beyond the same
endpoint, and the determinant test excludes the latter case. Here
\[
 P_t(1)=(1-\beta)t,\qquad
 P_t(-1)=2(1+\beta)-(1-\beta)(1+2\beta)t,\qquad
 1-\det A(t)=(1-\beta)(1+\beta t).
\]
The largest $t$ is $z$. At $z=z_S$ a root reaches $-1$.

For the passage to the nonlinear iteration, translate the equilibrium
to zero and let $A$ denote the full derivative. If its spectral
radius is below $q<\rho<1$, the norm
$|y|=\sum_{j\ge0}q^{-j}\norm{A^jy}$ is finite by the spectral radius
formula and satisfies $|Ay|\le q|y|$. Differentiability bounds the
remainder by $(\rho-q)|y|$ on a small ball. That ball is invariant,
and norm equivalence gives the stated estimate. Conversely,
differentiating the $k$-step map at the equilibrium gives
$\norm{A^k}_{\rm op}\le C\rho^k$, forcing the spectral radius below
one.
\end{proof}

Covic et al.~\cite[Sec.~2]{covic} study the spectra of the
Hessian and the preconditioned Hessian along a training run.
If $L$ only bounds the largest curvature from above, the sufficient
direction survives. A zero curvature gives an eigenvalue $1$ in
the unscaled coordinates and prevents this estimate relative to a
specified minimizer. Convergence to \emph{some} minimizer can still
be geometric. Section~\ref{ch:memory} treats that distinction and
the alternating mode at $z=z_S$.

\subsection{A dissipation inequality for Muon}

For the rest of the section assume that $f_{\inf}=\inf f>-\infty$
and the gradient is globally $L$-Lipschitz, $L>0$. We allow
nonconvex losses. Smoothness bounds both the next value and the
current gradient. In particular,
\[
 f(X-S)\le f(X)-\ip{G}{S}+\tfrac L2\norm S^2,\qquad
 \norm G^2\le 2L(f(X)-f_{\inf}).
\]
Integrate the gradient along the segment for the first inequality.
The trial step $S=G/L$ gives the second, whether or not Muon takes it.

The loss alone can increase when momentum points against the gradient.
Following the tracking-error argument of Li and
Tan~\cite[Theorem~4.2]{llitan}, we add a multiple of the squared error
in the moving average to the loss gap. Write
\[
 \alpha=1-\beta,\qquad p=\frac{\beta^2}{2},\qquad
 \mathcal E=f(X)-f_{\inf}+\frac{p}{L}\norm D^2.
\]
Since $M-M^+=\alpha D$, the added term is proportional to the
squared change in the moving average. How much can $\mathcal E$ increase
if we leave the displacement $S$ free?

\begin{lemma}[Decrease for a proposed displacement]\label{lem:fixed-step}
Take any $S$ in $X^+=X-S$ and keep the momentum equation
in~\eqref{eq:fixed-loop}. Write
$Y=D-LS/\alpha$ and $\Delta D=D^+-D$. Then
\begin{equation}\label{eq:fixed-step}
 \mathcal E-\mathcal E^+\ge
 \ip{V}{S}-\frac{L}{z_G}\norm S^2
 +\frac{p\alpha}{L}\norm Y^2+\frac{p\beta}{L\alpha}\norm{\Delta D}^2 .
\end{equation}
\end{lemma}

\begin{proof}
Write $H=G-G^+$. Since $D^+=\beta D+H$, we have
$H=\alpha D+\Delta D$. Expand its squared norm to obtain
\[
 \norm D^2-\norm{D^+}^2
 =\alpha\norm D^2+\frac{\beta}{\alpha}\norm{\Delta D}^2
   -\frac1\alpha\norm H^2 .
\]
Bound $\norm H^2$ by $L^2\norm S^2$. In the smoothness estimate
write $G=V-2pD$. Completing the square gives
\[
 \frac{p\alpha}{L}\norm D^2-2p\ip{D}{S}
 =\frac{p\alpha}{L}\norm Y^2-\frac{pL}{\alpha}\norm S^2.
\]
The two costs $pL/\alpha$ and the original $L/2$ add to $L/z_G$.
\end{proof}

Dropping the two nonnegative squares in~\eqref{eq:fixed-step} gives
the \emph{dissipation inequality}
\[
 \mathcal E^+-\mathcal E\le \omega(V,S),\qquad
 \omega(V,S)=-\ip VS+\frac{L}{z_G}\norm S^2 .
\]
In dissipativity theory~\cite{willems1972,mHu,lessard2022csm},
the nonnegative function $\mathcal E(X,M)$ is a \emph{storage function}.
The \emph{supply rate} $\omega(V,S)$ bounds its increase over one step.
For which learning rates does Muon choose $S$ so that
$\omega(V,S)\le0$?

\paragraph{Quadratic constraints on the update and the gradient.}
For a fixed step write $u=U/\kappa$, so $LS=zu$.
Assume the sector and the lower gain on bounded sets,
\begin{equation}\label{eq:fixed-sector}
 Q_\Phi=\ip{V}{u}-\norm u^2\ge0,\qquad
 \norm u\ge c(R)\norm V\quad\text{if } \norm V\le R,\qquad c(R)>0 .
\end{equation}
Proposition~\ref{prop:gain} and Cauchy--Schwarz give
$c(R)=l/[\kappa(\varepsilon+\nu R)]$ for the polynomial updates.
Substitution gives $L\omega(V,S)=-zQ_\Phi-z(1-z/z_G)\norm u^2$.
Thus $0<z\le z_G$ suffices. At equality we lose the second term.
To see what remains, keep both squares in~\eqref{eq:fixed-step} and
the difference $Q_f=L^2\norm S^2-\norm{G-G^+}^2\ge0$ from the proof.
We obtain
\begin{equation}\label{eq:fixed-supply}
 L(\mathcal E-\mathcal E^+)\ge
 z(1-z/z_G)\norm u^2+p\alpha\norm Y^2
 +\frac{p\beta}{\alpha}\norm{\Delta D}^2+zQ_\Phi+\frac p\alpha Q_f .
\end{equation}
Sum~\eqref{eq:fixed-supply} over the first $N$ steps. The left side
is $L(\mathcal E_0-\mathcal E_N)$. To drop the last two terms from
the sum, we need only $\sum_{k<N}Q_{\Phi,k}\ge0$ and
$\sum_{k<N}Q_{f,k}\ge0$, since their multipliers $z$ and $p/\alpha$
are positive. These inequalities for every $N$ are \emph{hard
IQCs}~\cite{mMR,mLRP}. Here each summand is already nonnegative.

What more can we learn by coupling successive gradients?
In Section~\ref{ch:memory} a convex quadratic can match the proposed
gradients at any two vertices of a square. The quadratic depends on
the pair. No convex loss with the same curvature bounds matches
all four gradients.

The choice of multipliers can itself be an optimization problem.
For a given rate one can search for a Lyapunov function by
semidefinite programming~\cite{fazlyab2018nonstrongly,taylor2018lyapunov,upadhyaya2025lyapunov}.
One can also search for the algorithm~\cite{scherer2021synthesis}.
Here the explicit squares in~\eqref{eq:fixed-supply} show what
is lost when the coefficient of $\norm u^2$ vanishes.

\subsection{Global stationarity up to the sector bound}

\begin{theorem}[Global stationarity]\label{thm:fixed-global}
Assume~\eqref{eq:fixed-sector} and $0<z\le z_G$. From every
initial state,
\[
 f(X_k)-f_{\inf}\le\mathcal E_k\le\mathcal E_0,\qquad
 \sum_{k\ge0}\big(\norm{G_k}^2+\norm{D_k}^2+\norm{U_k}^2\big)<\infty .
\]
In particular $\nabla f(X_k)\to0$. If the Polyak--\L{}ojasiewicz
(PL) inequality $\norm{\nabla f(X)}^2\ge2\mu(f(X)-f_{\inf})$
holds globally for some $\mu>0$~\cite{polyak,kns}, the loss gap decays geometrically
and the weights converge geometrically to a minimizer. The constants
may depend on $\mathcal E_0$.
\end{theorem}

\begin{proof}
All terms on the right of~\eqref{eq:fixed-supply} are nonnegative.
The bound $\mathcal E_k\le\mathcal E_0$ controls the inputs even if
the weights are unbounded. Indeed
\begin{equation}\label{eq:fixed-radius}
 \norm V^2=\norm{G+\beta^2D}^2
 \le (1+\beta^2)(\norm G^2+\beta^2\norm D^2)
 \le 2L(1+\beta^2)\mathcal E_0 .
\end{equation}
Use the corresponding lower gain $c_0>0$ for the whole run. From
$u=\alpha(D-Y)/z$, $G=V-\beta^2D$ and $M^+=V+\beta\alpha D$ we get
\begin{equation}\label{eq:fixed-recover}
 \norm u^2+\norm G^2+\norm{M^+}^2
 \le C_0(\norm D^2+\norm Y^2)
\end{equation}
with $C_0$ depending only on $\beta,z,c_0$.
For $z<z_G$, the first two terms in~\eqref{eq:fixed-supply}
already control $\norm D^2+\norm Y^2$ since $D=Y+zu/\alpha$.

At $z=z_G$ the coefficient of $\norm u^2$ vanishes. How can we
still control $D$? The two remaining squares control $Y$ and $\Delta D$.
If $D$ stays nearly constant, the momentum moves by almost the
same amount at every step. The inner product of momentum with
$D$ detects this motion through the identity
\[
 \ip{M}{D}-\ip{M^+}{D^+}=\alpha\norm D^2-\ip{M^+}{\Delta D}.
\]
We therefore add a cross term to $L\mathcal E$ and use the Lyapunov
function $W=L\mathcal E+\xi\ip{M}{D}$. For sufficiently small $\xi>0$, we have
\begin{equation}\label{eq:fixed-comparison}
 \tfrac12 L\mathcal E\le W\le\tfrac32 L\mathcal E
\end{equation}
because $\norm M\norm D\le(\norm G+\norm D)\norm D$ and
$2L\mathcal E\ge\norm G^2+\beta^2\norm D^2$.
Write $b=p\beta/\alpha>0$. By Young's inequality and
\eqref{eq:fixed-recover},
\[
 \xi|\ip{M^+}{\Delta D}|\le b\norm{\Delta D}^2+
 \frac{\xi^2 C_0}{4b}(\norm D^2+\norm Y^2).
\]
Choose $\xi$ so that $\xi^2 C_0/(4b)\le
\tfrac12\min\{\xi\alpha,p\alpha\}$. Then
\begin{equation}\label{eq:fixed-strict}
 W-W^+\ge\tfrac12\xi\alpha\norm D^2+\tfrac12p\alpha\norm Y^2.
\end{equation}
This estimate holds even at $z=z_G$.
Summation and~\eqref{eq:fixed-recover} prove the series bound.

Under PL, $W\le C(\norm G^2+\norm D^2)\le C'(\norm D^2+\norm Y^2)$.
Thus $W^+\le(1-\delta)W$ for some $0<\delta<1$. The sector gives
$\norm u\le\norm V$, and~\eqref{eq:fixed-radius} holds with
$\mathcal E_k$ in place of $\mathcal E_0$. Consequently $\norm S\le C''\sqrt W$.
The tail sum of step lengths is geometrically small. The limit of
the weights attains $f_{\inf}$ by continuity.
\end{proof}

For the repeated quintic, Li and Tan~\cite[Lemma~3.2 and
Theorem~4.2]{llitan} give square summability for
$z\le(1-\beta)/4$. The ratio of $z_G$ to this bound is
$8/(1-\beta+2\beta^2)>4$. The gain comes from retaining the
cross term in the tracking error and balancing the two coefficients
in the square completion. For the identity map the strict bound
$z<z_G$ also occurs in the passivity analysis of Moalemi and
Forbes~\cite[Theorem~2]{moalemi2026passivity}, with a sector
assumption relative to a minimizer. In their notation take
$\gamma=\beta$ and $\alpha=(1-\beta)\eta\kappa$.

The dependence of the PL estimate on initialization has a simple
cause. On $f(x)=x^2/2$ with $|\Phi|\le K$, we have
$x_N\ge x_0-N\eta K$. For any fixed $N$ a sufficiently large
positive start cannot halve its distance in $N$ steps. Both
polynomial directions are bounded on a scalar block.

\subsubsection{Best and last gradient norms}

How many iterations do we need to see a small gradient? The answer
depends on whether we inspect the last iterate or keep the smallest
gradient norm seen so far. Write $b_N=\min_{0\le k<N}\norm{G_k}$. On each fixed run of
Theorem~\ref{thm:fixed-global},
\[
 \tfrac N2 b_N^2\le
 \sum_{k=\lfloor N/2\rfloor}^{N-1}\norm{G_k}^2\longrightarrow0 .
\]
Thus $b_N=o(N^{-1/2})$. The convergence of the \emph{last}
gradient can be much more irregular. Li and
Tan~\cite[Proposition~6.1 and Theorem~6.3]{llitan} give a scalar
example with sparse peaks violating every polynomial last-iterate
rate, and a rate outside a set of indices of density zero.

Now fix $\Delta>0$, start at rest ($M_0=0$) and take the supremum
of $b_N$ over the smooth losses and initial weights with
$f(X_0)-f_{\inf}\le\Delta$. For either polynomial map the result
is $\Theta(N^{-1/2})$. Indeed
$\mathcal E_0\le(1+\beta^2)\Delta$, so the radius, lower gain and
all constants in the summation proof can be chosen uniformly.
For a matching lower bound use the quadratic and linear pieces
familiar from performance estimation~\cite[Sec.~4.1.1]{taylor2017pep}.
On a stretch of constant scalar gradient $h>0$ from rest we have
$M_j=(1-\beta^j)h$ and $V_j=(1-\beta^{j+2})h$. Hence the sector
allows at most $zh(1-\beta^{j+2})/L$ of travel on step $j$.
Set
\[
 A_N=\sum_{j=0}^{N-1}(1-\beta^{j+2}),\qquad
 h=\sqrt{\frac{2L\Delta}{1+2zA_N}},\qquad
 x_0=\frac hL(1+zA_N).
\]
Use the loss
\[
 f_h(x)=
 \begin{cases}
 Lx^2/2,&x\le h/L,\\
 hx-h^2/(2L),&x\ge h/L ,
 \end{cases}
 \qquad f_h'(x)=\min\{Lx,h\}.
\]
The initial gap equals $\Delta$ and the distance to the join is
$zhA_N/L$. Induction using the travel bound keeps the first $N$
steps on the linear piece. Since $A_N\le N$, this gives
$b_N=h\ge\sqrt{2L\Delta/(1+2zN)}$.
The loss and the start vary with $N$, which explains why this
example is consistent with the little-$o$ estimate.

\subsection{Sharpness of the sector bound}

Could a different choice of storage function improve the bound $z_G$
for the entire class of maps in~\eqref{eq:fixed-sector}? First examine one step.
Take
$L=\kappa=1$, $f(X)=\norm X^2/2$ and $\Phi(V)=V$. Choose a
nonzero $u$, $D=zu/\alpha$, $X=u-\beta^2D$ and $M=X+D$.
Then $V=u$, $Y=\Delta D=0$ and both quadratic constraints are tight.
Smooth descent is exact, so
\[
 \mathcal E-\mathcal E^+=z(1-z/z_G)\norm u^2 .
\]
Changing the coefficient of $\norm D^2$ gives exactly the same
answer since $D^+=D$. Once $z>z_G$ every function of this form
increases on that step. The next step could undo the increase.
For each $z>z_G$, can we find a map satisfying the same bounds that
sustains a periodic orbit?

\begin{proposition}[Sharpness for a class of maps]\label{thm:fixed-rotation}
For every $z>z_G$ there is a continuous map on $\R^2$ satisfying
\eqref{eq:fixed-sector} with $\kappa=1$, equal to the identity near
zero, for which $f(X)=\norm X^2/2$ and $\eta=z$ admit a nonconstant
periodic trajectory with a suitable initial momentum.
\end{proposition}

\begin{proof}
Identify the plane with $\mathbb C$ and use the real inner product.
Choose $w=\exp(2\pi i/n)$, $n\ge3$, and set $U_k=w^k$.
The periodic solutions of the position and momentum equations include
\[
 X_k=-\frac z{w-1}U_k,\qquad M_k=\frac{\alpha}{w-\beta}X_k,
 \qquad V_k=H(w)U_k,\quad
 H(w)=-\frac z{w-1}+\frac{z\beta^2}{w-\beta}.
\]
On the unit circle $\operatorname{Re}(-1/(w-1))=1/2$ away
from $1$. Hence $\operatorname{Re} H(w)\to z/z_G>1$ as
$n\to\infty$. Choose $n$ with $\operatorname{Re} H(w)>1$.

Multiplication by a complex number $a$ satisfies the sector exactly
when $|a|^2\le\operatorname{Re}a$, a closed disk containing both
$1$ and $1/H(w)$. Interpolate linearly between these multipliers as
$|V|$ grows from $|H(w)|/2$ to $|H(w)|$, keeping the endpoint
values outside that range. Multiplying $V$ by this continuous
function gives a map with positive lower gain since the real part
stays bounded away from zero. It gives the required outputs $U_k$.
\end{proof}

Thus even a different proof using all the information
in~\eqref{eq:fixed-sector} cannot enlarge the interval for
\emph{all} such maps and arbitrary initial momentum. The example
uses a rotation. On a column each of the two Muon polynomials
multiplies its input by a positive real number. More generally
their normalization gives extra information about how much slack
the sector must have away from zero.

\subsection{An improved bound for the Newton--Schulz iterations}

For one block with denominator $\varepsilon+\nu\norm V$ put
$R=\varepsilon/\nu$ and $\tau=\norm V/R$. If the composite odd
polynomial has linear coefficient $A$ and lower gain $l>0$ on
the normalized range, put $\ell=l/A$. For the two maps the upper
gain there is $A$. Each singular direction of $V$ therefore has a
gain from $V$ to $u$ in $[\ell/(1+\tau),1/(1+\tau)]$. In particular,
\begin{equation}\label{eq:fixed-gains}
 Q_\Phi\ge\tau\norm u^2,\qquad
 \frac{\ell}{1+\tau}\norm V\le\norm u\le\frac{\norm V}{1+\tau}.
\end{equation}
The first estimate follows by multiplying the scalar upper bound
by the corresponding nonnegative gain and summing with weights
equal to squared singular values.

\begin{theorem}[Global stationarity beyond the sector bound]\label{thm:fixed-polynomial}
Choose either stabilized polynomial for each block, with a common
slope $\kappa$ at zero. Let $\ell=\min_b l_b/A_b$.
For every $0<\beta<1$ there exists
$h>0$ such that the square summability, stationarity and PL conclusions of
Theorem~\ref{thm:fixed-global} hold for every $0<z\le z_G+h$.
For $z_G<z\le z_G+h$ we have $\mathcal E_k\le 3\mathcal E_0$.
One can choose $h$ using only $\beta$ and $\ell$, independently
of the dimensions, the stabilizer and the initial state.
\end{theorem}

\begin{proof}
Consider $z_G\le z\le2z_G$. In~\eqref{eq:fixed-supply} the first
coefficient can now be negative. The cross term from the proof at
equality would help, but its cost involved $C_0$, which depended on
a bound on the inputs. We need a correction whose cost is uniform
before we know such a bound.

Let $\Pi$ denote projection onto the closed ball of radius $R$.
Use the modified Lyapunov function
$W=L\mathcal E+\xi\ip{\Pi(M)}{D}$. Since
$\norm{\Pi(M)}\le\norm M$, comparison~\eqref{eq:fixed-comparison}
still holds for sufficiently small $\xi>0$ depending only on
$\beta$. For the cross term we have
\[
 \ip{\Pi(M)}{D}-\ip{\Pi(M^+)}{D^+}
 =T-\ip{\Pi(M^+)}{\Delta D},\qquad
 T=\ip{\Pi(M)-\Pi(M^+)}{D}\ge0 .
\]
Indeed $M-M^+=\alpha D$ and projection is monotone and
nonexpansive. Both properties follow by adding the two projection
inequalities at $M$ and $M^+$ to get
$\norm{\Pi(M)-\Pi(M^+)}^2\le
\ip{\Pi(M)-\Pi(M^+)}{M-M^+}$.

By~\eqref{eq:fixed-gains},
$\norm{\Pi(V)}=\min(\norm V,R)\le2\norm u/\ell$. Thus
\[
 \norm{\Pi(M^+)}
 \le \norm{\Pi(V)}+\beta\alpha\norm D
 \le (2/\ell+\beta z)\norm u+\beta\alpha\norm Y .
\]
Young's inequality absorbs the term involving $\Delta D$ into
$(p\beta/\alpha)\norm{\Delta D}^2$, at cost at most
$C\xi^2(\norm u^2+\norm Y^2)$ with $C$ depending only on
$\ell,\beta$.

It remains to obtain a benefit of order $\xi$. We claim that for
$0<\xi\le1$,
\begin{equation}\label{eq:fixed-margin}
 z\tau\norm u^2+\tfrac12p\alpha\norm Y^2+\xi T
 \ge c\xi\norm u^2
\end{equation}
with $c>0$ depending only on $\beta$. Put $k=z_G/\alpha$.
If $\norm Y\ge k\norm u/2$, the middle term suffices. Otherwise
$D=Y+zu/\alpha$ gives
$k\norm u/2\le\norm D\le5k\norm u/2$. When
$\tau\ge1/(1+3k)$ the first term suffices. In the remaining case
$M=V+(1-\beta^2)D$ and $M^+=V+\beta\alpha D$ both have norm at most
$(1+5k/2)\norm V\le R$. The projections leave them unchanged and
$T=\alpha\norm D^2$. These three cases prove~\eqref{eq:fixed-margin}.

Choose $\xi$ small enough for the comparison~\eqref{eq:fixed-comparison} and
$C\xi^2\le\min(c\xi/4,p\alpha/4)$. For
$0\le z-z_G\le h=\min(z_G,c\xi/8)$ we have
$z(z/z_G-1)\le 2h$. Substituting in~\eqref{eq:fixed-supply} gives
\[
 W-W^+\ge \tfrac12 c\xi\norm u^2+\tfrac14p\alpha\norm Y^2 .
\]
The comparison now gives $\mathcal E_k\le3\mathcal E_0$, so
\eqref{eq:fixed-radius} with $3\mathcal E_0$ bounds the inputs.
The lower gain on this ball controls $V$ by $u$. Since
$D=Y+zu/\alpha$, summation gives the claimed series. Under PL the
same two squares bound $W$ from above up to a constant, giving
geometric convergence as before.
\end{proof}

For finitely many blocks with common upper gain, project each moving average
onto its own ball of radius $\varepsilon_b/\nu_b$. Apply
\eqref{eq:fixed-margin} in each block and sum, taking the smallest
$\ell$ in the cost estimate. Only the map and the projection split
over blocks. The smoothness estimate still applies to the joint loss.
The proof establishes a strict increase of the guaranteed interval.
Its constants can give a very small increase.

\subsection{An upper bound for zero initial momentum}

Fix one of the two stabilized polynomial rules, $\beta,L$ and the
stabilizer. Let $z_{\rm global}$ be the supremum of the numbers $s$
such that every $0<z<s$ guarantees $\norm{G_k}\to0$ on every
lower-bounded $L$-smooth loss, in every finite matrix shape,
from every $X_0$ with $M_0=0$. To bound this number from above
we must keep the map fixed and allow the loss to vary.

\begin{theorem}[Failure from rest]\label{thm:fixed-upper}
If $z>\min\{4,z_S\}$, there exists a coercive loss with
$L$-Lipschitz gradient on a $3\times1$ column and a start with
$M_0=0$ giving a bounded trajectory for which $\norm{G_k}$
converges to a strictly positive number. If $z>z_S$, the loss
can be chosen strongly convex with some positive modulus.
\end{theorem}

Why do both $4$ and $z_S$ appear? Consider the planar part of the
construction in Appendix~\ref{app:poly}. Let the positions turn by
$w=\exp(2\pi i/n)$ at every step and let the proposed gradients
be $G_k=L\lambda X_k$, with a complex multiplier $\lambda$.
In the periodic regime the momentum equation gives
\[
 V_k=T(w)G_k,\qquad
 T(w)=1-\beta^2+\frac{\beta^2(1-\beta)}{w-\beta}.
\]
On a column the normalized gain $q$ in $u=qV$ tends to one as
the polygon shrinks. The position equation requires
$\lambda=(1-w)/(zqT(w))$. Can these gradients come from a
single smooth loss taking the same value at all vertices?
Wells's interpolation condition~\cite{wells,polyALM}, derived for these
data in Appendix~\ref{app:poly}, reduces to
\[
 |\lambda|^2+2|\operatorname{Im}\lambda|\cot(\pi/n)\le1 .
\]
At $n=2$, $\lambda=z_S/(zq)$, so $z>z_S$ gives strict slack
on a sufficiently small segment. At large $n$, $T(w)\to1$.
Taking the small-radius limit first gives
$\lambda\sim-2\pi i/(nz)$, and the left side tends to $4/z$.
Thus $z>4$ permits a sufficiently large finite polygon.

The periodic moving average generally starts away from zero. A third,
decaying coordinate separates successive visits to the same
vertex while the moving average approaches its periodic regime. It also
changes the norm in the denominator of every Muon step. The proof
corrects the planar gradient to preserve each chord and verifies
that a single loss interpolates \emph{all} pairs of times. The
trajectory from rest approaches the polygon.

Combining the two results for the actual maps gives
\[
 \boxed{\displaystyle z_G<z_{\rm global}\le\min\{4,z_S\}.}
\]
We do not know the value of $z_{\rm global}$ or whether
$G_k\to0$ is guaranteed at $z=z_{\rm global}$. For example,
at $\beta=0.95$ the three numbers are $z_G=20/371$, $4$ and
$z_S=780/29$. A global proof reaching the local exponential limit
on this loss class is therefore impossible. Conversely, the
rotating map of Proposition~\ref{thm:fixed-rotation} would give too
pessimistic an answer for either polynomial. 

\subsection{Periodic orbits of planar radial updates}\label{sec:circular}

A two-cycle gives $z_S$ and polygons with many sides give $4$.
Could a triangle do better? Or could the same step length be produced
by large and small inputs at different vertices? The scalar response
in Figure~\ref{fig:response} need not be one-to-one.

Write the step on a two-dimensional column as $S=(z/L)q(t)V$,
$t=\norm V/L$. For each of our polynomials $0<q(t)<1$ when $t>0$
by~\eqref{eq:fixed-gains}, and $q(t)\to1$ as $t\downarrow0$.
These two properties suffice.

\begin{theorem}[Regular polygons]\label{thm:circular}
Fix any such $q$ and allow arbitrary initial momentum. Some
lower-bounded loss with $L$-Lipschitz gradient admits a periodic state
whose positions advance by the same angle in $(0,2\pi)$ around a circle
of positive radius if and only if $z>\min\{4,z_S\}$.
\end{theorem}

\begin{figure}[htbp]\centering
\includegraphics[width=.85\linewidth]{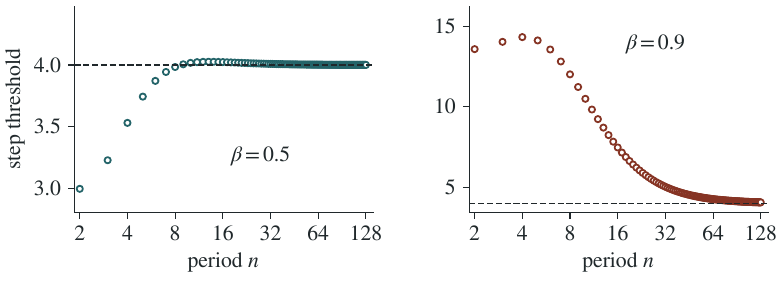}
\caption{The step required by the chord test in the limit of small
radius. Each dot represents an $n$-gon traversed one edge at a time.
At left the two-cycle is decisive. At right the thresholds approach
$4$ as the period grows.}\label{fig:period}
\end{figure}

\begin{proof}
For existence use the period chosen above and radius $zq(t)t/|1-w|$.
For small $t>0$,~\eqref{eq:poly-chord} holds strictly.
Section~\ref{sec:poly-extension} constructs one loss for these data.
Start with the periodic momentum.

\setlength{\abovedisplayskip}{6pt plus 1pt minus 1pt}
\setlength{\belowdisplayskip}{6pt plus 1pt minus 1pt}
For necessity, choose coordinates centered on the circle with
$x_k=rw^k$, $r>0$, $|w|=1$, $w\ne1$. Use $F=f/L$ and divide the gradients, momenta and
inputs by $Lx_k$ in complex coordinates. Denote the resulting numbers by
$g_k,m_k,v_k$. They satisfy
\[
 w m_{k+1}=\beta m_k+(1-\beta)g_k,\qquad
 v_k=(1-\beta^2)g_k+\beta^2m_k=\frac{1-w}{zq_k}.
\]
Here $0<q_k=q(\norm{V_k}/L)<1$. Averaging over one period with
$\lambda$ the mean of $g_k$ gives
\begin{equation}\label{eq:harmonic-step}
 \lambda=\frac{1-w}{z_{\rm eff} T(w)},\qquad
 z_{\rm eff}=\frac{z}{\operatorname{mean}_k(1/q_k)}<z.
\end{equation}
Thus the gains enter only through their harmonic mean. 

Can these gradients come from one loss? For two positions $x,y$,
set $d=y-x$, $e=\nabla F(y)-\nabla F(x)$. The smooth interpolation
inequality~\cite[Theorem~3.10]{taylorComposite} gives
\[
 \left|F(y)-F(x)-\left\langle
        \frac{\nabla F(x)+\nabla F(y)}2,d\right\rangle\right|
 \le\frac{\norm d^2-\norm e^2}{4}.
\]
Indeed $H(x)=F(x)+\norm x^2/2$ is convex with $2$-Lipschitz gradient.
Subtract its tangent at $x$ and take a gradient step from $y$ with
step size $1/2$. The resulting value is nonnegative, so the original tangent
error is at least $\norm{\nabla H(y)-\nabla H(x)}^2/4$.
Expand and interchange $x,y$.

Apply both sides of the inequality along every edge and divide by
$r^2$. The differences of values sum to zero, even if the values at
the vertices are unequal. In the coordinates of vertex $k$ the edge
is $w-1$ and the gradient difference is $wg_{k+1}-g_k$.
The mean of the squared lengths of these differences is at least
$|(w-1)\lambda|^2$. Hence
\[
 |w-1|^2|\lambda|^2+
 4\left|\left\langle(1+w)\lambda/2,w-1\right\rangle\right|
 \le |w-1|^2 .
\]
This is the chord test for the mean gradient in rotating coordinates.

\emph{Minimizing over angles.}
Put $s=|w-1|^2/4\in(0,1]$, $\alpha=1-\beta$ and
$D(s)=1+4\beta(1+\beta)s$. The last inequality is
$s|\lambda|^2+|\operatorname{Im}\lambda\,\operatorname{Im}w|\le s$.
Using $T(w)=\alpha((1+\beta)w-\beta)/(w-\beta)$ gives
\[
 |\lambda|^2=\frac{4s(\alpha^2+4\beta s)}{z_{\rm eff}^2\alpha^2D(s)},
 \qquad
 \operatorname{Im}\lambda=
 -\frac{(\alpha+4\beta s)\operatorname{Im}w}{z_{\rm eff}\alpha D(s)}.
\]
Since $(\operatorname{Im}w)^2=4s(1-s)$, we need $Q(s,z_{\rm eff})\le0$, where
\[
 Q(s,z_{\rm eff})=4s(\alpha^2+4\beta s)
       +4z_{\rm eff}\alpha(1-s)(\alpha+4\beta s)-z_{\rm eff}^2\alpha^2D(s).
\]
As a function of $z_{\rm eff}$, this quadratic is positive at zero and has
one positive root. It suffices to prove $Q(s,d)\ge0$ at
$d=\min\{4,z_S\}$. At the two endpoints in $s$ we have
\[
 Q(0,d)=d\alpha^2(4-d),\qquad
 Q(1,d)=4(1+\beta)^2-d^2\alpha^2(1+2\beta)^2.
\]
Both are nonnegative. For $d\alpha\ge1$, concavity suffices since
the quadratic coefficient is $16\beta(1-d\alpha)\le0$.
Otherwise $\alpha z_S>1$ gives $d=4$ and $\beta>3/4$, so
\[
 Q(s,4)=4\alpha s(16\beta^3-3\alpha)+16\beta s^2(1-4\alpha)\ge0.
\]
Thus $z>z_{\rm eff}\ge d$ for every angle.
\end{proof}

\section{Dynamic IQCs and convergence at the stability limit}\label{ch:memory}

In Theorem~\ref{thm:circular} we used the fact that the changes in
loss around a closed path sum to zero. Suppose we know only the
positions and gradients. If each pair of positions admits a smooth
convex loss with the given gradients, must one such loss fit the
whole path?

We will try to make Muon trace a square. The obstruction we encounter
will also tell us how to control oscillations at the stability limit.

In this section we normalize the loss by $F=f/L$. Write $x=X$,
$g=\nabla F(x)$, $m=M/L$, $v=V/L$ and
$\mathcal U(v)=\Phi(Lv)/(L\kappa)$. Now $\mathcal U'(0)=I$ and
\begin{equation}\label{eq:memory-model}
 m^+=\beta m+(1-\beta)g,\qquad
 v=(1-\beta)g+\beta m^+,\qquad x^+=x-z\mathcal U(v).
\end{equation}
For now assume that $F$ is convex and its gradient is 1-Lipschitz.

\subsection{The off-by-one IQC for smooth convex functions}

At two positions $x,x^+$ with gradients $g,g^+$ we have
\begin{equation}\label{eq:reverse}
 F(x^+)-F(x)\le
 \ip{g^+}{x^+-x}-\tfrac12\norm{g^+-g}^2 .
\end{equation}
Indeed $y\mapsto F(y)-\ip{g^+}y$ has a minimum at $x^+$.
A unit gradient step from $x$ decreases this function by at least
$\norm{g-g^+}^2/2$. This proves the inequality.
Adding the two orders of this comparison eliminates the values:
\[
             \ip{g^+-g}{x^+-x}\ge\norm{g^+-g}^2.
\]
This is the Baillon--Haddad theorem~\cite{baillon} on cocoercivity
of the gradient. See also~\cite[Theorem~1.1]{bc}. What have we lost
by eliminating values one pair at a time?

Let the origin be a minimizer, set $s=x-g$ and put
$\Psi=F(x)-F_*-\norm g^2/2$. The unit gradient step gives $\Psi\ge0$.
Expanding squares in~\eqref{eq:reverse} gives
$\Psi^+-\Psi\le\ip{g^+}{s^+-s}$. Here the storage function is
$\Psi$ and the supply rate involves two consecutive values of $s$.
Prepend the minimizer as a comparison point, so that
$s_{-1}=\Psi_{-1}=0$. The initial iterate $x_0$ remains arbitrary.
Summing yields
\begin{equation}\label{eq:iqc}
       \sum_{k=0}^N\ip{g_k}{s_k-s_{k-1}}\ge\Psi_N\ge0 .
\end{equation}
An individual summand can be negative. The sum must be nonnegative
at every finite horizon. This is a hard IQC. The delay that stores
$s_{k-1}$ is part of the constraint. Equation~\eqref{eq:iqc} gives the
convex limit ($\mu\downarrow0$, $L=1$) of Lessard, Recht and Packard's
\emph{off-by-one IQC}~\cite[Lemma~8]{mLRP}. On a finite prefix apply
their lemma to $(1-\mu)F(x)+\mu\norm x^2/2$ and let $\mu$ decrease to zero.
The single delay is a special case of the Zames--Falb
multiplier~\cite{zames}. For the discrete gradient inequality
see~\cite[Lemma~9]{mLRP}.

The same statement has a useful interpretation in convex analysis.
For any two samples we have
$\Psi_j\ge\Psi_i+\ip{g_i}{s_j-s_i}$. The supremum of the affine
functions on the right is convex, possibly infinite away from the
samples. It has value
$\Psi_j$ at $s_j$ and subgradient $g_j$ there. On any closed chain,
$\sum_i\ip{g_i}{s_{i+1}-s_i}\le0$. This is cyclic monotonicity~\cite{rockafellar}.
The two-point inequality tests only chains of length two.
For smooth interpolation see~\cite{taylor2017pep}.

\subsection{Limitations of pairwise sector bounds}

Identify a two-dimensional column with a complex number, using
$\ip xy=\operatorname{Re}(\overline x y)$. For a single column, the five
Newton--Schulz iterations give $\mathcal U(v)=q(|v|)v$ with
$q(0)=1$ by continuity. Fix $\beta=1/2$ and $z=14/5$, below
$z_S=3$. Can we choose gradients so that the parameters turn by a
quarter circle after every step? Set $x^+=ix$, $g=\lambda x$,
$m^+=im$. The first equation of~\eqref{eq:memory-model} determines
$m=g/(2i-1)$ and the second gives $v=(7-i)g/10$. Substitution into
the third gives
\[
       \lambda=\frac{4-3i}{7q(t)},\qquad t=|v|,\qquad
       |x|=\frac{10t}{|(7-i)\lambda|}.
\]
Every $t>0$ sufficiently small gives such an orbit of the equations
if the gradients are free to choose.

For a displacement $d$ and gradient difference $e$ test the sector
\begin{equation}\label{eq:pairs}
 Q(d,e)=\ip{e-d/10}{d-e}
       =(9/20)^2\norm d^2-\norm{e-(11/20)d}^2\ \ge0 .
\end{equation}
It is necessary for a Hessian bounded between $I/10$ and $I$.
For a nonzero displacement in the plane it also suffices to fit
the two gradients by a quadratic with those curvature bounds.
Indeed the real-linear symmetric operator
$H(y)=11y/20+[(e-11d/20)/\overline d]\,\overline y$ sends $d$ to
$e$ and has eigenvalues $11/20\pm|e-11d/20|/|d|$. Add a linear
term to fit the first gradient. For pairs that include the origin
with gradient zero, no such term is required.

Every chord of the square has $e=\lambda d$. At $q=1$,
$Q(d,e)/\norm d^2=9/490>0$. This persists for small $t$.
Now apply~\eqref{eq:reverse} on an edge. Its right side is
\[
 |x|^2\big(\operatorname{Re}\lambda+\operatorname{Im}\lambda
                      -|\lambda|^2\big)<0 .
\]
The loss must fall on each of the four edges and return to its
starting value. The proposed gradients cannot come from one convex
loss with a 1-Lipschitz gradient.

\begin{figure}[htbp]\centering
\includegraphics[width=.96\linewidth]{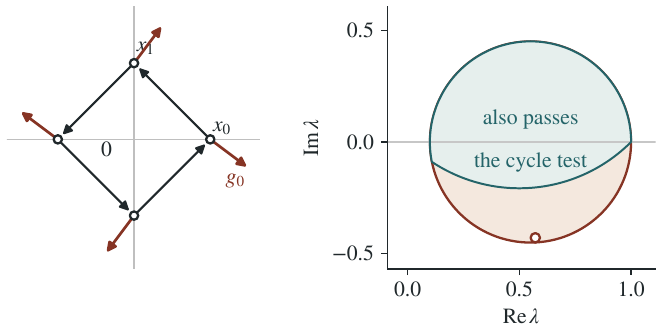}
\caption{Left, the four displacements and the proposed gradients
in the small-amplitude limit. Each gradient leans against the direction
of travel. Right, every ratio of gradient difference to displacement
lies at the marked point inside the two-point sector disk. The shaded
part also passes the directed four-edge test.}\label{fig:square}
\end{figure}

\paragraph{Zero initial momentum.}
The special initial momentum of the square is dispensable.
For $s>0$ small let $Q_0=q(\sqrt{50}s)$, $P_0=q(\sqrt{45}s)$,
$R_0=q(36s)$. The following array gives the coordinates in units of $s$.
\[
\begin{array}{c|cccc}
 k& x_k/s&g_k/s&m_k/s&v_k/s\\ \hline
 0&14Q_0+\frac{14}{5}[(6-3i)P_0-36R_0]&-48&0&-36\\
 1&14Q_0+\frac{14}{5}(6-3i)P_0&16-4i&-24&6-3i\\
 2+j&14Q_0i^j&(8-6i)i^j&(-4-2i)i^j&(5-5i)i^j
\end{array}
\]
The first two positions come from running the position equation
backward from $x_2$. The momentum equation holds forward from $m_0=0$.
On the square, $z(5-5i)=14(1-i)$ gives the required turn.

For completeness, at $Q_0=P_0=R_0=1$ the first two scaled positions
are $-70-42i/5$ and $154/5-42i/5$. Substitution in~\eqref{eq:pairs}
gives the following minimum margins on the scaled data. For the
origin against the two initial points the minimum exceeds $200$.
For those two points against each other it exceeds $1900$.
Against the four vertices the minima for the two points are
respectively greater than $560$ and $26$. The origin against a
vertex gives $18/5$, and chords give at least $36/5$.
All inequalities persist by continuity. The gradient norm on the
tail is $10s$, however long we run.

\paragraph{Comparison with the descent lemma.}
Could the usual descent lemma alone rule out this square?
At $z=14/5$ it can. On each edge its upper bound on the loss
change is $|x|^2(1-1/q(t))<0$. But a slightly larger step separates
the two tests. Start on the square itself, with the periodic
momentum above, and fix $14/5<z<3$. The same substitution gives
\[
  g=(4-3i)\xi x,\qquad \xi=\frac{2}{5zq(t)},\qquad
  \frac{2}{15}<\xi<\frac17
\]
for sufficiently small $t>0$, since $q(t)\to1$.
Every nonzero chord, including a segment to the origin, passes the
sector test since
\[
 \frac{Q(d,e)}{\norm d^2}=(4\xi-1/10)(1-4\xi)-9\xi^2>0
\]
by concavity and the two endpoint values.

Assign the value $2\xi|x|^2$ to each vertex and zero to the origin.
In units of $|x|^2$, the descent lemma allows an increase of $1-7\xi$
along an edge, $1-\xi$ in reverse and $2-8\xi$ across a diameter.
For a segment to or from the origin the bound exceeds the assigned
change by $1/2-2\xi$. Thus every ordered pair passes.

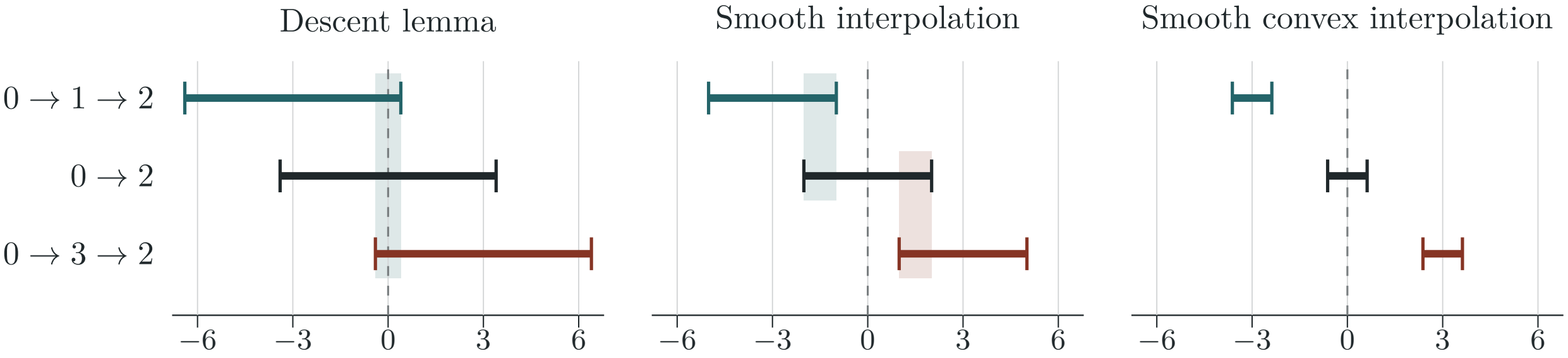
\begin{figure}[htbp]\centering
% Same normalized difference and horizontal scale in all three panels.
\begingroup
\definecolor{curve}{RGB}{32,40,43}
\definecolor{oxide}{RGB}{134,52,36}
\definecolor{seagreen}{RGB}{36,100,105}
\resizebox{.99\linewidth}{!}{%
\begin{tikzpicture}[x=9.7pt,y=1.25pt,text=curve,font=\small,inner sep=0pt]
  \pgfmathsetmacro{\xx}{5/37}
  \pgfmathsetmacro{\rd}{1/\xx-4}
  \pgfmathsetmacro{\rs}{(1-25*\xx*\xx)/(2*\xx)}
  \pgfmathsetmacro{\rc}{4-25*\xx}
  \node[anchor=east] at (-7.35,53) {$0\to1\to2$};
  \node[anchor=east] at (-7.35,34) {$0\to2$};
  \node[anchor=east] at (-7.35,15) {$0\to3\to2$};
  \foreach \xo/\rad/\heading in
   {0/\rd/Descent lemma,15.1/\rs/Smooth interpolation,30.2/\rc/Smooth convex interpolation}{
    \begin{scope}[shift={(\xo,0)}]
      \node[font=\small] at (0,72) {\heading};
      % Intersection of all three intervals, or the two pairwise intersections.
      \ifdim\rad pt>3pt
        \fill[seagreen!15] ({3-\rad},9) rectangle ({\rad-3},59);
      \else
        \ifdim\rad pt>1.5pt
          \fill[seagreen!15] ({-\rad},28) rectangle ({\rad-3},59);
          \fill[oxide!15] ({3-\rad},9) rectangle ({\rad},40);
        \fi
      \fi
      \draw[curve,line width=.45pt] (-6.8,0)--(6.8,0);
      \foreach \tick in {-6,-3,0,3,6}{
        \draw[curve!20,line width=.35pt] (\tick,0)--(\tick,62);
        \draw[curve,line width=.4pt] (\tick,0)--(\tick,-3);
        \node[below=4.5pt,font=\footnotesize] at (\tick,0) {$\tick$};
      }
      \draw[curve!60,line width=.6pt,dashed] (0,0)--(0,62);
      \foreach \mid/\y/\col in {-3/53/seagreen,0/34/curve,3/15/oxide}{
        \draw[\col,line width=2.3pt] ({\mid-\rad},\y)--({\mid+\rad},\y);
        \foreach \sign in {-1,1}
          \draw[\col,line width=1pt] ({\mid+\sign*\rad},{\y-4})--({\mid+\sign*\rad},{\y+4});
      }
    \end{scope}
  }
\end{tikzpicture}}
\endgroup
\caption{Each row bounds the same quantity
$[F(x_2)-F(x_0)]/(2\xi|x_0|^2)$, here with $\xi=5/37$.
Shading marks overlaps. The descent lemma permits zero on all three
paths. With smooth interpolation the diagonal is consistent with
either pair of edges separately, but the two pairs disagree. With
convexity, two edges and the diagonal already give a contradiction.}
\label{fig:intervals}
\end{figure}

Must we go all the way around the square to find a contradiction?
Number the vertices $x_j=\mathrm i^j x_0$. What values could we assign to
$F(x_2)-F(x_0)$? We can compare the opposite vertices directly or
follow either pair of edges in Figure~\ref{fig:intervals}.

On a chord $d$, let $\bar g$ be the mean of the two proposed gradients
and $e=(4-3\mathrm i)\xi d$ their difference. Apply the descent lemma,
the smooth interpolation inequality from the proof of
Theorem~\ref{thm:circular}, and~\eqref{eq:reverse} in both directions.
Each gives an interval for the loss change centered at $\ip{\bar g}d$.
The half-widths are
\[
 \underbrace{\frac{\norm d^2-\ip e d}{2}}_{\text{descent lemma}},
 \qquad
 \underbrace{\frac{\norm d^2-\norm e^2}{4}}_{\text{smooth interpolation}},
 \qquad
 \underbrace{\frac{\ip e d-\norm e^2}{2}}_{\text{smooth convex interpolation}}.
\]
The center is $-3\xi|x_0|^2$ on each forward edge, zero on the
diagonal and $3\xi|x_0|^2$ on each reversed edge. Each path has
$\sum\norm d^2=4|x_0|^2$. Add the intervals along each path and
divide by $2\xi|x_0|^2$. The centers are now $-3,0,3$ for all three
tests. Only the half-width changes, from $1/\xi-4>3$ to
$(1-25\xi^2)/(2\xi)\in(3/2,3)$ and finally to $4-25\xi<3/2$.

How soon does the delayed IQC detect the contradiction if we also
include the origin with gradient zero? On a forward edge,
$\norm{g^+}=\norm g$, so the summand in~\eqref{eq:iqc} is
\[
 \ip{g^+}{s^+-s}
 =\ip{g^+}{x^+-x}-\tfrac12\norm{g^+-g}^2
 =(\xi-25\xi^2)|x|^2<0.
\]
The initial term is $\ip{g_0}{s_0}=(4\xi-25\xi^2)|x_0|^2$.
Their sum is $5\xi(1-10\xi)|x_0|^2<0$. With the minimizer as a
comparison point, one edge suffices. The same squared gradient
difference will control oscillations in the next proof.

\subsection{Local convergence at the critical learning rate}

At $z=z_S$ a mode of the linearized iteration can change sign at
every step without shrinking. Does the normalization in Muon damp
this oscillation?

Suppose $F$ attains $F_*$ and obeys the Polyak--\L{}ojasiewicz
inequality $\norm g^2\ge2\mu(F-F_*)$ for some $\mu>0$.
We allow several minimizers. If the Hessian exists at a minimizer,
each eigenvalue determines a mode of the linearized iteration.
At $z=z_S$, a Hessian eigenvalue of one gives a root at $-1$,
and a zero eigenvalue gives a root at $+1$. For intermediate
eigenvalues both roots lie strictly inside the unit disk.

\begin{theorem}[The critical step]\label{thm:critical}
Let $0<\beta<1$ and let $F$ be convex with 1-Lipschitz gradient and
the preceding inequality. Use either stabilized polynomial in
\eqref{eq:memory-model}, with finitely many blocks of common slope $\kappa$ at zero. For each fixed $0<z\le z_S$, if the initial loss gap and momentum
are sufficiently small, the iterates converge to a minimizer.
For $z<z_S$ the convergence is geometric. At~$z=z_S$ we have
\[
 F(x_k)-F_*=O((k+1)^{-2}),\qquad
 \norm{x_k-x_\infty}=O((k+1)^{-1/2}).
\]
Under strong convexity the latter bound improves to $O((k+1)^{-1})$.
The exponent two for the gap is best possible even on a scalar
quadratic starting from zero momentum.
\end{theorem}

\begin{proof}
To see which term vanishes at $z=z_S$, put $\alpha=z(1-\beta)$ and $p=-zm^+$.
Then $p$ is the momentum
after incorporating the current gradient, in units of displacement.
The update becomes
\[
 w=\beta p-\alpha g=-zv,\qquad
 x^+=x+w+d,\qquad d=z(v-\mathcal U(v)),\qquad
 p^+=\beta p-\alpha g^+ .
\]
For an alternating gradient, the particular solution of this last
recursion has $p=hg^+$ with $h=\alpha/(1+\beta)$. Measure the departure
from it by $u=p-hg^+$. Let $\lambda=\beta h$ and
$\sigma=\alpha+\lambda=2z/z_S$. Add two squares to the storage
function $\Psi$ from~\eqref{eq:iqc} to form the Lyapunov function
\[
 \mathcal H=\Psi+\tfrac{1-\lambda}{2}\norm g^2+\tfrac{\beta}{2\alpha}\norm p^2
 =F-F_*-\tfrac{\lambda}{2}\norm g^2+\tfrac{\beta}{2\alpha}\norm p^2 .
\]
Because $\lambda\le2\beta/(1+2\beta)<1$,
$\mathcal H\ge(1-\lambda)(F-F_*)+\beta\norm p^2/(2\alpha)$.

Write $S=g^++g,\ J=g^+-g$. These two combinations distinguish
gradients that persist from gradients that alternate.
Substitute~\eqref{eq:reverse} into the change of $\mathcal H$ and
expand $\norm{p^+}^2$. The terms involving $p$ are
\[
 -\frac{\beta(1-\beta^2)}{2\alpha}\norm p^2
          +\beta(1-\beta)\ip p{g^+}.
\]
After completing the square in $p$, the terms in $g,g^+$ alone are
\[
 \tfrac{\lambda}{2}(\norm g^2+\norm{g^+}^2)
      -\alpha\ip g{g^+}-\tfrac12\norm J^2 .
\]
Expressing them in $S,J$ gives
\begin{align}
 \mathcal H^+-\mathcal H
  &\le -A\norm u^2-a\norm S^2-b\norm J^2+\ip{g^+}d,
   \label{eq:critical-square}\\
 A&=\frac{\beta(1+\beta)}{2z},\qquad
 a=\frac{\alpha-\lambda}{4},\qquad b=\frac{2-\sigma}{4}.\nonumber
\end{align}
At $z=z_S$ we have $b=0$. A perfectly alternating gradient has $S=0$ as
well. What can still make $\mathcal H$ decrease in this mode?

\emph{Effect of the normalization.}
In each block~\eqref{eq:slope} gives $\mathcal U(v)=(I-E)v$
where $E$ is self-adjoint and, on a sufficiently small ball,
\[
       c_0\norm{v_b} I\preceq E_b\preceq c_1\norm{v_b} I.
\]
Indeed, take the orthonormal rank-one singular directions as part of
a basis of the matrix space. The diagonal entries of $E_b$ there
are $(\nu L/\varepsilon)\norm{v_b}+O(\norm{v_b}^2)$, uniformly, and
extend to the remaining basis vectors by the same leading term.
In particular $d=-Ew$ and $\ip w{Ew}\ge c\norm w^3$ for some $c>0$,
since $\sum_b\norm{w_b}^3\ge\norm w^3/\sqrt B$ for $B$ blocks.

The identity $w=\sigma g^++\beta u-\alpha S$ and the nonnegativity
of $E$ give, for $\op E\le\delta$,
\[
 \ip{g^+}d\le-\frac{\ip w{Ew}}{2\sigma}
                  +\frac{\delta}{2\sigma}\norm{\beta u-\alpha S}^2.
\]
Choose the input radius $r_0$ so small that
$\delta(\beta^2/A+\alpha^2/a)\le\sigma$. Weighted Cauchy--Schwarz
in the last term of this display then yields
\begin{equation}\label{eq:cubic}
 \mathcal H-\mathcal H^+\ge
 \tfrac A2\norm u^2+\tfrac a2\norm S^2+b\norm J^2+
                      \frac{\ip w{Ew}}{2\sigma}.
\end{equation}
The smallness condition can be checked at the start:
\[
    [2\alpha\beta+2\alpha^2/(1-\lambda)]\mathcal H_0\le z^2 r_0^2 .
\]
Indeed the left side with $\mathcal H_k$ bounds $\norm w^2$
by weighted Cauchy--Schwarz. Thus~\eqref{eq:cubic} keeps every
subsequent input inside the same ball.

\emph{Convergence of the iterates.}
In the interior $b>0$. The two vectors $S,J$ determine both
gradients, and $p=u+hg^+$. By the PL inequality the three squares
in~\eqref{eq:cubic} control $\mathcal H$, giving geometric decay.
The steps are bounded by a constant times $\sqrt{\mathcal H}$, so
the iterates converge geometrically.

At equality use $2g^+=w-\beta u+\alpha S$ to obtain
$\mathcal H\le C(\norm u^2+\norm S^2+\norm w^2)$.
If the first two squares account for at least half this upper
estimate, \eqref{eq:cubic} controls $\mathcal H$ directly. Otherwise
use the cube of $\norm w$. Since $0\le\mathcal H_k\le\mathcal H_0$,
we have $\Delta_k=\mathcal H_k-\mathcal H_{k+1}\ge c'\mathcal H_k^{3/2}$
for some $c'>0$. Taking differences of inverse square roots gives
$\mathcal H_k=O((k+1)^{-2})$. If $\mathcal H_k=0$, it stays zero.

A step bound of order $1/k$ alone does not imply convergence of the
parameters. Return to $s=x-g$ in~\eqref{eq:iqc}. At $\sigma=2$,
\[
 s^+-s=\beta u+(1-\alpha)S+d,\qquad
 \norm{s^+-s}^2\le C'\Delta_k ,
\]
where $\norm d^2\le\delta\ip w{Ew}$. Moreover
\[
 \sqrt{\Delta_k}\le\frac4{\sqrt{c'}}
     \left(\mathcal H_k^{1/4}-\mathcal H_{k+1}^{1/4}\right).
\]
This follows by factoring the difference of fourth powers and using
$\sqrt{\Delta_k}\ge\sqrt{c'}\mathcal H_k^{3/4}$.
Hence $s$ has finite total travel and the remaining distance is
$O((k+1)^{-1/2})$. Since $\norm g^2\le2(F-F_*)=O((k+1)^{-2})$,
$x=s+g$ tends to the same
point, necessarily a minimizer. Strong convexity gives the improved
distance bound from the gap directly.
\end{proof}

\subsection{Sharpness of the loss bound for zero initial momentum}

On $F(x)=x^2/2$, the critical linearization has a contracting mode
as well as an alternating one. Could the usual initialization
$m_0=0$ suppress the slow mode and give a faster rate?

\begin{proposition}\label{prop:matching}
At $z=z_S$ every sufficiently small nonzero scalar start with $m_0=0$
satisfies $|x_k|=\Theta((k+1)^{-1})$.
\end{proposition}
\begin{proof}
In coordinates $(x,p)$ the linear part is
\[
 \begin{pmatrix}
   1-\alpha&\beta\\ -\alpha(1-\alpha)&\beta(1-\alpha)
 \end{pmatrix}.
\]
Its eigenpairs are $(-1,(1,-h))$ and $(\rho,(1,r))$, with
$\rho=\beta/(1+2\beta)$ and $r=(1+\beta)/[\beta(1+2\beta)]$.
Write $(x,p)=e(1,-h)+j(1,r)$. The nonlinear remainder in the
original coordinates is $(1,-\alpha)d$ and is quadratic in the
state by~\eqref{eq:slope}. Initially $p_0=-\alpha x_0$ and
\[
 \left|\frac{j_0}{e_0}\right|=\frac{\alpha-h}{r+\alpha}
       =\frac{2\beta^2}{(1+\beta)(1+2\beta)}<\frac12.
\]
In the cone $|j|\le |e|/2$ we have
$|e^+|\ge |e|-C|e|^2$ and $|j^+|\le\rho|e|/2+C|e|^2$.
Since $\rho<1$, these inequalities preserve the cone for
$3C|e|\le1-\rho$. Choosing $\mathcal H_0$ small enough keeps both modes in this range.
It follows that $1/|e^+|\le1/|e|+2C$. Hence $|x|\ge |e|/2$
cannot decay faster than order $1/k$. The upper bound follows from
Theorem~\ref{thm:critical}.
\end{proof}

\begin{figure}[htbp]\centering
\includegraphics[width=.96\linewidth]{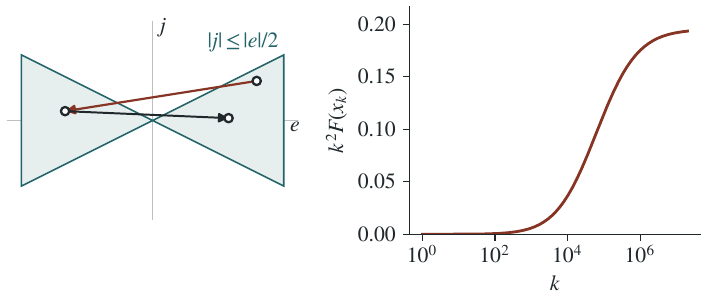}
\caption{At the critical rate the two modes behave differently. The
cone prevents cancellation of the alternating component by the
contracting one. On the right, $k^2F(x_k)$ for the scalar
quadratic with the repeated quintic, $\beta=1/2$, $z=3$, $L=\varepsilon=1$,
$x_0=10^{-3}$ and $m_0=0$. The leveling off is consistent with the
exponent two proved above.}\label{fig:critical}
\end{figure}

For the diagonal model without momentum, Jawanpuria, Garai and
Mishra~\cite[Proposition~11]{mJGM} give the two-cycle. Their
Appendix~E relates the boundary exponent to the leading nonlinear
term. Here the additive $\varepsilon$ in~\eqref{eq:response} gives a
correction of order $v|v|$, and the estimate holds with momentum.
The alternating
solution just above the boundary can also be read from the scalar
response. Opposite states must satisfy
$m=-(1-\beta)x/(1+\beta)$, $v=2x/z_S$, and
$\mathcal U(v)/v=z_S/z$. At $z=z_S+\Delta$ the one-sided analytic
expansion~\eqref{eq:slope} gives a solution
\[
             |x|=\frac{\varepsilon}{2\nu L}\Delta+O(\Delta^2).
\]
The nonzero one-sided slope of the ratio gives local existence by
inversion. The derivative at either point gives the effective step
$z\mathcal U'(v)=z_S-\Delta+O(\Delta^2)$.
The two Jacobians coincide by oddness and are strictly stable by
the scalar test. Thus the cycle attracts nearby states for small
positive $\Delta$. This last calculation does not specify which
zero-momentum starts reach the cycle.

\subsection{Local convergence without convexity}

A neural network loss need not be convex even near a minimizer.
Which part of the argument requires convexity? We show that a small
amount of negative curvature is harmless for $0<z<z_S$. Suppose $F$ is twice continuously
differentiable near a local minimizer, satisfies PL there relative
to its value, and its Hessian there has top eigenvalue at most one.
Fix $0<z<z_S$. If necessary increase $L$ slightly, with the
corresponding changes to $F$ and $z$, keeping the strict inequality.
On a small outer ball we then have
$-\omega I\preceq\nabla^2F\preceq I$ for any sufficiently
small $0<\omega\le1$.

Apply the proof of~\eqref{eq:reverse} to
$F+\omega\norm x^2/2$ with smoothness $1+\omega$. The extra term
on the right of~\eqref{eq:critical-square} is
\[
 \frac{\omega}{2(1+\omega)}\norm{x^+-x-J}^2
                    \le2\omega\norm{x^+-x}^2.
\]
In the interior $w=\sigma g^++\beta u-\alpha S$ and $2g^+=S+J$
show that the three positive squares in~\eqref{eq:cubic} dominate
$\norm w^2$, hence also $\norm{x^+-x}^2$. Choosing $\omega$ small
preserves a geometric decrease. The argument requires $b>0$, so it
does not cover $z=z_S$ without convexity.

For the local argument take an inner ball with radius less than a
quarter of the outer radius. For two points in the inner ball the
auxiliary step after subtracting a tangent has length at most their
distance. It stays in the outer ball, as does the unit gradient step
used to bound $\norm g^2$ by twice the gap. Start within half the
inner radius and choose $\mathcal H_0$ small enough that the geometric
sum of displacement bounds $C\sqrt{\mathcal H_k}$ fits in the
remaining half. At each stage $\mathcal H_k$ bounds the trial
displacement before the comparison is made. Induction therefore
keeps the trial and all earlier points inside the inner ball. The
limit is a minimizer there. For ordinary Nesterov acceleration
under local PL see Feng and Yuan~\cite[Theorem~2.1]{feng2026nag}.

These are conclusions about a neighborhood of a minimum.
During training we seldom know when we are in such a neighborhood.
The same question about a single loss can be asked in a different
way. Given the sequence of gradients we already have, how much of
the curvature charged by a global bound did we actually encounter?

\clearpage
\section{Curvature along the Muon trajectory}\label{ch:filter}

Suppose we have a record of the loss and gradient at every accepted
step of Muon. A global Lipschitz constant would bound the gradient
change along every segment between arbitrary weights. For a record
of $N$ steps we need to account for just $N$ segments. Can we do so
without estimating the Hessian?

Return to the original units. A superscript $+$ denotes the next
iterate. Use $G=\nabla f(X)$, $D=M-G$, $V=G+\beta^2D$, and $X^+=X-S$.
The two quantities we can measure are
\begin{equation}\label{eq:measured}
 B=f(X-S)-f(X)+\ip GS,\qquad J=G^+-G .
\end{equation}
Here $B$ is the first-order Taylor remainder and $J$ is the gradient change.
When $f$ is twice continuously differentiable they have the exact
representations
\begin{align*}
 B &= \int_0^1(1-t)\ip S{\nabla^2 f(X-tS)S}\,dt,\\
 J &=-\int_0^1\nabla^2 f(X-tS)S\,dt .
\end{align*}
For $S\ne0$, $2B/\norm S^2$ is a weighted mean of directional
curvature. The sign need not be positive. The vector $J$ can have
a large component orthogonal to $S$ even when this mean is zero.

\begin{example}[Two losses that agree on the entire segment]
Consider $f_a(x,y)=(y-ax)^2/2+x$ and
$f_{-a}(x,y)=(y+ax)^2/2+x$, with $a>0$.
Along $y=0$ the values coincide and at the origin both gradients
are $(1,0)$. From the origin take $S=(s,0)$ with $s>0$. Both give
$B=a^2s^2/2$. The changes in gradient are
$(-a^2s,as)$ and $(-a^2s,-as)$. Even the lengths of the two changes
agree. If $D$ has a positive second component, which loss will leave
the smaller error after the update?
\end{example}

\begin{figure}[htbp]\centering
\includegraphics[width=.96\linewidth]{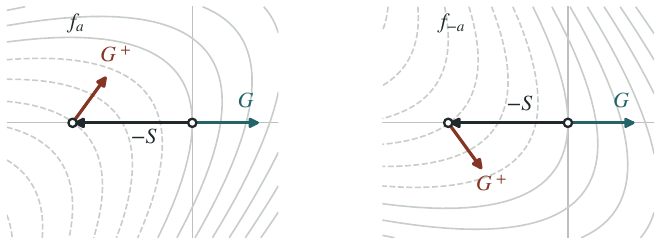}
\caption{The two losses on the same proposed step. Contours tilt
in opposite directions. The endpoint gradients have equal lengths,
but different components perpendicular to the step. With positive momentum and a common
prior average above the horizontal axis, the left gradient lies closer
to the new average.}\label{fig:twoloss}
\end{figure}

\subsection{Dynamics of the momentum error}

Which component of $J$ determines whether the gradient moves closer
to the new average? The new error is $D^+=\beta D-J$, so
\begin{equation}\label{eq:cross}
 \norm{D^+}^2-\beta^2\norm D^2=\norm J^2-2\beta\ip DJ .
\end{equation}
When $\beta>0$ the first loss in the example gives the smaller error.
This comparison holds for a given displacement, independently
of which optimizer proposed it. In a Muon step the same $D$ also
determines part of the direction through $V$.

One way to bound the effect over time is to treat the recursion for
$D$ as a linear filter. A persistent input $J$ leads to a steady
error $-J/(1-\beta)$. If $J$ alternates sign at every step, the
alternating solution has amplitude $\norm J/(1+\beta)$. Replacing both
responses by the first can make a poor estimate at high momentum.

\begin{figure}[htbp]\centering
\includegraphics[width=.96\linewidth]{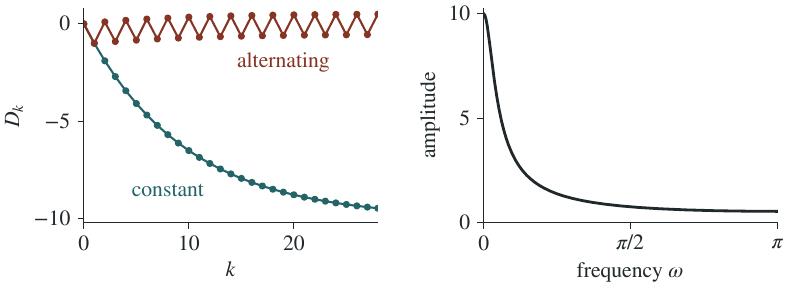}
\caption{Two inputs of unit magnitude to $D^+=\beta D-J$ with zero
initial error and $\beta=0.9$. Right, the steady amplitude for a
complex sinusoid $J_k=e^{i\omega k}$ is
$1/|e^{i\omega}-\beta|$. The worst gain occurs at frequency zero.
This is a calculation about the filter alone.}
\end{figure}

We can keep the distinction without decomposing the signal into
frequencies. Let $T=D^+-D$ and write $J=-(1-\beta)D-T$.
Expanding the square gives
\begin{equation}\label{eq:filter-identity}
 \norm J^2-\beta\norm T^2=(1-\beta)^2\norm D^2
      +(1-\beta)(\norm{D^+}^2-\norm D^2).
\end{equation}
Summing over the first $N$ steps gives
\[
 \sum_{k<N}(\norm{J_k}^2-\beta\norm{T_k}^2)
 =(1-\beta)^2\sum_{k<N}\norm{D_k}^2
 +(1-\beta)(\norm{D_N}^2-\norm{D_0}^2).
\]
For $D_0=0$ the sum on the left is nonnegative for every $N$.
This hard IQC follows from the momentum recursion for \emph{any}
sequence of gradient changes. With $M_0=0$ we have $D_0=-G_0$,
so we keep the initial term.

\subsection{A convergence criterion for a constant learning rate}

Keep the original step $S=\eta U$ with fixed $\eta>0$.
Write $W=\ip VS$. This quantity is nonnegative by
Proposition~\ref{prop:gain}. If $G=V$ and the first-order model
were exact, $W$ would be the entire decrease in loss.
How much remains after accounting for curvature and momentum?
We now need an \emph{upper} bound on their combined effect.
We can check it on a recorded trajectory.

\begin{proposition}[A finite-horizon test]\label{thm:filter}
Use a fixed differentiable loss $f\ge f_*$, exact gradients and
$0\le\beta<1$. Suppose $w>0$ and $\tau>0$. If
\begin{equation}\label{eq:filtered}
 \sum_{k<N}\left[B_k+\frac{\beta^2}{2(1-\beta)}
   \left(w\big(\norm{J_k}^2-\beta\norm{T_k}^2\big)
                       +\frac{\norm{S_k}^2}{w}\right)\right]
      \le (1-\tau)\sum_{k<N}W_k ,
\end{equation}
then
\[
  \tau\sum_{k<N}W_k\le f(X_0)-f_*+\frac{\beta^2w}{2}\norm{D_0}^2 .
\]
For either finite polynomial, if the test holds for every $N$ with
the same $w,\tau$, then $\sum_k\norm{G_k}^2<\infty$ and $G_k\to0$.
\end{proposition}
\begin{proof}
The loss satisfies $f^+-f=B-W+\beta^2\ip DS$. Use
\[
 2\ip DS\le(1-\beta)w\norm D^2+\frac{\norm S^2}{(1-\beta)w}.
\]
Substitution from~\eqref{eq:filter-identity} moves a difference of
squared errors to the left. With storage function
$E=f-f_*+\beta^2w\norm D^2/2$ we obtain
\[
 E^+-E+W\le B+\frac{\beta^2}{2(1-\beta)}
       \left[w(\norm J^2-\beta\norm T^2)+\norm S^2/w\right].
\]
Subtracting $W$ from the right side gives the supply rate for $E$.
By~\eqref{eq:filtered} its sum is at most $-\tau\sum_{k<N} W_k$.
Sum the dissipation inequality and use $E_N\ge0$.

If $\sum_k W_k$ is finite, Proposition~\ref{prop:gain} bounds
$\eta l\norm V^2/(\varepsilon+\nu\norm V)$ by $W$. Since this
fraction tends to infinity with $\norm V$, the inputs are bounded.
Applying the same inequality again gives $\sum_k\norm{V_k}^2<\infty$.
To recover the gradients, invert the momentum equations:
\[
 M^+=\frac{V+\beta M}{1+\beta},\qquad
 G=\frac{M^+-\beta M}{1-\beta}.
\]
Convexity of the squared norm gives
$\norm{M^+}^2+\beta(\norm{M^+}^2-\norm M^2)\le\norm V^2$.
Sum to obtain square summability of the averages, then of the gradients.
\end{proof}

The term
$B=\ip S{\int_0^1(G-\nabla f(X-tS))\,dt}$ for a continuously
differentiable loss is a pairing with a segment average. We can
compute that pairing from endpoint losses and the starting gradient. Treating the average as a
signal makes~\eqref{eq:filtered} a quadratic constraint over a finite
horizon. For a fixed rate we must check it on the trajectory.
In Section~\ref{ch:search} we will enforce a related constraint by
choosing the rate.

Increasing $w$ reduces the charge for $\norm S^2$ in~\eqref{eq:filtered},
but increases the initial term $\beta^2 w\norm{M_0-G_0}^2/2$.
In Section~\ref{ch:experiment} we repeat the test with $M_0=G_0$
to isolate the effect of retaining the term $-\beta\norm T^2$.

\subsection{Step selection with a known smoothness bound}

With a global $L$, take $w=1/L$, discard the subtraction, and use
$B\le L\norm S^2/2$, $\norm J\le L\norm S$. The cost on the left of
\eqref{eq:filtered} is bounded by $(L/z_G)\sum_{k<N}\norm{S_k}^2$.
Since $\norm S^2\le\eta\kappa W$, we recover the open interval
$z<z_G$. For equality and the larger interval, Section~\ref{ch:fixed}
retains more of the squared terms.

For a known $L$ we can make a different choice. In
\eqref{eq:fixed-step} maximize the lower estimate
\[
            \eta\ip VU-\frac{L}{z_G}\eta^2\norm U^2
\]
over the rate on the current ray. The answer, for $U\ne0$, is
\[
 \eta_k=\frac{z_G}{2L}\frac{\ip VU}{\norm U^2},\qquad
 \mathcal E_k-\mathcal E_{k+1}\ge
       \frac{z_G}{4L}\frac{\langle V,U\rangle^2}{\norm U^2}.
\]
The fraction on the right is exactly the squared norm of the
projection in~\eqref{eq:projection}. Even a very large upper gain
$\kappa$ no longer appears in the choice.
Demidovich et al.~\cite[Theorem~4.2 and Appendix~B]{mDist} also
scale the direction using $L$ and control the squared momentum
error. Their last-iterate loss bound assumes star-convexity and
a bounded initial sublevel set.

For a network satisfying the hypotheses of Proposition~\ref{prop:attention},
no such global $L$ exists. A test of the first $N$ steps says nothing
by itself about step $N+1$. Can we choose the next step so that a
quadratic constraint continues to hold when we include it in the sum?

\section{A line search based on an integral quadratic constraint}\label{ch:search}

How far should we move along $-U$? The rate at the end of
Section~\ref{ch:filter} has two factors. The first, $z_G/(2L)$,
requires a global smoothness bound. The second is the length
multiplier that projects $V$ onto the line through $U$. We already
know this multiplier at the start of a step. Keep it and search
over the first factor, calling it $h$,
\[
 \rho=\frac{\ip{V}{U}}{\norm U^2},\qquad P=\rho U,\qquad
 S=hP,\qquad \boxed{\eta=h\rho}.
\]
For $U=0$ take $\rho=0$. Otherwise $\rho>0$ for the Muon maps under
consideration. Varying $h>0$ then covers the entire ray of Muon steps.
Every matrix gets the \emph{same} learning rate $\eta$. We can try
several rates without repeating a single Newton--Schulz iteration.
The attraction of using $h$ as the search variable is the identity
\[
          \ip{V}{S}=h\norm P^2=\frac{\norm S^2}{h}.
\]
It puts the linear prediction from $V$ and the squared length of the
step in a fixed proportion, whatever the singular values in the
different blocks.

We can also project in each block separately, taking
$P_b=\rho_b U_b$ with $\rho_b=\ip{V_b}{U_b}/\nF{U_b}^2$ and the same
zero convention. We then choose all the rates $\eta_b=h\rho_b$ in
one search over $h$. Both choices satisfy~\eqref{eq:projection}.
The identity $\ip VP=\norm P^2$ will determine the test. The lower
bound $\norm P\ge c\norm V$ enters only when we ask how large the
gradient can be.

Lau, Long and Su~\cite[Sec.~3.4.2]{ePG} analyze Armijo
backtracking~\cite{armijo} on the polar direction without momentum
to motivate the explicit scaling used by PolarGrad.
Shulgin et al.~\cite[Appendix~D]{shulginPolar} compare exact line
search with tuned steps on matrix quadratics. AdaGO~\cite{eAdaGo} and OptMuon~\cite{lopt}
choose a scale from the gradient history. With momentum even a
small step along $-P$ can increase the loss.

\subsection{A dissipation inequality for trial steps}

Fix the state at the beginning of iteration $k$ and suppress the index
on $X,M,G$ and the directions. Write $f^+=f(X-hP)$ and recall
$D=M-G$, $V=G+\beta^2D$. The measurements $B,J$ in~\eqref{eq:measured}
give two exact relations,
\begin{align*}
 f^+-f(X)&=B-h\norm P^2+h\beta^2\ip DP,\\
 \norm{D^+}^2&=\beta^2\norm D^2+
                    \bigl(\norm J^2-2\beta\ip DJ\bigr).
\end{align*}
If $\beta^2\ip DP>\norm P^2$, the directional
derivative along $-P$ is positive. But in the second line the squared
error contracts by a factor $\beta^2$ when $J=0$. Can that contraction
compensate for the troublesome inner product?

Let $t_k$ be the first trial size. We will allow $0<h\le t_k$ and
let the next first trial grow to at most $rh$, with $r\ge1$.
The term to control is proportional to $h$. Accordingly, try a
storage function with a coefficient proportional to $t_k$,
\[
 E_k(a)=f(X_k)-f_*+a t_k\norm{D_k}^2,\qquad a>0,
\]
where $f_*$ is any lower bound on $f$. On a step of size $h$ the
change in the last term is bounded above by
\begin{align*}
 a t_{k+1}\norm{D^+}^2-a t_k\norm D^2
 &\le ah\bigl(r\norm{D^+}^2-\norm D^2\bigr)\\
 &=-ah(1-r\beta^2)\norm D^2
      +arh\bigl(\norm J^2-2\beta\ip DJ\bigr).
\end{align*}
This is why we restrict the growth of the next trial. Choose
\[
            \gamma=1-r\beta^2>0,\qquad a=1/\gamma.
\]
Now the coefficients of $-\norm D^2$ and $-\norm P^2$ agree.
Writing $E_k=E_k(1/\gamma)$, set
\begin{equation}
 Q=\norm P^2+\norm D^2,\qquad
 C(h)=B+\frac{rh}{\gamma}\bigl(\norm J^2-2\beta\ip DJ\bigr).
 \label{eq:search-cost}
\end{equation}
The two changes add to give
\begin{equation}
 E_{k+1}-E_k
 \le C(h)-h\bigl(Q-\beta^2\ip DP\bigr)
 \le C(h)-\tfrac12 hQ .
 \label{eq:search-storage}
\end{equation}
The last inequality uses $2\ip DP\le Q$ and $0\le\beta<1$.
The supply rate $C(h)-hQ/2$ tells us how to test a trial. If
$C(h)\le hQ/4$, then $E_k$ decreases by at least $hQ/4$.
We have divided $hQ/2$ equally between the trial cost and the
guaranteed decrease in $E_k$.

Bensaid, Po\"ette and Turpault~\cite[Sec.~2, (13)--(14), and Theorem~3.7]{bpt}
use a Lyapunov function for heavy-ball backtracking. Their momentum
coefficient varies with the trial step. Here $\beta$ stays fixed and
we measure the change in $D$. If a step costs less than its allowance,
we can save part of the difference in a scalar $R_k$.

\subsection{Backtracking with a cumulative constraint}

Use exact gradients of one fixed objective throughout. Choose
$X_0,M_0$, a cap $t_0>0$, $0\le\beta<1$, $r\ge1$ with
$\gamma=1-r\beta^2>0$, and a fraction $0\le\lambda\le1$.
Set $R_0=0$ and evaluate $f(X_0),G_0=\nabla f(X_0)$.

\begin{enumerate}
\item \textbf{Form the direction once.} At $(X,M,G)=(X_k,M_k,G_k)$
compute
\[
 D=M-G,\quad M^+=\beta M+(1-\beta)G,\quad
 V=(1-\beta)G+\beta M^+,\quad U_b=\Phi(V_b).
\]
Obtain $P$ by the common or separate projections above. Set
$Q=\norm P^2+\norm D^2$ and start with $h=t_k$.

\item \textbf{Try a step.} At $X^+=X-hP$ evaluate $f^+,G^+$ and form
\[
          B=f^+-f(X)+h\ip GP,\qquad J=G^+-G.
\]
Accept the first trial satisfying
\begin{equation}
 \boxed{\displaystyle
 C(h)=B+\frac{rh}{\gamma}\bigl(\norm J^2-2\beta\ip DJ\bigr)
           \ \le\ \frac{hQ}{4}+R_k .}
 \label{eq:search-test}
\end{equation}
On failure replace $h$ by $h/2$ and repeat this trial step.
Keep $X,M,M^+,P,Q,D$ and $R_k$ fixed during all retries.

\item \textbf{Advance once.} Set $h_k=h$, $Q_k=Q$, $C_k=C(h)$ and
$(X_{k+1},M_{k+1})=(X^+,M^+)$. Keep $f^+,G^+$ for the next iteration.
Update the first trial size and the unused allowance by
\begin{equation}
 t_{k+1}=\min(t_0,rh_k),\qquad
 R_{k+1}=\lambda\bigl(R_k+h_k Q_k/4-C_k\bigr).
 \label{eq:search-update}
\end{equation}
\end{enumerate}

If $P=0$, the first trial passes with $B=J=0$. The moving average
still advances. Indeed $V=0$ can result from cancellation between
$G$ and $\beta^2D$ while $G\ne0$.

At fixed $h$ and $B$ we can see exactly which gradient changes pass.
Completing the square in~\eqref{eq:search-test} gives
\begin{equation}
 \norm{J-\beta D}^2
 \le \beta^2\norm D^2+\frac{\gamma}{r}
                  \left(\frac Q4+\frac{R_k-B}{h}\right).
 \label{eq:search-disk}
\end{equation}
When the right side is nonnegative we get a ball centered at
$\beta D$. Its center is the change $J$ that would bring the new
gradient exactly to $M^+$. A negative right side rules out every
$J$. Two changes of equal length can give opposite decisions.

\begin{figure}[htbp]\centering
\includegraphics[width=.96\linewidth]{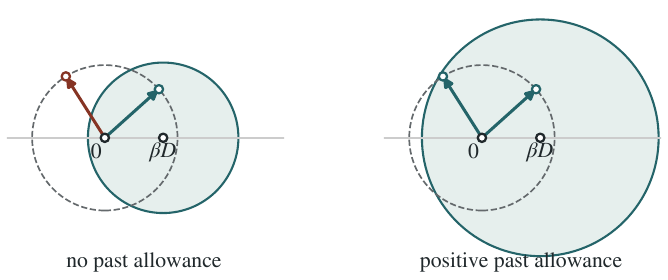}
\caption{The accepted gradient changes $J$ form a disk in this plane.
The dashed circle fixes $\norm J$. On the left just one of the two
marked changes passes. A positive $R_k$ increases the radius while
keeping the center fixed, admitting both on the right.}\label{fig:disk}
\end{figure}

\begin{example}[Opposite decisions on the same search line]\label{ex:direction}
Suppose two losses agree along the entire search line and give the
same $\norm J$. Can the same Muon step pass for one and fail for
the other? View $(x,y)$ as a single column. For $0<\beta<1$ consider
\[
  f_\pm(x,y)=x-\beta^2y+\tfrac12\big((x\mp y)^2+y^2\big).
\]
These strongly convex quadratics have the same Hessian eigenvalues.
At the origin $G=(1,-\beta^2)$. Choose $M=G+(0,1)$, so $D=(0,1)$
and $V=(1,0)$. On a column the Muon direction is a positive multiple
of $V$, hence $P=V$ and $Q=2$. Both losses agree along the entire
search line. At $(-h,0)$ they give $B=h^2/2$ and
$J_\pm=(-h,\pm h)$.

With $R_0=0$, take the first trial size to be the positive solution of
$h/2+2(r/\gamma)h^2=1/2$. The left side increases from zero to
infinity, so this choice is unique. Then
\[
       \frac{C_\pm(h)}h=\frac12\mp\frac{2r\beta h}{\gamma}.
\]
The trial passes for $f_+$ and fails for $f_-$. Any decision using
only the initial state, the loss along the line and $\norm J$ must
give the same answer for both. The sign of $\ip DJ$ distinguishes them.
\end{example}

\paragraph{Accumulation of unused allowances.}
How does a decision at one iteration affect the next?
The update~\eqref{eq:search-update} retains a fraction of a
nonnegative quantity, so $0\le R_{k+1}\le R_k+h_kQ_k/4-C_k$.
Summing from $R_0=0$ proves the constraint on every prefix,
\begin{equation}
          \sum_{k<N} C_k + R_N\le \frac14\sum_{k<N}h_k Q_k .
 \label{eq:search-prefix}
\end{equation}
With $\lambda=0$ each step must satisfy its own inequality. With
$\lambda=1$ the display is an equality, and the next trial passes
precisely when adding it preserves the cumulative inequality
$\sum C_k\le\sum h_k Q_k/4$. Nonmonotone line searches allow a loss increase by comparing
with a recent maximum~\cite{gll} or a weighted mean of earlier
losses~\cite[(1.2), (1.4)--(1.6)]{zhanghager}. What is averaged here?
Let $a_k=\sum_{j<k}(C_j-h_jQ_j/4)$ be the accumulated excess
cost and set $\bar a_k=a_k+R_k$. The test and update then read
\[
 a_{k+1}\le\bar a_k,\qquad
 \bar a_{k+1}=\lambda\bar a_k+(1-\lambda)a_{k+1}.
\]
The search averages the accumulated excess cost.

\begin{example}[When the two tests disagree]\label{ex:search-credit}
Take $f(x)=x^2/2$, $X_0=16$, $M_0=0$, $\beta=1/2$ and
$r=t_0=\lambda=1$. In one dimension $P=V$. The first three trials,
all at $h=1$, give
\[
\begin{array}{c|rrrrr|rr}
 k & X_k & D_k & P_k & B_k & J_k & C_k & Q_k/4\\ \hline
 0 &16&-16&12&72&-12&8&100\\
 1 & 4&  4& 5&25/2&-5&145/2&41/4\\
 2 &-1&  7&3/4&9/32&-3/4&257/32&793/64
\end{array}
\]
In the first row $C_0=72+\frac43(144-192)=8$. The remaining
$R_1=92$ permits the second step, which would fail with $\lambda=0$
since $145/2>41/4$. The third step passes even on its own, though it
takes $X$ from $-1$ to $-7/4$ and increases the loss.
\end{example}

\subsubsection*{Quadratic form of the acceptance criterion}

The term $B_k$ contains two loss values. How can it enter a
quadratic form? For a continuously differentiable loss, subtract the
average gradient along the trial segment from the initial gradient,
\[
 Z_k=\int_0^1\bigl(G_k-\nabla f(X_k-s h_k P_k)\bigr)\,ds,
 \qquad B_k=h_k\ip{P_k}{Z_k}.
\]
The second identity follows by integration along the segment.
The two loss values and $G_k$ give the inner product directly.
With $z_k=(P_k,D_k,J_k,Z_k)$, \eqref{eq:search-prefix} becomes
\begin{equation}
 \sum_{k<N} h_k\ip{z_k}{\Pi z_k}\ge R_N\ge0,\qquad
 \Pi=
 \begin{pmatrix}
  1/4&0&0&-1/2\\
  0&1/4&r\beta/\gamma&0\\
  0&r\beta/\gamma&-r/\gamma&0\\
  -1/2&0&0&0
 \end{pmatrix},
 \label{eq:search-iqc}
\end{equation}
where each entry multiplies the identity on parameter space.
Expanding one term gives
\[
 h_k\ip{z_k}{\Pi z_k}
 =h_kQ_k/4-B_k-\frac{rh_k}{\gamma}
       \bigl(\norm{J_k}^2-2\beta\ip{D_k}{J_k}\bigr)
 =h_kQ_k/4-C_k .
\]
The filter identity~\eqref{eq:filter-identity} holds for every trial.
What makes~\eqref{eq:search-iqc} a hard IQC~\cite[Definition~3]{mLRP}
on $\sqrt{h_k}\,z_k$? The search accepts a negative summand only
when the unused allowance $R_k$ covers the excess cost $C_k-h_kQ_k/4$.

Why keep track of $R_k$ in the convergence proof? On the second
step of Example~\ref{ex:search-credit}, the loss falls but
$\norm D$ rises from $4$ to $7$. Substitution gives $E_2>E_1$.
The storage function $E_k$ can therefore increase on an accepted
step. The decrease in $R_k$ more than offsets this increase.
We will show that the Lyapunov function $E_k+R_k$ decreases by at
least $h_kQ_k/4$ on every accepted step.

\subsection{Termination and convergence of the line search}

Does halving always produce an acceptable step? Even if it does,
the accepted $h_k$ might shrink so fast that $\sum_k h_k<\infty$.
Then a bound on $\sum_k h_k\norm{G_k}^2$ would tell us little about
the gradients. To exclude this possibility we will need a fact about
the rejected trials.

\begin{theorem}[Convergence of the adaptive search]\label{thm:search}
Let $f$ be differentiable on a finite-dimensional Euclidean space,
with $f\ge f_*$ and locally Lipschitz gradient. Use the search above
with~\eqref{eq:projection} for a fixed $0<c\le1$. Write
\[
 E_k=f(X_k)-f_*+\frac{t_k}{\gamma}\norm{D_k}^2,\qquad
 A=4E_0,\qquad K=\frac{2}{c^2},\qquad H_N=\sum_{k<N}h_k.
\]
Every search terminates. The sum $H_N$ of the accepted step sizes
$h_k$ tends to infinity. For every $N\ge1$,
\begin{equation}
 \sum_{k<N}h_k Q_k\le A,\qquad
 \sum_{k<N}h_k\norm{G_k}^2\le KA,\qquad
 \min_{k<N}\norm{G_k}^2\le\frac{KA}{H_N}.
 \label{eq:search-best}
\end{equation}
We have $\liminf_k\norm{G_k}=0$, and every finite accumulation point
of $(X_k)$ is stationary.
Moreover $G_k\to0$ under either of the following additional conditions,
\begin{enumerate}
\item[(i)] $X\mapsto\norm{\nabla f(X)}$ is uniformly continuous on
the set $\{X_k:k\ge0\}$,
\item[(ii)] $\displaystyle\sum_{k\ge0}\frac{\norm{J_k}^2}{h_k}<\infty$.
\end{enumerate}
\end{theorem}

\begin{proof}
\emph{Termination of backtracking.}
Suppose the gradient has Lipschitz constant $L>0$ on the segment
from $X$ to $X-hP$. At a fraction $s$ of the way along this segment
the change in gradient is at most $Lsh\norm P$. Integrating and
then evaluating at $s=1$ gives the two bounds
\[
 B\le \tfrac12 Lh^2\norm P^2,\qquad \norm J\le Lh\norm P.
\]
For the purpose of guaranteeing acceptance we may take the worst
sign for the inner product in $C(h)$. Thus
\[
 \frac{C(h)}h\le
 \frac{Lh}{2}\norm P^2+\frac r\gamma(Lh)^2\norm P^2+
                 \frac{r\beta}{\gamma}Lh\,Q.
\]
In particular, a sufficient condition for acceptance is
\begin{equation}
                         8rhL\le\gamma .
 \label{eq:search-small}
\end{equation}
Indeed, using $\gamma\le1$ and $r\ge1$, the three terms are at most
$\norm P^2/16$, $\norm P^2/64$ and $Q/8$. Their sum is less than
$Q/4$ for $Q>0$, and $Q=0$ passes directly. For small enough $h$
the segment stays in a neighborhood of $X$ on which one finite $L$
works. Halving therefore terminates. The search never needs $L$.

\medskip
\noindent\emph{Decrease of the Lyapunov function.}
Add~\eqref{eq:search-storage} to the inequality for $R_{k+1}-R_k$.
This gives
\[
 E_{k+1}+R_{k+1}\le E_k+R_k-\tfrac14 h_k Q_k .
\]
The left side is nonnegative, so summing gives $\sum_{k<N}h_k Q_k\le
4E_0$. We could also have summed~\eqref{eq:search-storage} first and
used only the prefix constraint~\eqref{eq:search-prefix}.
Now use the second part of~\eqref{eq:projection} for the first time,
\[
 \norm G^2=\norm{V-\beta^2D}^2
 \le 2\norm V^2+2\beta^4\norm D^2
 \le \frac{2}{c^2}Q .
\]
This yields the second bound in~\eqref{eq:search-best}. The minimum
is at most the average with weights $h_k/H_N$, proving the third.

\medskip
\noindent\emph{A lower bound from the last rejected trial.}
By Cauchy--Schwarz the length of the accepted path through $X_N$
satisfies
\begin{equation}
 \sum_{k<N}\norm{X_{k+1}-X_k}
 =\sum_{k<N}h_k\norm{P_k}
 \le\sqrt{H_N\sum_{k<N}h_k\norm{P_k}^2}
 \le\sqrt{A H_N}.
 \label{eq:search-length}
\end{equation}
Suppose $H_N\le T<\infty$ for all $N$. Then the accepted iterates
stay in a compact ball. To get a lower bound on $h_k$ we also need
to know where a trial \emph{failed}. If iteration $k$ used even
one halving, the last failed trial was exactly $2h_k$. Its endpoint
$Y_k=X_k-2h_kP_k$ satisfies
\begin{equation}
 \norm{Y_k-X_0}
 \le\sum_{j<k}h_j\norm{P_j}+2h_k\norm{P_k}
 \le 2\sqrt{A H_{k+1}}\le2\sqrt{AT}.
 \label{eq:search-double}
\end{equation}
Earlier trials may have gone much farther.

\begin{figure}[htbp]\centering
\includegraphics[width=.96\linewidth]{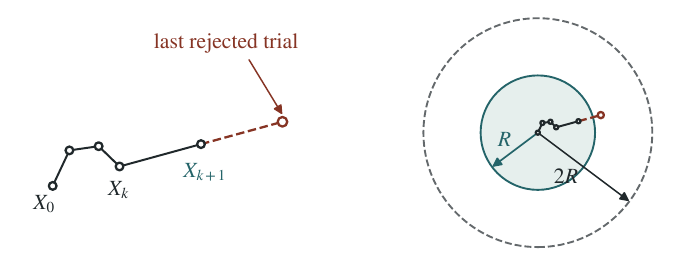}
\caption{If $H_N\le T$ for all $N$, the total length of
the accepted path would be at most $R=\sqrt{AT}$. Doubling its final
segment puts the rejected point within $2R$ of $X_0$. Earlier
rejected trials need not lie in either ball.}\label{fig:ball}
\end{figure}

Take a common Lipschitz constant $L>0$ for the gradient on the
closed ball of radius $2\sqrt{AT}$ about $X_0$. Such a constant
exists by compactness and convexity. Indeed a finite cover by
neighborhoods of local Lipschitz continuity gives a largest local
constant. Subdivide any segment in the ball finely enough that
each piece lies in one neighborhood, and sum along the segment.

The whole segment to $Y_k$ is in this ball. Since $2h_k$ failed,
\eqref{eq:search-small} forces $h_k>\gamma/(16rL)$. On iterations
with no halving, $h_k=t_k$, which equals $t_0$ for $k=0$ and is
at least $h_{k-1}$ thereafter. Hence by induction
\[
             h_k\ge\min\{t_0,\gamma/(16rL)\}>0 .
\]
This contradicts $H_N\le T$. We obtained the compact ball by
assuming $\sum_k h_k<\infty$, so the argument also applies to
runs whose parameters escape to infinity.

\medskip
\noindent\emph{Stationarity of accumulation points.}
An early zero gradient would make the minimum in~\eqref{eq:search-best}
zero forever. What we need here is a statement about every tail.
Since $\sum_k h_k\norm{G_k}^2<\infty$ and $\sum_k h_k=\infty$,
for every $e>0$ there are arbitrarily late visits to
$\norm{G_k}<e$. Fix $e$ and let $i=i(n)$ be the last such index
at or before $n$, defined for all sufficiently large $n$.
Then $i(n)\to\infty$.

How far could the parameters have moved since this visit?
If $i=n$ the distance is zero. Otherwise the first step has length
\[
 h_i\norm{P_i}\le\sqrt{t_0 h_i Q_i}\longrightarrow0
\]
because $\sum_k h_k Q_k<\infty$. On all remaining steps up to $n$
the gradient norm at the start of the step is at least $e$. Thus
\[
 \sum_{i<k<n}h_k\norm{P_k}
 \le \frac1e\sum_{i<k<n}h_k\norm{G_k}\norm{P_k}
 \le \frac{\sqrt K}{e}\sum_{k>i} h_k Q_k
 \longrightarrow0 .
\]
Consequently $\norm{X_n-X_{i(n)}}\to0$ for each fixed $e$.
If $X_{n_j}\to\bar X$, then $X_{i(n_j)}\to\bar X$ as well,
and continuity gives $\norm{\nabla f(\bar X)}\le e$. Letting
$e\downarrow0$ proves stationarity. Under condition~(i) the same
distance estimate gives $\limsup_n\norm{G_n}\le e$ along the
entire sequence. Again let $e\downarrow0$.

\medskip
\noindent\emph{Convergence of the gradient sequence.}
Under condition~(ii) we can sum the variation of the squared norm.
Expand $G_{k+1}=G_k+J_k$ and apply Young's inequality to get
\begin{align*}
 \left|\norm{G_{k+1}}^2-\norm{G_k}^2\right|
 &\le 2\norm{G_k}\norm{J_k}+\norm{J_k}^2\\
 &\le h_k\norm{G_k}^2+(1+t_0)\frac{\norm{J_k}^2}{h_k}.
\end{align*}
The right side is summable. Hence $\norm{G_k}^2$ has a limit,
and the arbitrarily late small gradients force it to be zero.
\end{proof}

For a bounded run, continuity on the compact closure of the iterates
gives condition~(i). An example of a trajectory bound that gives
condition~(ii) is
\[
 \sum_{k<N}\frac{\norm{J_k}^2}{h_k}
 \le C_0+C_1\sum_{k<N}h_k\norm{P_k}^2
 \qquad\text{for all }N
\]
with fixed finite $C_0,C_1\ge0$. The right side is at most
$C_0+C_1 A$. This is an additional assumption. The acceptance
test weights $\norm{J_k}^2$ by $h_k$, whereas this estimate weights
it by $1/h_k$.

\subsection{Iteration and gradient evaluation bounds}

We can compute $H_N$ from the accepted steps. To obtain a bound in
terms of $N$ alone, we need to know how fast the local Lipschitz
constant can grow. Zhang and Hong~\cite[Theorem~3.3]{zhanghong}
obtain the exponent below for an Armijo search with gradient-related
directions and a distance limit. Here the accepted path determines a
ball containing the last rejected trial, even when the loss increases.

\begin{corollary}[Polynomial growth on balls]\label{cor:search-rate}
In Theorem~\ref{thm:search} suppose that on every ball of radius $2s$
about $X_0$, $s\ge0$, the gradient admits the Lipschitz constant
$L_0(1+s)^p$, with $L_0>0$ and $p$ a nonnegative integer. Put
\[
 d=\min\left\{t_0,\frac{\gamma}{16rL_0}\right\},
 \qquad m_N=\min_{k<N}\norm{G_k}.
\]
For $N\ge1$,
\begin{align}
 Nd&\le H_N(1+\sqrt{A H_N})^p, \label{eq:search-clock}\\
 Nd\,m_N^{2+p}&\le KA\bigl(\norm{G_0}+A\sqrt K\bigr)^p .
 \label{eq:search-rate}
\end{align}
In particular $m_N=O(N^{-1/(2+p)})$.
\end{corollary}

\begin{proof}
On a step with a rejection,~\eqref{eq:search-double} puts the last
failed trial in the ball with $s=\sqrt{A H_{k+1}}$. Applying
\eqref{eq:search-small} to this failure gives
\[
 h_k\ge \frac{d}{(1+\sqrt{A H_{k+1}})^p}.
\]
The right side is nonincreasing in $k$, so the same bound propagates
through steps without a rejection, starting from $t_0\ge d$.
Use $H_{k+1}\le H_N$ and sum to get~\eqref{eq:search-clock}.
To eliminate $H_N$, keep $m_N\sqrt{H_N}$ together,
\[
 Nd\,m_N^{2+p}
 \le (H_Nm_N^2)\bigl(m_N+\sqrt A\,m_N\sqrt{H_N}\bigr)^p .
\]
By~\eqref{eq:search-best} the first factor is at most $KA$, and
$m_N\le\norm{G_0}$. These give~\eqref{eq:search-rate}, including
the case $p=0$ in which the power factor is one.
\end{proof}

How many full gradients does this cost? Let $b_k$ count the
rejections at iteration $k$. As in~\cite[Appendix~D, (48)]{bpt},
$2^{b_k}=t_k/h_k$. Using
$t_k\le rh_{k-1}$ for $k\ge1$ makes the product telescope,
\[
 2^{\sum_{k<N}b_k}=\prod_{k<N}\frac{t_k}{h_k}
 \le \frac{t_0r^{N-1}}{h_{N-1}}.
\]
Insert the lower bound on $h_{N-1}$ from the proof and use
$H_N\le Nt_0$. This gives
\begin{equation}
 \sum_{k<N}b_k\le (N-1)\log_2 r+\log_2(t_0/d)
                  +p\log_2(1+\sqrt{A Nt_0}).
 \label{eq:search-rejections}
\end{equation}
Counting the initial evaluation, one per accepted step and one per
rejection gives at most $1+N+\sum_{k<N}b_k$ full gradients. Thus the
number of evaluations grows at most linearly in $N$. In particular,
$O(\varepsilon^{-(2+p)})$ full gradients suffice to encounter
$\norm G\le\varepsilon$ as $\varepsilon\downarrow0$. With $p=0$
we recover the familiar $O(N^{-1/2})$ bound on the smallest gradient norm so far.

Even polynomial growth leaves open the possibility of very short
steps at large distances. Appendix~\ref{app:spikes} gives a $C^\infty$
scalar loss with $p=2$ whose gradient is not globally Lipschitz.
For this loss and a positive momentum parameter, the iterates escape
and the gradient norm returns above a fixed threshold arbitrarily late. Every accepted step passes with $R_k=0$.
The rate concerns the smallest gradient observed so far.

\clearpage
\subsection{Convergence of the loss to its infimum}

Suppose we can answer a question about the loss alone. On the part
of the parameter space accessible to the algorithm, does every
sequence with vanishing gradients approach the optimal value?
This property can hold even if the optimal value is never attained.

\begin{proposition}\label{prop:low}
In Theorem~\ref{thm:search} let $\lambda<1$, $f_*=\inf f$ and let
$\mathcal S$ contain the iterates. Suppose that for every sequence
$Y_j\in\mathcal S$,
\[
 \norm{\nabla f(Y_j)}\to0\quad\Longrightarrow\quad f(Y_j)\to f_*.
\]
Then $f(X_k)\to f_*$. If the infimum is unattained, $\norm{X_k}\to\infty$.
\end{proposition}
\begin{proof}
Let $\sigma_k=R_k+h_kQ_k/4-C_k\ge0$. Adding the allowance update
to~\eqref{eq:search-storage} gives
\[
 E_{k+1}+R_{k+1}\le E_k+R_k-h_kQ_k/4-(1-\lambda)\sigma_k.
\]
Thus $E_k+R_k$ decreases to a limit and $\sum \sigma_k<\infty$.
In particular $R_{k+1}=\lambda \sigma_k\to0$. Since $\sum h_k=\infty$
and $\sum h_kQ_k<\infty$, some subsequence has $Q_k\to0$.
Along it $\norm{D_k}\to0$ and $\norm{G_k}^2\le KQ_k\to0$.
By hypothesis $f(X_k)-f_*\to0$ on this subsequence.
Since $t_k\le t_0$, the limit of $E_k+R_k$ must be zero.
This proves convergence of the loss on the entire run.
Any bounded subsequence would have a further subsequence converging
to a minimizer.
\end{proof}

One choice of $\mathcal S$ is the sublevel set $f-f_*\le E_0$,
intersected with any subspace preserved by the update.

Return to the one-observation example of Section~\ref{ch:training},
$f(a)=\log(1+e^{-a})$. Here $|f'(a)|=1-e^{-f(a)}$, so vanishing
gradient forces the loss to zero even on $\mathcal S=\R$. The search
must therefore send $a$ to $+\infty$. What changes if the logit is
a product of two trainable weights? The gradient with respect to one
can vanish simply because the other is zero. In the next section we
use both restrictions on $\mathcal S$ to handle precisely this issue.

\section{Learning rates for cross-entropy training}\label{ch:experiment}

Rescaling queries and keys can bring two parameter vectors arbitrarily
close while keeping their losses a fixed distance apart. Does this
failure of global smoothness ever force us to change the learning rate?
A bilinear classifier will let us compare the two choices from the
same initial weights. We then return to a transformer and ask how many
gradient evaluations the line search requires.

\subsection{Curvature of the cross-entropy loss}

On one example let $z$ denote the logit vector, $p$ its softmax,
$e_y$ the indicator vector of the label and $J_z$ the Jacobian of
the logits with respect to \emph{all} parameters. Twice differentiating
the loss $\ell$ from~\eqref{eq:train} in a unit direction $d$ gives
\begin{equation}\label{eq:logit}
 D^2(\ell\circ z)[d,d]=
 (J_zd)^\top(\diag(p)-pp^\top)J_zd+
          \ip{p-e_y}{D^2z[d,d]} .
\end{equation}
The first term is a variance. The second need not be positive.
Even a convex function of the logits therefore gives a more difficult
problem as a function of the weights.

\begin{samepage}
\begin{example}[Unbounded curvature at minimizers]\label{ex:logit}
Can a small training loss rule out large curvature? Take two copies of one
prefix with opposite binary labels. In a width-one residual model set
the branch output projections to zero. Let $x$ be the residual scalar
entering a final normalization with stabilizer $\delta>0$ and unit
gain, and let $a,-a$ be the two head weights. The mean loss reduces to
\[
       f(x,a)=\log\!\left(2\cosh\frac{ax}{\sqrt{\delta+x^2}}\right).
\]
At $x=0$ the distribution is uniform, which minimizes this loss.
The full gradient vanishes because the two logit derivatives cancel
before backpropagation. Yet $f_{xx}(0,a)=a^2/\delta$. Even loss and
gradient together do not bound curvature at a minimizer.
\end{example}
\end{samepage}

\subsection{Constant and adaptive learning rates for a bilinear classifier}

Fix the data and the model. Can a single positive learning rate work
from every initialization if we take it small enough? Consider two trainable
columns $Q=(q,p)^\top$ and $K=(k,y)^\top$. Form eight logits indexed
by $s,u\in\{-1,1\}$ and $b\in\{0,1\}$,
\[
                    z_{s,u,b}=s qk+u py-b qy.
\]
Each is a linear function of $QK^\top$. This is a bilinear classifier
with the query--key symmetry of Section~\ref{ch:training}.
Use one common input and the four labels with $b=0$, once each.
The correct logits average to zero. Factoring the sum of exponentials
in~\eqref{eq:train} gives the mean cross-entropy
\begin{equation}\label{eq:bilinear}
 f(Q,K)=\log(2\cosh(qk))+\log(2\cosh(py))+\log(1+e^{-qy}).
\end{equation}
Its infimum is $2\log2$. Approach it with $p=k=0$ and $q=y\to\infty$.
At $k=0$ the second derivative with respect to $k$ is $q^2$.
Training the large weights makes the small ones harder to update.

\begin{theorem}[One loss, two choices of step]\label{thm:bilinear}
Use~\eqref{eq:muon} with full gradients, $0<\beta<1$ and $M_0=0$.
Choose either polynomial and fix one $\varepsilon>0$ for both columns.
For every sufficiently small fixed $\eta>0$ there are initial
weights for which the trajectory is bounded and
$\liminf_j\norm{\nabla f(X_j)}>0$.

Fix any search parameters of Section~\ref{ch:search} with $\lambda<1$.
From the same initial weights, for all sufficiently small $\eta$,
the search with either choice of projection gives
\[
           f(X_j)\to2\log2,\qquad \norm{X_j}\to\infty.
\]
\end{theorem}

The loss is fixed. The initial weights may depend on $\eta$.
Meng et al.~\cite[Theorems~2--3]{meng} obtain cycles for gradient
descent by varying a logistic regression dataset. Gan~\cite[Theorem~3.3]{gan}
gives a small fixed rate for gradient descent on a class of matrix
factorizations. Here even the loss in the product variable $QK^\top$
has no minimizer, so the attainment hypothesis fails.

\begin{proof}
Interchanging the columns and reversing the order of the entries
in each preserves the loss and commutes with both updates. Its fixed
subspace $y=q$, $p=k$ is invariant when momentum has the same symmetry.
Differentiate before imposing this restriction. The two components
of the gradient in the first column are
\begin{equation}\label{eq:bi-grad}
          g_1=k\tanh(qk)-\frac{q}{1+e^{q^2}},\qquad
          g_2=q\tanh(qk).
\end{equation}
The second column has the components in reverse order.
The input columns have equal length, so their normalizations agree.
The polynomial multiplies both by the same positive scalar. Both projections give $P=V$. The search changes
only the length of the joint step.

Appendix~\ref{app:bilinear} constructs the fixed-rate runs in this
subspace. It places the small coordinate near the alternating mode of
Section~\ref{ch:memory}. The initial gaps and gradient norms both tend
to zero as $\eta\downarrow0$. Thus for any fixed search parameters,
$E_0<\log2$ once $\eta$ is small enough.

On the subspace with $f-2\log2\le E_0$, the last term
of~\eqref{eq:bilinear} keeps $|q|$ bounded away from zero.
If $g_2\to0$ along any sequence there, then $qk\to0$ and $k\to0$.
If also $g_1\to0$, then $q/(1+e^{q^2})\to0$, so $|q|\to\infty$.
All three excess loss terms tend to zero.
Proposition~\ref{prop:low} proves the search conclusions.
\end{proof}

The bounded run keeps oscillating. The successful run must escape.
The construction starts the two coordinates at very different scales.
It does not predict how often this happens under random initialization.

For these logits the first derivative grows at most linearly in the
weights and the second is constant. Equation~\eqref{eq:logit} gives
quadratic growth of curvature, so Corollary~\ref{cor:search-rate}
gives $O(N^{-1/4})$ for the smallest gradient norm so far. How does the
calculation change with many attention and feedforward layers?
\subsection{Gradient and Hessian bounds for a transformer}

Consider a finite transformer with $n_{\rm lay}$ layers, trainable token and
position embeddings, causal attention on fixed nonempty key sets,
normalization before each residual branch, a final normalization and
an affine vocabulary head. We use a smooth variant of RMSNorm~\cite[(4)]{rms},
with a positive stabilizer inside the square root and optional learned gains. Each feedforward
branch uses two affine maps with a SiLU activation~\cite{silu} in between, or the
gated variant SwiGLU~\cite{swiglu}. Write $g$ for the number of gated
layers. These assumptions specify one smooth architecture. Fixed
rotations or sharing a parameter across several uses also fit the
calculation.

\begin{proposition}\label{prop:network}
For the mean next-token loss on a finite training set, constants
$C_1,C_2$ depending on the architecture and the data satisfy
\[
 \norm{\nabla f(X)}\le C_1(1+\norm X)^q,\qquad
 \op{\nabla^2 f(X)}\le C_2(1+\norm X)^{2q},\qquad
 q=10n_{\rm lay}+2g+2 .
\]
If all normalizations have fixed gains one can use $q=6n_{\rm lay}+g+1$.
\end{proposition}
\begin{proof}
Write $R=1+\norm X$. To bound the derivatives of each intermediate
tensor, record three exponents $(u,b,c)$ for bounds of order
$R^u,R^b,R^c$ on its value and first two derivatives.
Derivatives are multilinear maps with the induced norm.
Embeddings start at $(1,0,0)$. Addition takes coordinatewise maxima.
The product rule gives, for a bilinear operation on tensors with
exponents $(u,b,c)$ and $(v,e,h)$,
\[
     (u+v,\ \max(b+v,u+e),\ \max(c+v,b+e,u+h)).
\]
A trainable affine map therefore gives
$(u+1,\max(b+1,u),\max(c+1,b))$.

The important operation for depth is normalization. For a row of
width $d$ put $s^2=\delta+\norm x^2/d$ and $N(x)=x/s$. Then
\[
 \norm N\le\sqrt d,\quad
 DN=I/s-xx^\top/(ds^3),\quad \op{DN}\le\delta^{-1/2},\quad
 \op{D^2N}\le6/(\sqrt d\,\delta).
\]
For the last estimate differentiate $DN$ and use
$\norm x\le\sqrt d\,s$ on each term. With a learned gain the
resulting exponents are $(1,b+1,\max(c,2b)+1)$. The incoming
value exponent has disappeared.

The derivatives of row softmax are bounded independently of its
input. The first derivative is $\diag(p)-pp^\top$, with maximum
absolute row sum at most $1/2$. The second derivative on two
directions $v,w$ has entries
\[
 p_j\left[(v_j-\mathbb E_p v)(w_j-\mathbb E_p w)
                          -\operatorname{Cov}_p(v,w)\right].
\]
Cauchy--Schwarz bounds the sum of their absolute values by
$2\norm v\norm w$. Restricting to the allowed keys leaves the argument
unchanged. SiLU, $x/(1+e^{-x})$, has linear growth and bounded first
and second derivatives by direct differentiation.

Let $m=2$ for learned gains and $m=1$ for fixed gains. If a branch
begins with first derivative exponent $b$ and second derivative
exponent at most $2b$, successive applications of the product rule
give the following bounds. The last two rows describe alternative
feedforward branches, each with its own incoming exponent $b$.

\begin{center}\small
\begin{tabular}{@{}lccc@{}}
\toprule
Tensor & Value & First derivative & Second derivative\\
\midrule
Projection after normalization & $m$ & $b+m$ & $2b+m$\\
Attention scores & $2m$ & $b+2m$ & $2b+2m$\\
Attention probabilities & $0$ & $b+2m$ & $2b+4m$\\
Weighted values & $m$ & $b+3m$ & $2b+5m$\\
Attention output & $m+1$ & $b+3m+1$ & $2b+5m+1$\\
\midrule
SiLU feedforward output & $m+1$ & $b+m+1$ & $2b+2m+1$\\
SwiGLU feedforward output & $2m+1$ & $b+2m+1$ & $2b+3m+1$\\
\bottomrule
\end{tabular}
\end{center}
In the last row the activated projection is multiplied entrywise by
another projection before the output map. Each residual addition
preserves the bound $c\le2b$ with the new $b$. A layer adds
$4m+2$ to $b$, plus $m$ for a gate. Add $m$ for the vocabulary
projection after normalization. Finally~\eqref{eq:logit} gives
\[
  \op{\nabla^2(\ell\circ z)}
     \le\tfrac12\op{J_z}^2+\sqrt2\op{D^2 z}.
\]
Average over examples to finish the proof.
\end{proof}

Wang~\cite[Proposition~1 and Sec.~B.2.1]{wangarch} gives polynomial
regularity bounds for normalized networks in a squared-loss analysis.
Here the exponent counts the trainable gains and gated layers. In the ball of radius $2s$ about
$X_0$, use $1+\norm X\le 1+\norm{X_0}+2s$. Thus $p=2q$ works
in Corollary~\ref{cor:search-rate}. For two ungated layers with
fixed gains this gives $p=26$ and an exponent of only $1/28$ for
the smallest gradient norm so far. We would hardly choose a learning rate from
that exponent. For comparison, Roy and Chakraborty~\cite[Theorem~3.1]{roy}
bound the time to a given squared loss for a wide two-layer
ReLU network with fixed output weights. What size of step does the
measured inequality allow when we train all the layers?

\subsection{Full-batch training of a two-layer transformer}

We trained a two-layer causal transformer to predict the next character
in eight sentences. There are 301 prediction targets and 30 possible
characters. Each sequence starts a new context. The model has width
24, two attention heads per layer, feedforward width 48, fixed RMS
normalization and an untied vocabulary head. The data and initialization
are specified in the accompanying scripts.
All 11,616 parameters in 15 matrices are trainable. The same update
rule applies to token and position embeddings, attention projections,
feedforward weights and the output matrix.

We used the repeated quintic with $\varepsilon=5\cdot10^{-9}$,
$\beta=0.9$, $r=1.05$ and $t_0=1$. Each trial evaluated the
whole objective and its gradient, with no dropout or weight decay.
We reused each accepted gradient. The calculations used one CPU
thread and double precision. The initial loss was 4.14 nats per
character and the initial gradient norm was 3.20.
All 15 matrices share one trial size $h$. The common rate is
$\eta=h\rho$, and separate rates are $\eta_b=h\rho_b$. In both
cases one full gradient suffices to test the joint step.
We took $\eta=0.01$ from the sweep with $M_0=G_0$ in
Table~\ref{tab:ratio}. All five runs in Table~\ref{tab:runs}
start with $M_0=0$ and take 200 steps.

\begin{table}[htbp]\centering\small
\caption{Training results from the same initial weights. Each rejected
trial costs an extra gradient. The fixed rate was selected after
examining the runs.}\label{tab:runs}
\begin{tabular}{@{}lrrrr@{}}
\toprule
Learning rate & $\lambda$ & Gradients & Loss & $\norm{\nabla f}$\\
\midrule
Common & 0 & 219 & 0.576 & 0.360\\
Common & $1/2$ & 218 & 0.343 & 0.260\\
Separate by matrix & 0 & 218 & 0.281 & 0.237\\
Separate by matrix & $1/2$ & 217 & 0.097 & 0.094\\
Fixed $\eta=0.01$ & -- & 201 & 0.010 & 0.011\\
\bottomrule
\end{tabular}
\end{table}
\begin{figure}[htbp]\centering
\includegraphics[width=.96\linewidth]{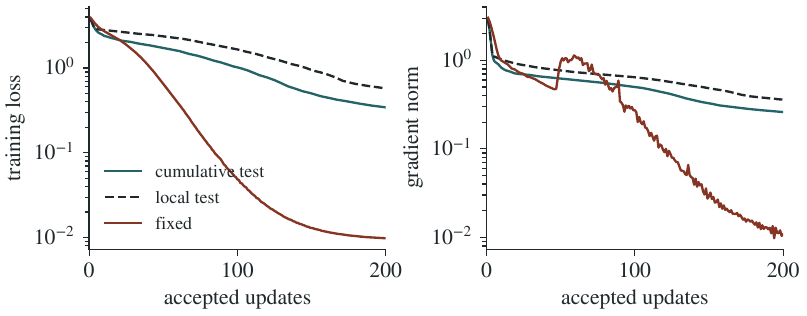}
\caption{Training loss and full gradient norm on logarithmic scales.
The searches with one rate differ only in the fraction of unused
allowance retained. The fixed-rate run reaches a smaller loss in fewer
gradient evaluations.}\label{fig:runs}
\end{figure}

\paragraph{Effect of the cross term.}
Which steps would still pass if we knew only the lengths of $D$ and
$J$ when bounding their inner product? Consider the recorded steps
with separate rates and $\lambda=0$.
If we replace $-2\beta\ip DJ$ in~\eqref{eq:cross} by its upper
bound $2\beta\norm D\norm J$, 72 of the 200 steps fail the resulting
test. Replacing the term by its absolute value excludes only nine.
The size of the inner product matters even when its sign is
unfavorable. The comparison holds the starting points and proposals
fixed. Running the stricter search would change the later points.

\paragraph{Comparison with the local smoothness bound.}
Could~\eqref{eq:search-small} have justified the same steps?
Any Lipschitz constant for the gradient on a nonzero segment is at least
$\max(0,2B/\norm S^2,\norm J/\norm S)$. Fox et al.~\cite{fox}
measure the first quotient in neural network training. With this lower bound
in place of $L$, none of the 200 steps just examined satisfies
the sufficient condition~\eqref{eq:search-small}. The condition
ensures termination of the search. Using it to reject a trial would
be excessively conservative.

\begin{figure}[htbp]\centering
\includegraphics[width=.84\linewidth]{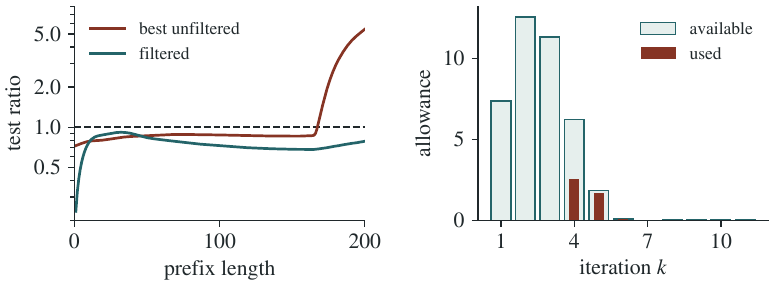}
\caption{Left, fixed $\eta=0.0025$ and $M_0=G_0$. The test ratio is the left
side of~\eqref{eq:filtered} divided by $\sum_{k<N}W_k$.
The filtered curve uses $w=1$. The other curve omits the $T_k$
term and optimizes $w$ separately for each $N$.
Right, common
adaptive rate with $M_0=0$. Of the available $R_k$ the dark bars show
$\max(0,C_k-h_kQ_k/4)$ needed to pass the test.}
\label{fig:record}
\end{figure}

\paragraph{Effect of the cumulative constraint.}
Which steps depended on earlier savings? With a common rate and
$\lambda=1/2$, 14 accepted steps had $C_k>h_k Q_k/4$. On each of
these steps the difference $C_k-h_k Q_k/4$ is the least amount we
needed to carry forward. Figure~\ref{fig:record} shows the first
few iterations.

\subsection{Comparison of two tests for a constant learning rate}

In~\eqref{eq:filtered} we subtracted a term proportional to
$\norm{T_k}^2$. Could we omit it and compensate by choosing a better
value of $w$? Set $M_0=G_0$ to eliminate the initial momentum error. For each
$N$, divide the left side of~\eqref{eq:filtered} by $\sum_{k<N}W_k$.
Omitting $-\beta\norm{T_k}^2$ gives
\[
       q_N(w)=c_N+a_N w+b_N/w,\qquad a_N,b_N\ge0 .
\]
Its infimum over $w>0$ is $c_N+2\sqrt{a_Nb_N}$.
If this exceeds one, no $w>0$ makes the test pass on that prefix.

At $\eta=0.0025$ the test retaining $T$ passes every recorded prefix
with $w=1$ and margin $\tau=0.08$. At the final prefix the infimum
after dropping $T$ exceeds $5.4$.

\begin{table}[htbp]\centering\small
\caption{Selected rates in the exploratory sweep with $M_0=G_0$.
The two middle columns report the maximum test ratio over
$1\le N\le200$ at $w=1$. The last column gives the infimum over
$w>0$ without the $T_k$ term at $N=200$.}\label{tab:ratio}
\begin{tabular}{@{}rrrrr@{}}
\toprule
$\eta$ & Loss & With $T$ & Without $T$ & Best final without $T$\\
\midrule
0.001  & 1.837 & 0.47 & 0.53 & 0.35\\
0.002  & 0.691 & 0.79 & 1.04 & 0.85\\
0.0025 & 0.384 & 0.92 & 21.03 & 5.42\\
0.003  & 0.212 & 1.03 & 46.56 & 9.39\\
0.010  & 0.010 & 4.62 & 49.93 & 26.81\\
\bottomrule
\end{tabular}
\end{table}

The best fixed rate in this sweep fails both tests. Neither test on
a finite record predicts future steps. We used one seed and one
training set, with no held-out evaluation.

\section{Stochastic gradients and variants of Muon}\label{ch:survey}

In Section~\ref{ch:experiment} we used the same data for both gradients.
What does $\ip DJ$ measure if we change minibatches? Fix $X,M$
and draw two independent minibatch gradients $G+\Delta,G+\Delta'$
with mean $G$ and finite variance.

The first error enters both factors with the same sign. With $D=M-G$,
\[
 \mathbb E\ip{D-\Delta}{\Delta'-\Delta}=\mathbb E\norm\Delta^2 .
\]
For fixed $h,\beta>0$, noise alone can therefore give the cross term
in~\eqref{eq:search-cost} a negative mean. We begin with a learning
rate chosen before sampling.

\begin{example}[Asymmetric gradient noise]\label{ex:noise}
Sample uniformly from three training examples whose scalar gradients
at the current weight are $-1,-1,2$. Their mean is zero. With $\beta=0$
and the polar factor, the mean direction is $-1/3$. The optimizer
moves in expectation at a stationary point.

Can this bias persist? Take $f(x)=h\log\cosh x$ with
$0<h<1$, and at each step add an independent draw from the distribution
above to $f'(x)=h\tanh x$. The sign of the measured
gradient is always the sign of the error. The increments of the weight
are independent, equal to $\eta$ or $-\eta$, with mean $\eta/3$.
The strong law gives $x_k/k\to\eta/3$ almost surely. Thus
$f'(x_k)\to h$, even on this convex smooth loss.
\end{example}

Cutkosky and Mehta~\cite[Section~2]{cutkosky2020momentum} discuss
the effect of asymmetric errors on normalized gradients. For sign updates
see also Safaryan and Richt\'arik~\cite{safaryan2021sign}.
Do, Dereich and Jentzen~\cite[Theorem~1.3]{lkns} study the scalar
squared loss with bounded i.i.d.\ samples of nonzero third central
moment. Their update uses the moving average alone. Under their
hypotheses on steps and polynomials, convergence in probability to
the minimizer fails for all but finitely many fixed batch sizes. Under Gaussian
noise, Xie~\cite{xie2026noise} studies the mean polar direction near a minimum.

How much can averaging before normalization help? The proof below
separates two effects of momentum. Averaging reduces the contribution
of the noise. It also mixes in gradients evaluated at older weights.
Following the argument for normalized SGD in Cutkosky and
Mehta~\cite[Lemma~2 and Theorem~1]{cutkosky2020momentum}, we first
bound the distance traveled at each step by a constant. For a fixed
positive stabilizer we will get a better estimate by retaining the
actual length of each step.

\subsection{A finite-time bound on the expected gradient norm}

As in Section~\ref{ch:fixed}, assume that $f_{\inf}=\inf f>-\infty$
and $\nabla f$ is $L$-Lipschitz in the joint Frobenius norm. These are
assumptions on the loss, with the limitations discussed in
Section~\ref{ch:training}. Let $G_k=\nabla f(X_k)$ and write
$\widehat G_k=G_k+\Delta_k$ for the observed gradient. Use fixed
$0\le\beta<1$, $\eta>0$ and zero weight decay. To compare two common
choices of the input, write
\begin{equation}\label{eq:survey-loop}
 \begin{aligned}
 M_{k+1}&=\beta M_k+(1-\beta)\widehat G_k,\\
 V_k&=(1-\theta)\widehat G_k+\theta M_{k+1},
 &X_{k+1}&=X_k-\eta U_k .
 \end{aligned}
\end{equation}
Here $\theta=\beta$ gives~\eqref{eq:muon} with the observed gradient,
and $\theta=1$ gives the updated momentum alone. The argument allows
any $0\le\theta\le1$.

Take deterministic $X_0,M_0$. Let $\mathbb E_k$ condition on the
history before the draw at step $k$, including $X_k,M_k$ and all past
errors. Require
\begin{equation}\label{eq:survey-noise}
 \mathbb E_k\Delta_k=0,\qquad
 \mathbb E_k\norm{\Delta_k}^2\le\sigma^2 .
\end{equation}
For $b$ conditionally i.i.d.\ draws with replacement, the variance
of their average is the single-draw variance divided by $b$. A uniform
bound on that variance along the run still needs justification.

\begin{proposition}[Length and alignment]\label{thm:survey-noise}
In~\eqref{eq:survey-loop}--\eqref{eq:survey-noise}, let $U_k$ depend
measurably on the observations through step $k$. Suppose for every
realization and step that
\begin{equation}\label{eq:survey-pair}
 \norm{U_k}\le R,\qquad
 \ip{V_k}{U_k}\ge c\bigl(\norm{V_k}-\delta\bigr),
 \qquad R,c>0,\quad \delta\ge0 .
\end{equation}
Put $e_0=\norm{M_0-G_0}$ and
\[
 \sigma_V^2=\sigma^2\left[(\theta\beta)^2\frac{1-\beta}{1+\beta}
                      +(1-\theta\beta)^2\right].
\]
Then for every $T\ge1$,
\begin{equation}\label{eq:survey-avg}
\begin{aligned}
 \frac1T\sum_{k<T}\mathbb E\norm{G_k}
 &\le\frac{f(X_0)-f_{\inf}}{c\eta T}
       +\delta+\frac{L\eta R^2}{2c}\\
 &\quad+\left(1+\frac Rc\right)
 \left[\frac{\theta\beta}{1-\beta}
       \left(\frac{(1-\beta^T)e_0}{T}+L\eta R\right)+\sigma_V\right].
\end{aligned}
\end{equation}
\end{proposition}

\begin{proof}
We need the pairing of $U_k$ with $G_k$. By Cauchy--Schwarz and the
reverse triangle inequality,
\[
 \ip{G_k}{U_k}\ge c(\norm{G_k}-\delta)-(R+c)\norm{V_k-G_k}.
\]
The factor $R$ pays for changing the first argument of the pairing and
$c$ for changing the norm on the right. To estimate the error, separate
the noise in the moving average by setting $N_0=0$ and
$N_{k+1}=\beta N_k+(1-\beta)\Delta_k$. Write
$\widehat D_k=M_k-N_k-G_k$. Then
\[
 \widehat D_{k+1}=\beta \widehat D_k+G_k-G_{k+1},\qquad
 V_k-G_k=\theta\beta \widehat D_k+
 \underbrace{\theta\beta N_k+(1-\theta\beta)\Delta_k}_{Z_k}.
\]
The displacement has length at most $\eta R$, so
$\norm{\widehat D_k}\le\beta^k e_0+L\eta R/(1-\beta)$.
The successive gradients in this recursion can themselves depend on
earlier errors. The bound holds on each trajectory.

Since $N_k$ is known before the next draw,
$\mathbb E\ip{N_k}{\Delta_k}=0$. Consequently
\[
 \mathbb E\norm{N_{k+1}}^2
 \le\beta^2\mathbb E\norm{N_k}^2+(1-\beta)^2\sigma^2,
 \qquad
 \mathbb E\norm{N_k}^2\le\frac{1-\beta}{1+\beta}\sigma^2 .
\]
The same orthogonality gives $\mathbb E\norm{Z_k}^2\le\sigma_V^2$.
Thus
\[
 \mathbb E\norm{V_k-G_k}\le
 \theta\beta\left(\beta^ke_0+\frac{L\eta R}{1-\beta}\right)+\sigma_V.
\]
Example~\ref{ex:noise} shows why we cannot assume
$\mathbb E\ip{U_k}{\Delta_k}=0$. The current error affects $U_k$.

For fixed $T$ the iterates stay in the ball of radius $T\eta R$ about
$X_0$. The loss and gradient are bounded on that ball, so all the
following expectations exist. Sum
\[
 f(X_{k+1})\le f(X_k)-\eta\ip{G_k}{U_k}+\tfrac12L\eta^2R^2
\]
in expectation, substitute the two estimates, and divide by $c\eta T$.
The initial error contributes a geometric sum, giving~\eqref{eq:survey-avg}.
\end{proof}

\paragraph{Choice of momentum and learning rate.}
For $\theta=1$ the noise bound becomes
$\sigma_V^2=\sigma^2(1-\beta)/(1+\beta)$. For $\theta=\beta$ the
current error has weight $1-\beta^2$. Both choices give
$\sigma_V=O(\sigma\sqrt{1-\beta})$. To see how this affects a rate,
fix $R,c$ and the initial state. Choose the parameters once for a run
of $T$ iterations. With $1-\beta=T^{-1/2}$, averaging reduces the noise
term to order $T^{-1/4}$. The lag term grows like $\eta T^{1/2}$.
Balancing it against $1/(\eta T)$ gives
\begin{equation}\label{eq:survey-rate}
 \eta=\eta_0 T^{-3/4},\qquad
 \frac1T\sum_{k<T}\mathbb E\norm{G_k}\le\delta+O(T^{-1/4})
 \quad(\eta_0>0).
\end{equation}
With exact gradients, fixed momentum and $\eta=\eta_0T^{-1/2}$,
the analogous bound is $\delta+O(T^{-1/2})$.
These estimates control an index drawn uniformly and independently
of the run. The $T^{-1/4}$ rate is known for normalized
momentum~\cite{cutkosky2020momentum} and for Muon with Nesterov
momentum and finitely many Newton--Schulz iterations~\cite[Corollary~3.5]{mPeng}.
Here the direction enters through~\eqref{eq:survey-pair}.

\subsection{Bounds for matrix update directions}

For one $m\times n$ block let $d=\min(m,n)$. Absorb fixed multipliers
in $\eta$ and set the direction to zero at zero input. We now compute
the three constants in~\eqref{eq:survey-pair}. For analyses of
linear minimization over norm balls, inexact oracles and heavy-tailed
noise, see~\cite{eScion,shulgin,choudhury}.

\paragraph{Exact polar factor.}
For $U=\mathcal P(V)$ we have
$\ip VU=\nuc V\ge\norm V$ and $\norm U^2=\rank V$.
Hence $(c,\delta,R)=(1,0,\sqrt d)$ works. If a computed direction
satisfies $\op{U-\mathcal P(V)}\le e<1$ uniformly, duality of the
operator and nuclear norms gives the same result with $c=1-e$ and
$R=(1+e)\sqrt d$. The hypothesis is demanding. A singular value that
approaches zero through positive values contributes one to the polar
factor and tends to zero under a fixed stabilized polynomial.

\paragraph{Finite polynomial.}
We can use the response directly. Let $l,A,\nu$ be as in
\eqref{eq:scalar-range} and let $B$ be the maximum of $\psi$ on
$[0,1/\nu]$. For $x=\norm V>0$,
\[
 \ip VU\ge\frac{lx^2}{\varepsilon+\nu x}
 \ge\frac l\nu\left(x-\frac{\varepsilon}{\nu}\right),\qquad
 \norm U\le\min\{B\sqrt d,A/\nu\}.
\]
The second bound follows by summing squared responses, first using
$\psi(t)\le B$, then $\psi(t)\le At$. This proves~\eqref{eq:survey-pair}
even for $\varepsilon=0$, with $c=l/\nu$ and
$\delta=\varepsilon/\nu$. For fixed $\varepsilon>0$ the additive term
$\delta$ remains because the bound is linear in $x$ while the
pairing is quadratic near zero.
For exact gradients with $\theta=\beta\in(0,1)$, this quadratic behavior
gives stationarity for $0<\eta\kappa L\le z_G$ by
Theorem~\ref{thm:fixed-global}.

For several blocks the pairings add. If block $i$ has constants
$(c_i,\delta_i,R_i)$, take
\[
 c=\min_i c_i,\qquad \delta=c^{-1}\sum_i c_i\delta_i,\qquad
 R^2=\sum_i R_i^2 .
\]
Indeed $\sum_i\norm{V_i}\ge\norm V$. This reduction allows interactions
between blocks in the loss.

\subsubsection{A finite-time bound with a fixed positive stabilizer}

Can the term $\delta$ in~\eqref{eq:survey-rate} be removed without
changing the normalization? Peng, Wang and Yu~\cite[Remark~4.5]{mPeng}
obtain a residual $2p\varepsilon$ for the sum of gradient norms
over $p$ blocks with an additive stabilizer. Under the global smoothness
assumption used here, we can change the learning rate and retain
the quadratic lower bound on the pairing all the way to zero.

\begin{theorem}[Fixed positive stabilizer]\label{thm:survey-fixed-noise}
Use~\eqref{eq:survey-loop}--\eqref{eq:survey-noise} with either
polynomial in~\eqref{eq:response} on each block, fixed
$\varepsilon_i>0$ and $L>0$. Fix the initial state and the variance
bound. Put $\kappa=\max_i A_i/\varepsilon_i$.
For a run of $T$ steps choose
\[
 \alpha=1-\beta=T^{-1/2},\qquad \eta=\frac{\alpha}{8\kappa L},
 \qquad \beta\le\theta\le1.
\]
Then $T^{-1}\sum_{k<T}\mathbb E\norm{G_k}=O(T^{-1/4})$.
\end{theorem}

\begin{proof}
Write $u=U/\kappa$, $x=\norm V$ and take
$\delta=\max_i\varepsilon_i/\nu_i$, $4a=\min_i l_i/(\kappa\nu_i)$.
The sector bound and the blockwise pairing estimates give
\[
 \ip Vu\ge\norm u^2,\qquad
 \ip Vu\ge 4a h(x),\qquad h(x)=\frac{x^2}{\delta+x}.
\]
For the second inequality enlarge each denominator
$\varepsilon_i/\nu_i+\norm{V_i}$ to $\delta+x$ before summing.
Recall the decomposition into lag $\widehat D_k$ and noise $Z_k$ from Proposition~\ref{thm:survey-noise}. Set
\[
 F_k=\frac{f(X_k)-f_{\inf}}{\eta\kappa},\qquad
 H_k=F_k+\frac4\alpha\norm{\widehat D_k}^2 .
\]
Omit the index $k$ and use $+$ for the next step. Smoothness gives
\[
 F^+\le F-\ip Gu+\tfrac\alpha{16}\norm u^2,\qquad
 \norm{\widehat D^+}\le\beta\norm{\widehat D}+\tfrac\alpha8\norm u .
\]
By convexity of the square, the change of the lag term is at most
$-4\norm{\widehat D}^2+\norm u^2/16$. Average the two lower bounds on $\ip Vu$
and use $(\norm{\widehat D}+\norm Z)\norm u\le
\norm u^2/4+2\norm{\widehat D}^2+2\norm Z^2$ to get
\[
 2ah(x)+2\norm{\widehat D}^2+\tfrac18\norm u^2
 \le H-H^++2\norm Z^2.
\]
For $0<s\le1$, writing $x=h(x)+\delta x/(\delta+x)$ gives
$sx\le 2h(x)+\delta s^2/4$ by Young's inequality.
Use $\norm G\le x+\norm{\widehat D}+\norm Z$ and
$as y\le y^2+a^2s^2/4$ for each error norm. Summing in expectation yields
\[
 \frac{as}{T}\sum_{k<T}\mathbb E\norm{G_k}
 \le\frac{H_0}{T}+3\sigma_V^2+
           \left(\frac{a\delta}{4}+\frac{a^2}{2}\right)s^2 .
\]
How much noise remains when we vary $\theta$ between the two
updates? Put $t=\theta\beta$. Then
\[
 \sigma_V^2=\sigma^2\left[t\,\frac{t(1-\beta)}{1+\beta}
                              +(1-t)^2\right].
\]
Inside the brackets we have a weighted average with weights $t$ and $1-t$. Since
$\beta^2\le t\le\beta$, both $t(1-\beta)/(1+\beta)$ and $1-t$
are at most $1-\beta^2$. Thus $\sigma_V^2\le 2\alpha\sigma^2$
throughout the interval. With $s=T^{-1/4}$ and
$H_0/T=[8L(f(X_0)-f_{\inf})+4e_0^2]/\sqrt T$, we obtain
\[
 \frac1T\sum_{k<T}\mathbb E\norm{G_k}
 \le \frac{8L(f(X_0)-f_{\inf})+4e_0^2+6\sigma^2+a\delta/4+a^2/2}
          {aT^{1/4}} .
\]
\end{proof}

The constant depends on the stabilizers. For a single block,
$a=l\varepsilon/(4A\nu)$, so this estimate can be poor for small
$\varepsilon$. At $\varepsilon=0$ the earlier choice~\eqref{eq:survey-rate}
already gives $O(T^{-1/4})$.

\subsubsection{Scaling after orthogonalization}

\paragraph{Row normalization.}
We study a stabilized variant of NorMuon~\cite[Algorithm~1]{eNor}
with zero weight decay. It uses
$\theta=1$, rescales rows after the polynomial and sets the length
of each nonzero direction to
$R=0.2\sqrt{mn}$. Apply the repeated quintic to
$Z=V/(\varepsilon+\norm V)$ to obtain $Y$. For row $i$ let $s_i$ be
the updated exponential average of $\norm{Y_{i,:}}^2/n$, initialized
at zero with parameter $\beta_2\in[0,1)$. Put
\[
 \Lambda_{ii}=(\sqrt{s_i}+\varepsilon_{\rm r})^{-1},\quad
 \varepsilon_{\rm r}>0,\qquad
 U=R\,\frac{\Lambda Y}{\norm{\Lambda Y}}\quad(V\ne0).
\]
The final normalization removes the loss of length near zero. We still
need a lower bound on the cosine of the angle with $V$.

Every row norm is at most $\op Y\le B$, so the diagonal matrix $\Lambda$ has
entries between $(B/\sqrt n+\varepsilon_{\rm r})^{-1}$ and
$1/\varepsilon_{\rm r}$. Let $C$ act by $\psi(t)/t$ on each right singular
vector of $Z$ with singular value $t>0$ and by $l$ on $\ker Z$.
Then $Y=ZC$. With $\Lambda$ and $C$ fixed, the map
$W\mapsto \Lambda WC$ is self-adjoint. Its eigenvalues are products of the
two sets of gains and therefore lie in
\[
 [a,b]=\left[\frac{l}{B/\sqrt n+\varepsilon_{\rm r}},
                   \frac{A}{\varepsilon_{\rm r}}\right].
\]
Apply $(s-a)(b-s)\ge0$ to each eigenvalue $s$ and sum with weights
equal to the squared coordinates of $Z$. This gives
\[
 (a+b)\ip Z{\Lambda Y}\ge\norm{\Lambda Y}^2+ab\norm Z^2
                 \ge2\sqrt{ab}\norm Z\norm{\Lambda Y}.
\]
Thus~\eqref{eq:survey-pair} holds with $c=2R\sqrt{ab}/(a+b)$ and
$\delta=0$, since $Z$ is a positive multiple of $V$. Zhang and
Lin~\cite[Lemma~B.2]{mRow} obtain a nuclear-norm alignment bound
under assumptions on the error in the polar approximation. The estimate
here uses the polynomial gains and depends on the row stabilizer.

An exact polar factor can make the row statistics irrelevant. If every
input so far has full row rank, $\mathcal P(V)\mathcal P(V)^\top=I_m$.
All squared row norms are one, so every row has the same running
average. The common row factor cancels in the final normalization. Rank loss
or a finite polynomial can give unequal averages even on a wide block.

\begin{example}[Scaling a single entry]\label{ex:survey-reverse}
Take $V=HQ$ with
\[
 H=\begin{pmatrix}1&2\\2&5\end{pmatrix},\qquad
 Q=\frac15\begin{pmatrix}3&-4\\4&3\end{pmatrix}.
\]
Since $H\succ0$ and $Q$ is orthogonal, $\mathcal P(V)=Q$ and
$\ip VQ=\tr H=6$. The first row contributes $H_{11}=1$ to the
pairing, but $V_{12}Q_{12}=-8/25$. Multiplying only $Q_{12}$ by
$21$ changes the pairing to $6-20\cdot8/25=-2/5$. For $V=G$ the
resulting step points uphill. Thus positivity of arbitrary entrywise
gains after orthogonalization is insufficient. A specific moving
average may restrict which gains can occur.
\end{example}

\subsection{Preconditioned momentum in Adam and Shampoo}

Adam and Shampoo illustrate why the placement of a gain matters.
For a positive definite self-adjoint operator $A$, the pairing
$\ip M{AM}$ is a squared norm. Moreover, the way the second moments
change bounds the increase in this norm from one step to the next.
We use the resulting bound to construct a Lyapunov function.

Return to exact gradients. Put $M_{k+1}=\beta M_k+(1-\beta)G_k$ and
$X_{k+1}=X_k-\eta A_{k+1}M_{k+1}$. Use exponential averages with
parameter $\beta_2$, no bias correction and no weight decay.
The two versions considered here have the following operators.
\begin{itemize}
\item For Adam without bias correction~\cite{kingma2015adam}, let
$S^+=\beta_2 S+(1-\beta_2)(G\circ G)$, where $\circ$ denotes
entrywise multiplication. The operator $A$ at state $S$ divides
entry $ij$ by $\sqrt{S_{ij}}+\varepsilon_{\rm r}$, giving
$\kappa=1/\varepsilon_{\rm r}$.
\item In the variant of Shampoo~\cite{gupta2018shampoo} used here, replace the sums
by exponential averages $S_{\rm l},S_{\rm r}$ of $GG^\top,G^\top G$,
respectively. At these states set
\[
 A W=(S_{\rm l}+\varepsilon I)^{-1/4}W
                 (S_{\rm r}+\varepsilon I)^{-1/4},\qquad
 \kappa=\varepsilon^{-1/2}.
\]
\end{itemize}
Use positive stabilizers. They yield the same upper gain when
$\varepsilon=\varepsilon_{\rm r}^2$. Initialize the second moments
at any finite entrywise nonnegative or positive semidefinite values,
respectively. Li, Dong and Lin~\cite[Algorithm~1]{li2026shampoo}
also apply two exponentially averaged Gram matrices to the momentum.
Their stochastic bounds concern averages over a given horizon.
Here we keep both the learning rate and the averaging parameters
fixed and ask whether the squared gradient norms are summable.

\begin{theorem}[Square summability for Adam and Shampoo]\label{thm:survey-adaptive}
For either rule on a lower-bounded loss with $L$-Lipschitz gradient,
take any initial weights and momentum. If $0<\beta<\rho=\beta_2^{1/4}<1$,
then
\[
 0<z=\eta\kappa L\le\frac{2(1-\beta/\rho)}{1-\beta}
 \quad\Longrightarrow\quad
 \sum_{k\ge0}\norm{G_k}^2<\infty .
\]
\end{theorem}

\begin{proof}
The relevant comparisons are
\[
 0\prec A_k\preceq\kappa I,\qquad A_k\succeq\rho^2 A_{k+1}.
\]
For Adam they follow entrywise from $S^+\ge\beta_2 S$.
Each Shampoo accumulator satisfies
$S^++\varepsilon I\succeq\beta_2(S+\varepsilon I)$. Inversion
reverses the order. Can we take two square roots if the eigenvectors
of the accumulator change? Let $P,Q\succ0$ and $P^2\preceq Q^2$.
For an eigenvector $v$ of $Q-P$ with eigenvalue $\lambda$,
\[
 0\le \norm{Qv}^2-\norm{Pv}^2
   =\ip{(Q-P)v}{(Q+P)v}
   =\lambda\ip v{(Q+P)v}.
\]
Hence $\lambda\ge0$ and $P\preceq Q$. Applying this argument twice
shows that each old inverse fourth root dominates $\rho$ times the
new one. The two factors act by a Kronecker product, so their
lower bounds multiply.

Write $\norm W_A^2=\ip W{AW}$ and set $H_k=f(X_k)+\eta q\norm{M_k}_{A_k}^2$.
We will choose $q$ so that $H_k-f_{\inf}$ is a Lyapunov function.
Set $A=A_{k+1}$, $M=M_k$, $M^+=M_{k+1}$ and $b=1-\beta$.
Use $\norm{AM^+}^2\le\kappa\norm{M^+}_A^2$ in smooth descent and
substitute $G_k=(M^+-\beta M)/b$. For $q>0$,
\[
\begin{aligned}
 \frac{H_{k+1}-H_k}{\eta}
 &\le-\ip{G_k}{AM^+}+(q+z/2)\norm{M^+}_A^2-q\rho^2\norm M_A^2\\
 &=-\left(\frac1b-q-\frac{\beta^2}{4b^2q\rho^2}-\frac z2\right)
       \norm{M^+}_A^2
   -q\left\|\rho M-\frac{\beta}{2bq\rho}M^+\right\|_A^2 .
\end{aligned}
\]
The coefficient in parentheses is largest at $q=\beta/(2b\rho)$.
With this choice it equals $(1-\beta/\rho)/b-z/2\ge0$.
Even at equality, $R_k=M_{k+1}-\rho M_k$ satisfies
\[
 H_{k+1}+\eta q\norm{R_k}_{A_{k+1}}^2\le H_k .
\]
Now $\norm{G_k}^2\le2L(H_0-f_{\inf})$. This bounds every coordinate
of $G_k\circ G_k$ and every eigenvalue of both Gram matrices. Exponential
averaging preserves the larger of this bound and the initial bound,
so $A_k\succeq c_0 I$ for some $c_0>0$. Summing gives
$\sum_k\norm{R_k}^2<\infty$.

Write $M_{k+1}$ as the convex combination of $M_k$ and
$R_k/(1-\rho)$ with weights $\rho,1-\rho$. Convexity gives
\[
 \norm{M_{k+1}}^2\le\rho\norm{M_k}^2+\frac{\norm{R_k}^2}{1-\rho}.
\]
Sum this inequality and use $\rho<1$ to obtain square summability
of the momentum, hence of $G_k=(M_{k+1}-\beta M_k)/b$.
\end{proof}

For this deterministic Adam variant, Barakat and Bianchi~\cite[Theorem~2]{barakat2020momentum}
assume a uniform positive lower bound on the coordinate steps and
control their growth. Set their $b=1-\beta$ and $\alpha=\rho^2$.
Using $\eta/\varepsilon_{\rm r}$ as the upper bound on the coordinate
steps, their condition on $z$ simplifies to
\[
 z<2-\frac{(\rho^2-\beta)^2}{b\rho^2}-\frac{1-\rho^2}{b}
   =\frac{1-\beta^2/\rho^2}{1-\beta},\qquad 0<\beta<\rho^2 .
\]
The choice $q=1/(2b)$ gives the same threshold in our calculation.
Optimizing $q$ increases it by $(1-\beta/\rho)^2/(1-\beta)$ on this
range and permits $\rho^2\le\beta<\rho$ as well. At $z=2(1-\beta/\rho)/(1-\beta)$,
the contraction in the recursion for $M_k$ still gives summability.

\subsection{Comparison with existing convergence bounds}

When two rates differ, are we comparing the same update under
the same assumptions? Li and Tan~\cite[Table~1]{llitan} organize convergence results by the
update and the quantity measured. Two further distinctions matter when
reading Table~\ref{tab:survey}. First, a rate for an average over $T$
steps may use a different run for each $T$. A limit along one infinite
run is a separate statement. Second, $\norm G\le\nuc G\le\sqrt d\norm G$
on one block. Changing the norm can change both the rate constant and
the smoothness assumption. The stochastic lower bound of
Arjevani et al.~\cite{arjevani2023lower} concerns Euclidean smoothness
and bounded variance. Tao et al.~\cite{taoLower} distinguish Muon from
SGD under operator norm smoothness, nuclear norm stationarity and
a matrix bound on noise covariance.

\begin{table}[htbp]
\centering\small
\caption{Selected convergence results. Averages are over iteration indices,
and $G$ is the true gradient. The numbers in the first column refer to
the cited works.}\label{tab:survey}
\setlength{\tabcolsep}{4pt}
\begin{tabularx}{\linewidth}{@{}>{\raggedright\arraybackslash}p{.22\linewidth}
 >{\raggedright\arraybackslash}p{.35\linewidth}
 >{\raggedright\arraybackslash}X@{}}
\toprule
Source & Update and guarantee & Relation to this analysis\\
\midrule
Li and Tan~\cite{llitan}, Thm.~4.2 &
Exact gradients, fixed positive stabilizer, any fixed number of repeated
quintics. The gradients are square summable. &
For five stages with $\theta=\beta$, Theorem~\ref{thm:fixed-global}
enlarges the sufficient interval at the same stabilizer.\\[5pt]
Li and Tan~\cite{llitan}, Thm.~5.2 &
Persistent noise, decreasing steps and increasing momentum. The gradient
vanishes almost surely and in mean square. &
Their schedules act along one run. Theorem~\ref{thm:survey-fixed-noise}
controls an average with parameters chosen for $T$.\\[5pt]
Li and Hong~\cite{eLiHong}, v1, Thm.~2.1 &
Exact polar factor of momentum, batch size one. Average
$\mathbb E\norm G$ of order $T^{-1/4}$. &
Take $\theta=1$, $c=1$, $\delta=0$ and $R=\sqrt d$ for the same
exponent. Constants can differ.\\[5pt]
Kim and Oh~\cite{lkim}, Thms.~1--2 &
Taylor polynomials. Average $\mathbb E\nuc G$ with a factor for
polar error. &
The error estimate uses a fixed point at one and a uniform
initial residual below one. A stage of~\eqref{eq:five} sends one to $0.701$.\\[5pt]
Peng, Wang and Yu~\cite{mPeng}, Cor.~3.5 &
$\varepsilon=0$, scheduled momentum. The average sum of expected
block gradient norms is $O(T^{-1/4})$. &
They allow gradient-dependent smoothness. Converting our joint
norm to a sum can cost $\sqrt p$ for $p$ blocks.\\[5pt]
Wang et al.~\cite{wang2026practical}, Cor.~1 &
Five stages, shrinking normalization floor, zero decay. Average
$\mathbb E\norm G$ of order $T^{-1/4}$. &
With their floor, $x^2/\max\{x,\varepsilon\}\ge x-\varepsilon/4$.
Use~\eqref{eq:survey-rate} with $\delta=\varepsilon/4$.\\[5pt]
Chang et al.~\cite{mMVR}, v6, Thm.~8 &
Muon--MVR2. Average $\mathbb E\norm G$ of order $T^{-1/3}$ up to
logarithms. &
They evaluate the gradient of one sample at two points and assume
it is Lipschitz in mean square.\\
\bottomrule
\end{tabularx}
\end{table}

\paragraph{Bounds for the same update.}
For the composition of five repeated quintics the supremum of the ratio
of output to input singular value is $u_5=A$ by
\eqref{eq:scalar-range} and the limit at zero. Li and Tan's
$\kappa$ in their equation~(4.1) is $\varepsilon/u_5$, the reciprocal
of ours. Thus their fixed-step hypothesis is $z\le(1-\beta)/4$.
For $\theta=\beta=1/2$ this gives $z\le1/8$. Theorem~\ref{thm:fixed-global}
gives $z\le1$ for the same objective class, gradients and initialization.
Neither number is a necessary threshold.

For noisy gradients, Li and Tan take $\eta_k\propto k^{-p}$ and
$1-\beta_k\propto k^{-q}$ for $k\ge1$, with $3/4<p\le1$ and
$2(1-p)<q<2p-1$. Their result allows a fixed positive stabilizer or zero.
Theorem~\ref{thm:survey-fixed-noise} uses the conditional moment assumptions in~\eqref{eq:survey-noise}
and holds both parameters constant within a run. The expected
norm is averaged over the given horizon. For varying
batch sizes see Nagashima and Iiduka~\cite[Theorem~3.1]{nagashima}.
The initial gap term depends on the step size. In particular, with
$\eta=1/T$ a scalar polar iteration travels at most one in $T$
steps. From $x_0=2$ on $x^2/2$, every gradient is at least one, even
with identical samples. Thus the $O(1/T)$ conclusion for $b=T^2$ in
\cite[version~3, Corollary~3.1(i)]{nagashima} fails. The preceding estimate
includes a gap term proportional to $1/(\eta T)$.

\paragraph{Variants of the update.}
Soft Muon applies $V(V^\top V+\varepsilon^2 I)^{-1/2}$.
The scalar gain $1/\sqrt{t^2+\varepsilon^2}$ is bounded above by
$1/\varepsilon$ and bounded away from zero on bounded intervals.
Thus Theorem~\ref{thm:fixed-global} applies with $\theta=\beta$ and
$z=\eta L/\varepsilon$. De Oliveira et al.~\cite[Theorem~2 and
Corollary~2]{lmuesterov} use the updated momentum alone, initialized
at the gradient. They prove boundedness and stationarity for small
steps and $\beta<1/\sqrt2$ under global PL, a unique minimizer and
their properness assumption.

Changing the input matters even locally. For a $C^2$ loss with a
positive definite Hessian of condition number $\chi>1$ at a minimum,
Beretti et al.~\cite[Definitions~1.1, 2.3 and Theorem~1.2]{lberetti}
study stabilized polynomial Muon with zero initial momentum and
$\theta=1$. With tuned steps and momentum $q^2$ they obtain local
factors arbitrarily close from above to $q=(\sqrt\chi-1)/(\sqrt\chi+1)$.
The alternating mode in Section~\ref{ch:memory} occurs at the stability
boundary for $\theta=\beta$. Boundedness on diagonal quadratics,
the stability criterion of Dereich et al.~\cite[Definition~1.1]{dereich},
allows periodic motion. LiMuon~\cite{limuon} changes the gradient
estimator itself by combining compression and variance reduction.

\paragraph{Stationarity under decoupled weight decay.}
For a bounded direction, decoupled decay can prevent stationarity of
the original loss. Apte~\cite[Proposition~3.2 and discussion]{apteDecay}
uses a shifted quadratic to show why the proof of Sato, Naganuma
and Iiduka~\cite[Lemma~C.1]{sato2025critical} fails. We use the same
construction to test their bound at a finite horizon. In one dimension, if $|u|\le1$ and
$0<\eta\lambda\le1$, then
\[
 |x|\le1/\lambda\quad\Longrightarrow\quad
 |(1-\eta\lambda)x-\eta u|
 \le(1-\eta\lambda)/\lambda+\eta=1/\lambda .
\]
Take $f(x)=(x-3)^2/2$, $x_0=1$ and $\lambda=1/2$. All iterates
lie in $[-2,2]$, so every gradient has magnitude at least one.

For the bound in~\cite[version~5, Theorem~3.2(ii)]{sato2025critical}
use the authors' theoretical polar direction, $\theta=\beta=1/2$,
$\eta=1/20$ and $T=400$. A single training example gives exact
gradients with $L=1$ and $\sigma=0$. The restrictions
$\eta\le1/\lambda$ and $\lambda<\min\{1/|x_0|,1\}$ both hold.
In their indexing $M_{-1}=0$, $M_0=-1$ and $C_0=-3/2$,
so the initial error and all three rank bounds equal one. Their
upper bound on the average nuclear norm of the gradient becomes
\[
 \frac4{20}+\frac8{400}+\frac8{20}+\frac{2.5}{20}
 =\frac{149}{200}<1 .
\]
In fact the gradients stay negative, hence so do the momentum and
mixed input. Thus $u_k=-1$ and
\[
 x_k=2-(39/40)^k,\qquad |f'(x_k)|=1+(39/40)^k .
\]
Already $x_1>1$. In their Lemma~C.1 the geometric sum gives the
ceiling $1/\lambda$ for this initialization. The last line replaces it
by $1$. Consequently the coefficient $1-\lambda|x_k|$ in the scalar
version of their inequality~(8) can approach zero.

The limit $2$ is the minimizer subject to $|x|\le 2$. For a matrix,
the analogous constraint is $\op X\le1/\lambda$, as in Chen, Li and
Liu~\cite{lchenlion}. Sfyraki and Wang~\cite[Theorem~2]{sfyraki2025lions}
write Muon with weight decay and a polar direction as a stochastic
Frank--Wolfe method on this ball. Its first-order gap is
\[
 \max_{\op Y\le1/\lambda}\ip G{X-Y}
   =\ip GX+\frac1\lambda\nuc G .
\]
In the example this gap is $(2-x_k)(3-x_k)\to0$ while the
unconstrained gradient norm tends to one.

\section{Conclusions and open problems}\label{sec:end}

A bound on the change in a query led us to the polar factor in
Section~\ref{ch:training}. Once Muon has chosen a direction, how
far should we move? In Example~\ref{ex:direction} two losses agree
along the entire search line. Even the norm of the gradient change
is the same. Yet the line search accepts the step for one loss and
rejects it for the other.

The component of the gradient change along the momentum error
distinguishes the two trials.
\[
 \norm{M^+-G^+}^2
 =\beta^2\norm{M-G}^2+\norm{G^+-G}^2-2\beta\ip{M-G}{G^+-G}.
\]
This identity holds on every trial. The search combines the last
two terms with the first-order Taylor remainder to enforce the
IQC~\eqref{eq:search-iqc}. For the bilinear classifier of
Theorem~\ref{thm:bilinear}, fix any sufficiently small constant
learning rate. We can choose initial weights for which the gradient
norm stays bounded away from zero. From the same weights the search with
$\lambda<1$ drives the loss to its infimum as the weights diverge.

\paragraph{Constant learning rates and matrix blocks.}
For either stabilized polynomial, Section~\ref{ch:fixed} gives
$z_G<z_{\rm global}\le\min\{4,z_S\}$. A bounded trajectory on a
single column gives the upper bound. Now apply Muon to a $2\times2$
matrix, treating its columns as separate blocks or as one block.
With one block the singular values of $V$ share a denominator,
so changing either can affect the step in both singular directions.
For each choice, restrict the definition of $z_{\rm global}$ to
this shape and to bounded trajectories with $M_0=0$. As
$\beta\uparrow1$, does the threshold decrease in proportion to
$1-\beta$ for one matrix and stay bounded away from zero for
separate columns?

\paragraph{Gradient convergence in transformer training.}
In Appendix~\ref{app:spikes} the loss tends to its infimum but
the gradient fails to converge. Consider a transformer as in
Proposition~\ref{prop:network} with fixed normalization gains and
an untied output matrix. Suppose the search with full
gradients and $\lambda<1$ drives the loss to the empirical conditional
entropy of the next token given the prefix. Then the predicted
probabilities approach the empirical frequencies at each prefix.
Must $\norm{G_k}\to0$ even if the Jacobian of the logits with
respect to the weights grows without bound?

\paragraph{Line search with minibatches.}
The $O(T^{-1/4})$ bound in Theorem~\ref{thm:survey-fixed-noise}
uses a learning rate fixed before sampling. Suppose we draw a fresh
minibatch of fixed size uniformly with replacement at each iteration
and use it for all evaluations, including retries. Can the quadratic constraints
of Hu, Seiler and Rantzer~\cite{hu2017stochastic} and Gramlich,
Scherer and Ebenbauer~\cite{gramlich} account for the dependence
of the accepted step size on the gradient error?

Consider a lower-bounded finite sum with $L$-smooth components.
Fix $L$, the initial loss gap and a uniform bound on the gradient
variance. Use separate projections, $M_0=0$, $\lambda=0$,
$1-\beta=r-1=T^{-1/2}$ and a cap $t_0$ independent of $L$ and $T$.
How does the worst-case value of
$T^{-1}\sum_{k<T}\mathbb E\norm{\nabla f(X_k)}$ for the full
training loss scale with~$T$?

\clearpage
\appendix
\section{A polygonal trajectory with zero initial momentum}\label{app:poly}
\begingroup
\setlength{\abovedisplayskip}{7pt plus 1pt minus 2pt}
\setlength{\belowdisplayskip}{7pt plus 1pt minus 2pt}

To prove Theorem~\ref{thm:fixed-upper} in Section~\ref{ch:fixed},
consider a regular polygon as a candidate path for the weights.
On the next visit to a vertex, the loss
must have the same gradient. Yet the momentum, initially zero, may have
changed. We give each visit a different height above the plane. The planar
projection then follows the polygon exactly while the heights decrease to zero.

Goujaud, Taylor and Dieuleveut use roots of unity to construct cycles for
heavy ball~\cite[Definition~3.2 and Theorem~3.5]{polyGTD}.
Pasechnyuk-Vilensky and Tak\'a\v{c} use a decaying extra coordinate to
start oscillations from rest~\cite[Lemma~A.8]{polyPTA},
\cite[Lemma~C.11]{polyPTB}. For Muon the extra coordinate enters the
normalization at every step. We will correct the planar input at every
step and show that one smooth loss realizes all the corrected gradients.

\begin{figure}[htbp]
\centering
\includegraphics[width=.88\linewidth]{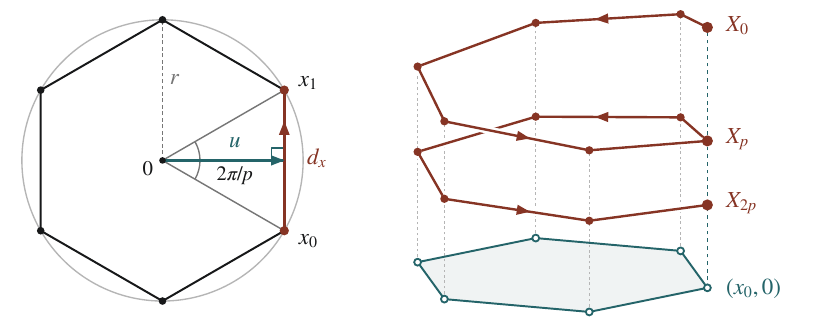}
\caption{On the left, the vector from the center to the midpoint $u$ is perpendicular to the chord
$d_x=x_1-x_0$. This determines how much a rotated gradient can contribute
along the chord. On the right, the three points $X_0,X_p,X_{2p}$ lie above the
same vertex. Their vertical separation allows different gradients at these
visits. The heights are schematic and $p=6$ illustrates the geometry.}
\label{fig:poly-lift}
\end{figure}

Fix $0\le\beta<1$ and $L>0$. Put $a=\beta^2$ and suppose
\[
 z=\eta\kappa L>\min\{4,z_S\},
 \qquad z_S=\frac{2(1+\beta)}{1+\beta-2a}.
\]
Use a single column $X\in\R^3$, exact gradients and no decay. With
$F=f/L$, $g=\nabla F(X)$, $m=M/L$ and $v=V/L$, the equations are
\begin{equation}\label{eq:poly-run}
 v=(1-a)g+am,\qquad m^+=\beta m+(1-\beta)g,\qquad
 X^+=X-zq(\norm v)v .
\end{equation}
Indeed, if $\psi$ is the composition of the five odd polynomials,
then $\psi'(0)=\varepsilon\kappa$ and on one column
\[
 \frac{\Phi(Lv)}{L\kappa}=q(\norm v)v,\qquad
 q(t)=\frac{\psi\bigl(Lt/(\varepsilon+\nu Lt)\bigr)}{L\kappa t}
 \quad(t>0).
\]
For either polynomial update, $\varepsilon>0$ makes the singularity at
zero removable. We use only $q(0)=1$ and a Lipschitz bound for $q$
on a small interval $[0,R]$.

\subsection{The period of the planar orbit}\label{sec:poly-period}

Consider triples $(X_i,F_i,g_i)$ of points, values and gradients.
For each ordered pair let $d=X_j-X_i$ and $e=g_j-g_i$. The test we use is
\begin{equation}\label{eq:poly-test}
 F_j-F_i\ \ge\
 \ip{g_i}{d}+\frac{\mu}{2}\norm d^2
 +\frac{\norm{e-\mu d}^2}{2(1-\mu)} .
\end{equation}
For bounded data, Section~\ref{sec:poly-extension} proves that these
inequalities suffice for a coercive interpolant with $1$-Lipschitz gradient.
We take $\mu=-1$ for general smooth losses and $0<\mu<1$ to enforce strong
convexity. Call the left side minus the right side the \emph{margin}.
For $\mu=-1$ the right side simplifies to
\begin{equation}\label{eq:poly-midpoint}
 \left\langle\frac{g_i+g_j}{2},d\right\rangle
 +\frac{\norm e^2-\norm d^2}{4}.
\end{equation}

\paragraph{The periodic solution.}
Identify the plane with $\mathbb C$ using the real inner product.
Set $x_k=rw^k$, where $w=\exp(2\pi\mathrm i/p)$, $p\ge2$ is an
integer and $r>0$. Multiplication by $w$ advances the sequence by one step.
Substituting $g_k^*=\lambda x_k$ and $m_{k+1}^*=wm_k^*$ in
\eqref{eq:poly-run} gives the periodic
momentum and input
\[
 m_k^*=\frac{1-\beta}{w-\beta}g_k^*,\qquad
 v_k^*=Tg_k^*,\qquad
 T=1-a+\frac{a(1-\beta)}{w-\beta}.
\]
Here $|(w-\beta)T|=|(1-a)w+a-\beta|\ge1-\beta>0$.
The required step $zq(s)v_k^*=(1-w)x_k$ fixes the phase and length
of $v_k^*$. Writing $s=|v_k^*|$ gives
\begin{equation}\label{eq:poly-gain}
 D=\frac{|1-w|}{z},\qquad s q(s)=Dr,\qquad
 \lambda=\frac{\xi}{zq(s)},\qquad \xi=\frac{1-w}{T}.
\end{equation}
For small $r$ there is a solution $0<s\le2Dr$ by continuity and
$q(0)=1$. We give a quantitative inverse estimate below.

\paragraph{The most restrictive chord.}
Why require a strictly positive margin between distinct vertices?
As the momentum builds up from zero, we must change the gradients
while keeping every interpolation inequality valid.
Assign equal values to the vertices. Take distinct vertices $x_i,x_j$
and put $d_x=x_j-x_i$, $u=(x_i+x_j)/2$. The average gradient is
$\lambda u$. Since $u\perp d_x$, only the component
$(\operatorname{Im}\lambda)\mathrm i u$ contributes to the inner product
in~\eqref{eq:poly-midpoint}. If $\varphi\in(0,\pi]$ is the smaller central
angle, Figure~\ref{fig:poly-lift} gives
\[
 \frac{|\ip{\lambda u}{d_x}|}{|d_x|^2}
 =|\operatorname{Im}\lambda|\frac{|u|}{|d_x|}
 =\tfrac12|\operatorname{Im}\lambda|\cot(\varphi/2).
\]
Reversing the chord reverses the inner product. Its largest absolute
ratio occurs for adjacent vertices. Since $|g_j^*-g_i^*|=|\lambda|\,|d_x|$,
strict positivity of every margin for distinct vertices is equivalent to
\begin{equation}\label{eq:poly-chord}
 |\lambda|^2+2|\operatorname{Im}\lambda|\cot(\pi/p)<1 .
\end{equation}
Substitution from~\eqref{eq:poly-gain} gives
\[
 zq(s)>t_p+\sqrt{t_p^2+|\xi|^2},
 \qquad t_p=|\operatorname{Im}\xi|\cot(\pi/p).
\]
For $p=2$ we have $w=-1$ and $\xi=z_S$, so the right side equals $z_S$.
As $p\to\infty$, $T\to1$ and $\xi\sim-2\pi\mathrm i/p$.
Thus $t_p\to2$ and the right side tends to $4$.

Choose $p=2$ if $z>z_S$. Otherwise $z>4$, so some finite $p$ makes the
right side strictly smaller than $z$. Fix this period. As $r\downarrow0$,
$q(s)\to1$, so the left side of~\eqref{eq:poly-chord} stays below $1$
by a fixed positive amount. The margin in~\eqref{eq:poly-midpoint} is
therefore at least $\sigma_x|d_x|^2$ for some $\sigma_x>0$ independent
of small $r$. This bound also holds for a repeated vertex, with both
sides zero.

\subsection{Correction for the third coordinate}\label{sec:poly-height}

Write $X_k=(x_k,y_k)\in\mathbb C\times\R$, using superscripts $x,y$
for components of other vectors. Start with $m_0=0$, $y_0=Y>0$ and
set $g_k^y=cy_k$. Choose $0<c<1$ so small that
\[
 b=1-4zc>\frac{1+\beta}{2}.
\]
The height must decay slowly enough to dominate the error in the
momentum. Choose $R>0$ so that $1/2\le q\le2$ on $[0,R]$ and let $K$
be a Lipschitz constant there. Fix $Y$ with $2cY<R/2$, then take $r$
small enough that $2Dr<R/2$ and $2DrK\le1/4$.

\paragraph{Inverting the radial gain.}
For a vertical input $\tau$ with $|\tau|\le2cY$ we need a planar input
of length $S$ solving
\[
 h_\tau(S):=S q\bigl(\sqrt{S^2+\tau^2}\bigr)=Dr .
\]
On $[0,2Dr]$ the endpoint values bracket $Dr$. For $S'>S$ in this
interval, the reverse triangle inequality gives
\[
 h_\tau(S')-h_\tau(S)\ge (1/2-2DrK)(S'-S)\ge (S'-S)/4 .
\]
Thus the solution $S(\tau)$ is unique there, with $S(0)=s$.
Evaluating at $s$ also gives
\begin{equation}\label{eq:poly-inverse}
 |S(\tau)-s|\le4|h_\tau(s)-h_0(s)|\le8DrK|\tau|.
\end{equation}
The factor $r$ will let us control arbitrarily late returns to a vertex.

At time $k$ set
\[
 \tau_k=v_k^y=(1-a)cy_k+a m_k^y,\qquad
 v_k^x=\frac{S(\tau_k)}{Dr}\frac{1-w}{z}x_k,\qquad
 g_k^x=\frac{v_k^x-a m_k^x}{1-a}.
\]
These choices give $|v_k^x|=S(\tau_k)$ and
$zq(\norm{v_k})v_k^x=(1-w)x_k$. Advance $m_k$ and $X_k$
by~\eqref{eq:poly-run}. The planar component is exactly $x_{k+1}=wx_k$.

\paragraph{Separation of visits.}
Suppose $0<y_k\le Y$ and $0\le m_k^y\le2cy_k$, as holds at $k=0$.
Then $(1-a)cy_k\le\tau_k\le2cy_k$, so the inverse applies and
\begin{equation}\label{eq:poly-height}
 b y_k\le y_{k+1}=y_k-zq(\norm{v_k})\tau_k
 \le (1-\delta)y_k,\qquad \delta=z(1-a)c/2>0 .
\end{equation}
Also $0\le m_{k+1}^y\le(1+\beta)cy_k\le2cy_{k+1}$ by the choice of $b$.
This closes the induction. In particular $y_k\to0$ and for every $i<j$,
\begin{equation}\label{eq:poly-separation}
 \norm{X_j-X_i}\ge y_i-y_j\ge\delta y_i .
\end{equation}

\paragraph{The momentum error.}
The vectors $v_k^x$ and $v_k^*$ point in the same direction.
By~\eqref{eq:poly-inverse},
$|v_k^x-v_k^*|\le Ar y_k$ with $A=16DcK$.
Eliminate $g$ from~\eqref{eq:poly-run} to obtain
\[
 m^+=\alpha m+(1-\alpha)v,\qquad
 \alpha=\frac{\beta-a}{1-a}=\frac{\beta}{1+\beta}<b .
\]
It follows that $E_k=|m_k^x-m_k^*|$ satisfies
$E_{k+1}\le\alpha E_k+(1-\alpha)Ar y_k$.
Since $|\lambda|<1$ and $|w-\beta|\ge1-\beta$, we have $E_0\le r$.
Consequently
\[
 E_k\le Br y_k,\qquad
 B=\max\left\{\frac1Y,\frac{(1-\alpha)A}{b-\alpha}\right\}.
\]
Indeed $BY\ge1$ starts the induction and
$\alpha B+(1-\alpha)A\le bB$ advances it by~\eqref{eq:poly-height}.
For the reference gradient $\bar g_k=(\lambda x_k,cy_k)$ this yields
\begin{equation}\label{eq:poly-error}
 \norm{g_k-\bar g_k}\le Cr y_k,\qquad C=\frac{A+aB}{1-a}.
\end{equation}
Now $Y$ is fixed, so $C$ is independent of $r$. For $i<j$,
\eqref{eq:poly-separation} bounds \emph{both} errors by
$(Cr/\delta)\norm{X_j-X_i}$. This estimate holds even when
$j-i$ is a multiple of $p$ and the entire displacement is vertical.

\subsection{Smooth interpolation along the infinite trajectory}\label{sec:poly-extension}

Assign $F_k=cy_k^2/2$. With the reference gradients, the margin
in~\eqref{eq:poly-test} splits orthogonally into planar and vertical
terms. For $\mu=-1$ their sum is at least
\[
 \sigma_x|x_j-x_i|^2+\frac{1-c^2}{4}|y_j-y_i|^2 .
\]
For $z>z_S$, the period is two and $\lambda=z_S/(zq(s))\to z_S/z\in(0,1)$.
The reference gradients and values then come from
$(\lambda|x|^2+cy^2)/2$ up to an additive constant in the values.
Fix $0<\mu<\min\{c,z_S/z\}$. For either curvature $h\in\{\lambda,c\}$
the margin per squared displacement in that component is
\[
 \frac{h-\mu}{2}-\frac{(h-\mu)^2}{2(1-\mu)}
 =\frac{(h-\mu)(1-h)}{2(1-\mu)} .
\]
Both coefficients stay uniformly positive for small $r$.

Thus in either case the reference margin is at least
$\sigma\norm d^2$ with $\sigma>0$ independent of small $r$.
Put $\rho=Cr/\delta$. By~\eqref{eq:poly-error} and the separation
estimate, the perturbation of each gradient is at most $\rho\norm d$.
Since $\norm{\bar g_j-\bar g_i}\le\norm d$, expanding the square
in~\eqref{eq:poly-test} bounds the increase of its right side by
\[
 \left(\rho+\frac{2(1+|\mu|)\rho+2\rho^2}{1-\mu}\right)\norm d^2 .
\]
Choose $r>0$ small enough that the coefficient is less than $\sigma$.
One choice enforces all the ordered inequalities simultaneously.

\paragraph{The extension.}
For finite smooth strongly convex interpolation see
\cite[Theorem~4]{taylor2017pep}. Azagra, Le Gruyer and Mudarra give a
$C^{1,1}$ extension on arbitrary subsets~\cite[Theorem~3.4]{polyALM}.
We give the conjugate construction here to keep track of coercivity.
For any bounded data satisfying~\eqref{eq:poly-test}, put
\[
 P_i=g_i-\mu X_i,\qquad h_i=F_i-\tfrac{\mu}{2}\norm{X_i}^2,\qquad
 H(P)=\sup_i\left\{\ip{X_i}{P}-h_i+
 \frac{\norm{P-P_i}^2}{2(1-\mu)}\right\}.
\]
Subtracting the common quadratic $\norm P^2/[2(1-\mu)]$ leaves a
supremum of affine functions with bounded slopes and intercepts.
Hence $H$ is finite, closed and $1/(1-\mu)$-strongly convex.
The shifted inequality
\[
 h_j-h_i\ge \ip{P_i}{X_j-X_i}+\frac{\norm{P_j-P_i}^2}{2(1-\mu)}
\]
says exactly that branch $i$ attains the supremum at $P_i$.
In particular $X_i\in\partial H(P_i)$.

Define $H^*(X)=\sup_P\{\ip X P-H(P)\}$. Quadratic growth and strong
convexity give a unique maximizer $P(X)$, characterized by
$X\in\partial H(P(X))$. For $d=Y-X$ and $u=P(Y)-P(X)$, adding the
two strong convexity inequalities gives
\[
 \ip u d\ge\frac{\norm u^2}{1-\mu}.
\]
Thus $P$ is $(1-\mu)$-Lipschitz. Using the two maximizers in turn yields
$0\le H^*(Y)-H^*(X)-\ip{P(X)}d\le\ip u d$, proving
$\nabla H^*=P$. We conclude that
\[
 F(X)=H^*(X)+\tfrac{\mu}{2}\norm X^2
 \quad\text{satisfies}\quad F(X_i)=F_i,\qquad\nabla F(X_i)=g_i .
\]
For $\mu>0$ this $F$ is $\mu$-strongly convex and its gradient has
Lipschitz constant at most $(1-\mu)+\mu=1$. For $\mu=-1$ the same
gradient bound follows from $\norm{u-d}^2\le\norm d^2$ by the displayed
inner product inequality. Finally,
$H(P)\le\norm P^2/[2(1-\mu)]+C_0(1+\norm P)$ for a constant $C_0$.
Using $P=(1-\mu)X$ in the conjugate gives
\[
 F(X)\ge\tfrac12\norm X^2-C_0\bigl(1+(1-\mu)\norm X\bigr),
\]
which proves coercivity even for $\mu=-1$.

Our data are bounded by construction. The loss $f=LF$ therefore generates
the given trajectory from $M_0=0$ and has $L$-Lipschitz gradient.
Since $y_k\to0$, equation~\eqref{eq:poly-error} gives
\[
 \lim_{k\to\infty}\norm{\nabla f(X_k)}=L|\lambda|r>0 .
\]
The subsequence at each fixed residue modulo $p$ approaches its own
vertex at height zero. In the two-point case the strong convexity
modulus is $L\mu$, chosen in the construction.

The same example fits any matrix with three available entries in a
single row or column. Identify their span with $\R^3$ and add a quadratic
of curvature $L$ on the orthogonal complement. This preserves smoothness,
coercivity and any strong convexity bound obtained above. The gradient,
momentum and polynomial update preserve the chosen subspace, so the run
is unchanged. This proves Theorem~\ref{thm:fixed-upper}.
\endgroup

\section{Failure of gradient convergence for a \texorpdfstring{$C^\infty$}{smooth} loss}\label{app:spikes}

Can a decreasing loss approach its infimum while the gradient keeps
getting large? For the search in Section~\ref{ch:search} the answer
depends on how rapidly the gradient can change far from the starting
point. We construct long intervals of small slope separated by narrow
peaks in the slope magnitude. The difficulty is to make the search
take short steps just as it reaches a peak. If even one larger trial
passes, the search could skip the peak altogether.

\begin{theorem}\label{thm:spikes}
There is a positive $C^\infty$ function $f$ on $\R$ with
$|f''(x)|\le L_0(1+|x|)^2$ for a finite $L_0$, for which the
search on a single scalar block gives
\[
 x_k\longrightarrow+\infty,\qquad f(x_k)\downarrow\inf f=0,\qquad
 \liminf_k|f'(x_k)|=0,\qquad \limsup_k|f'(x_k)|\ge1.
\]
This holds with $x_0=M_0=0$, $t_0=1$, $\beta=0.01$, $r=1.05$
and $\lambda=0$.
\end{theorem}

\subsection{Construction of the gradient along the trajectory}

Write $f'=-a$ with $a(x)>0$. At the current point write $a=a(x)$
and use
\[
 d=D/a,\qquad v=a-\beta^2D,\qquad w=v/a,\qquad
 \xi=r/\gamma\in(1.05,1.051).
\]
In one dimension, \eqref{eq:projection} gives $P=V=-v$ for
either stabilized polynomial.
We will maintain $|d|\le1$, so $0.9999\le w\le1.0001$ and $v>0$.
For a trial $s$ let $\Delta$ and $I$ be the endpoint and mean
relative increases in $a$,
\[
 \Delta=\frac{a(x+sv)-a}{a},\qquad
 I=\frac{1}{sv}\int_x^{x+sv}\frac{a(u)-a}{a}\,du .
\]
Then $J=-a\Delta$, $D^+=\beta D+a\Delta$ and $B=-svaI$.
Since $R_k=0$, the test~\eqref{eq:search-test} becomes
\begin{equation}
 \frac{C(s)}{sa^2}=-wI+\xi(\Delta^2+2\beta d\Delta)
             \ \le\ \frac{w^2+d^2}{4}.
 \label{eq:spike-test}
\end{equation}
In particular the endpoint change enters quadratically and the mean
change only linearly. This will force rejection on the longer trials.

We first choose a path, then check the search on the resulting
fixed loss. To interpolate smoothly, set
\[
 b(u)=\exp\!\left(-\frac{1}{u(1-u)}\right)\quad(0<u<1),\qquad
 \psi(u)=\frac{\int_0^u b(z)\,dz}{\int_0^1 b(z)\,dz}.
\]
Extend $b$ by zero at both ends. All positive-order derivatives of
$\psi$ vanish there, since exponential decay dominates every power
of the reciprocal distance to an endpoint. By symmetry
$\psi(1-u)=1-\psi(u)$, so $\int_0^1\psi=1/2$. On $[1/2,1]$ the
density $b$ decreases, hence $\psi$ is concave and $\psi(u)\ge u$.

For a given size $0<h\le1$ and change $-0.2\le\delta\le0.5$,
define $a$ on the next interval by
\begin{equation}
              a(x+uhv)=a[1+\delta\psi(u)],\qquad 0\le u\le1.
 \label{eq:spike-profile}
\end{equation}
Advance $(x,a,D,t)$ to $(x+hv,(1+\delta)a,\beta D+\delta a,
\min(1,rh))$. Initially $D=a$ since $M_0=0$. If $|D|\le a$,
then $|\beta D+\delta a|\le0.51a<0.8a\le(1+\delta)a$,
which proves the promised bound on $d$ by induction.

Set $a_j=2^{-j}$ and $a(x)=a_{10}$ for $x\le0$. Each stage
$j=10,11,\ldots$ begins at height $a_j$ and has three parts.
The plateau brings the first trial size back to one. To start the
rise with $h=2^{-j}$ we must make all $j$ larger trials fail.
\begin{enumerate}
\item \emph{Plateau.} Take $N_j=2^{j+\lfloor j/2\rfloor}$ steps
with $h=t$ and $\delta=0$.
\item \emph{Rise.} Set $h=a_j$ on the first step and $h=t$
thereafter. Use $\delta=0.5$ until the height first reaches or
exceeds one.
\item \emph{Descent.} Take $h=t$ and set the next height to
$\max(0.8a,a_{j+1})$ until it equals $a_{j+1}$.
\end{enumerate}

\begin{figure}[htbp]\centering
\includegraphics[width=.96\linewidth]{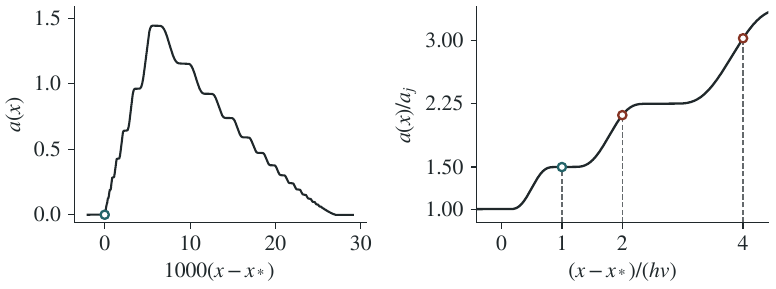}
\caption{One rise and descent at stage $j=10$, and a magnification
of the beginning of the rise. The horizontal coordinate on the right
counts multiples of the accepted displacement. Trials at two and four
times this displacement fail. The curves use the smooth profile with
the normalized initial discrepancy set to zero for illustration.}\label{fig:spikes}
\end{figure}

The plateau length serves two purposes. At height $2^{-j}$ a width
of order $2^{j/2}$ costs only order $2^{-j/2}$ in loss. It also
places the next rise far enough out that a curvature of order $2^j$
is consistent with quadratic growth in $x$.

\subsection{Smooth extension to the real line}

Each plateau starts with $t\ge2^{-(j-1)}$ since the size has only
grown or stayed capped since the preceding rise. The first plateau
starts with $t=1$. Since $r^{15}>2$ and $N_j>30j$, at least half
of the plateau steps have $h=1$. Thus its width $W_j$ satisfies
\begin{equation}
 0.49995\,2^{\lfloor j/2\rfloor}\le W_j
                 \le 1.0001\,2^{\lfloor j/2\rfloor}.
 \label{eq:spike-width}
\end{equation}
Each rise therefore starts with $t=1$ and $|d|\le0.01$, the latter
because the last plateau step multiplies $D$ by $\beta$.

There are $A_j$ rising steps with $j<A_j\le2j$, since
$1.5^j<2^j\le1.5^{2j}$. From a peak in $[1,1.5)$ at most
$4(j+2)$ descending steps suffice, since $0.8^4<1/2$. Throughout
the rise and descent,
\begin{equation}
        a_j\le h\le 2^{-j}r^{6j+8}=r^8(r^6/2)^j .
 \label{eq:spike-size}
\end{equation}
The upper bound is below $0.027$ at $j=10$ and decreases
geometrically. The cap is therefore inactive during these steps.

By~\eqref{eq:spike-width} the intervals cover the positive half-line
with no finite accumulation of endpoints. The flat derivatives of
$\psi$ at each join give a single positive $C^\infty$ function $a$.
Define
\[
                       f(x)=\int_x^\infty a(u)\,du .
\]
Plateau $j$ contributes at most $1.0001\,2^{-\lceil j/2\rceil}$.
Every other interval has height at most $1.5$ and length at most
$1.0001\cdot1.5h$, hence area at most $3h$. By~\eqref{eq:spike-size}
their combined area in stage $j$ is at most $3(6j+8)r^8(r^6/2)^j$.
Both series converge, so $f$ is finite with $f'=-a$ and $\inf f=0$.

On the rise and descent, differentiating~\eqref{eq:spike-profile}
gives
\[
 |f''|=|a'|\le\frac{0.5}{0.9999h}\norm{\psi'}_\infty
                 \le0.501\,2^j\norm{\psi'}_\infty .
\]
There $x\ge W_j$, so~\eqref{eq:spike-width} gives
$2^j\le2x^2/(0.49995)^2<9x^2$. Elsewhere $f''=0$.
We can take $L_0=5\norm{\psi'}_\infty$.

\subsection{Verification of the backtracking decisions}

On a given step~\eqref{eq:spike-profile} gives $\Delta=\delta$
and $I=\delta/2$. The left side of~\eqref{eq:spike-test} is then a
convex quadratic $q(\delta)$. Its endpoint bounds using $|d|\le1$ are
\[
 \begin{aligned}
 q(-0.2)&\le 1.0001/10+1.051(0.04+0.004)<0.15,\\
 q(0.5)&\le -0.9999/4+1.051(0.25+0.01)<0.15.
 \end{aligned}
\]
The right side is at least $0.9999^2/4>0.2499$. Thus every
step in the construction passes. All but the first step of each rise are
already the first trials.

At the start of a rise, write $x_*$ for the position and
$a=a_j=h$. Since $t=1$ the larger trials are
$s=2h,4h,\ldots,2^jh=1$, all from $x_*$ with the same $v$.
We have $|d|\le0.01$, so the right side of~\eqref{eq:spike-test}
is below $0.251$. Even the longest trial stays within the rise.
Indeed it travels at most $1.0001h$. The final rising interval
starts at height at least $2/3$, so its length $\ell_j$ satisfies
\[
 \ell_j\ge 0.9999\,(2/3)h r^{A_j-1}
 \ \ge\ 0.9999\,(2/3)h r^{10}>1.085h .
\]

\emph{The doubled trial.} The first interval has length
$hv$. The second has length $rh v_2$, where $v_2/(1.5a)$ lies
between $0.9999$ and $1.0001$. The trial $s=2h$ ends at fraction
$u=v/(r v_2)\in(0.634,0.636)$ of the second interval. Hence
$\Delta=0.5+0.75\psi(u)\ge0.5+0.75u>0.96$. The first half of the
trial has mean increase $0.25$, and the second has mean at most
$\Delta$ by monotonicity. Therefore
\[
 \frac{C(2h)}{2ha^2}
 \ge -1.0001\,\frac{0.25+\Delta}{2}
       +1.05(\Delta^2-0.02\Delta)>0.342 .
\]
The quadratic increases for $\Delta\ge0.96$, so its value at
$0.96$ suffices.

\emph{All longer trials.} The first two intervals have
combined length $hv+rh v_2<2.576hv$. A trial $s\ge4h$ therefore
has $\Delta\ge1.5^2-1=1.25$ and $I\le\Delta$. Again using an
increasing quadratic,
\[
 \frac{C(s)}{sa^2}
 \ge-1.0001\Delta+1.05(\Delta^2-0.02\Delta)>0.364 .
\]
Both lower bounds exceed $0.251$. Thus all $j$ larger trials fail,
and induction shows that the search on this fixed $f$ follows
exactly the given intervals. The number of halvings per
search is unbounded.

The plateaus force $x_k\to+\infty$ and hence $f(x_k)\downarrow0$.
The gradient magnitude visits $2^{-j}$ and then reaches at least
one at each stage. This proves Theorem~\ref{thm:spikes}.
Infinitely many steps have $h_k=1$, so $\sum_k h_k=\infty$.
Yet $Q\le3a^2$, each plateau contributes at
most $3N_j a_j^2$ to $\sum h_kQ_k$, and~\eqref{eq:spike-size}
makes the other contributions summable.

What fails is uniform control at short distances. The last interval
of each rise changes $|f'|$ by at least $1/3$ while its length tends
to zero. Thus $|f'|$ fails to be uniformly continuous even on the
accepted iterates, and the terms $|J_k|^2/h_k$ along these intervals
grow without bound. Neither additional hypothesis for convergence of
the last gradient holds.

This loss has an exactly constant derivative on open intervals
separated by smooth transitions, so it cannot be real analytic.
The finite transformer in Section~\ref{ch:experiment} uses analytic
operations at finite parameters, including stabilized normalization,
SiLU and softmax on fixed allowed sets. Whether its cross-entropy
loss can exhibit such recurring spikes remains open here.

\section{Oscillations in the bilinear classifier}\label{app:bilinear}

How can an arbitrarily small learning rate sustain an oscillation?
In~\eqref{eq:bi-grad}, the derivative of $g_2$ with respect to the
small coordinate $k$ at $k=0$ is $q^2$. If we could keep $q$ near
$\sqrt{z_S/(\eta\kappa)}$, the linearized step in $k$ would be near
the alternating mode of Section~\ref{ch:memory}. But $q$ is trainable.
The term $k\tanh(qk)$ tends to reduce positive $q$. The last term of
$g_1$ pushes it up. We show that these tendencies keep $q$ in the
required range.

\subsection{Rescaling the two coordinates}

Work in the invariant subspace of Theorem~\ref{thm:bilinear}.
Write $M=(m_1,m)$ for the first column momentum, $G=(g_1,g_2)$,
$\alpha=1-\beta$ and $V=(1-\beta^2)G+\beta^2M$. The updates are
\[
       M^+=\beta M+\alpha G,\qquad
       (q^+,k^+)=(q,k)-\eta\Phi(V).
\]
Only the expansion~\eqref{eq:slope} matters here,
\[
 \Phi(V)=\kappa[1-a\norm V+O(\norm V^2)]V,\qquad a=\nu/\varepsilon>0.
\]
Set $z=z_S$ and $R=\sqrt{z/(\eta\kappa)}$. How small must $k$ be
for the two terms of $g_1$ to balance? Write $x=R^2 k$. At $q=R$
with $R$ large and $|qk|$ small, the terms in~\eqref{eq:bi-grad}
are approximately $x^2/R^3$ and $-R e^{-R^2}$. Equating their
magnitudes gives the scale
\[
                  |x|\approx t,\qquad t=R^2 e^{-R^2/2}.
\]
As $R\to\infty$, put $q=R(1+tU)$ and $N=R^3m_1/t^2$.
For bounded $x/t,U,m/t,N$, uniformly,
\begin{equation}\label{eq:big}
 g_2=(1+2tU)x+O(t^3),\qquad
 \frac{R^3}{t^2}g_1=(x/t)^2-1+o(1).
\end{equation}
Indeed $qk=(1+tU)x/R$, $q^2-R^2=O(R^2t)=o(1)$ and
$Re^{-R^2}=t^2/R^3$.

To first order $(x,m)$ advances by
\[
 \begin{pmatrix}1-z(1-\beta^2)&-z\beta^2\\ \alpha&\beta\end{pmatrix}.
\]
The eigenvalues are $-1$ and $\rho=\beta/(1+2\beta)$. Write
\[
 (x,m)=e(1,-A)+j(1,-B),\quad
 A=\frac{\alpha}{1+\beta},\qquad
 B=\frac{\alpha(1+2\beta)}{2\beta^2}>A.
\]
Track the amplitude $E=|e|/t$ and set $\widetilde j=j/t$. The convenient scale
for the large coordinate is $Y=HU/C$, where
\[
 H=\frac{2[Bz(1-\beta^2)-\alpha]}{B-A}
     =\frac{4B}{B-A},\qquad C=\frac{aH}{z}.
\]
The following relations hold uniformly on bounded sets of
$E,\widetilde j,Y,N$ with $E$ bounded away from zero:
\begin{align}
 E^+&=E+t\,[CE(Y-E)+O(|\widetilde j|)+o(1)],\nonumber\\
 \widetilde j^+&=\rho \widetilde j+O(t),\nonumber\\
 N^+&=\beta N+\alpha(E^2-1)+O(|\widetilde j|)+o(1),\label{eq:four}\\
 Y^+&=Y-\frac{Hz}{C}\frac{t}{R^6}
   [E^2-1+\beta^2(N-(E^2-1))+O(|\widetilde j|)+o(1)].\nonumber
\end{align}
To check the first two lines, the second component of $V$ satisfies
$V_2=[2e+(1-\rho)j]/z+O(t^2)$, while $V_1=O(t^2/R^3)$.
Thus $|\norm V-|V_2||\le |V_1|$. Substituting into
$e^+=(m^++Bx^+)/(B-A)$ gives
\[
 e^+=-e-HtUx+\frac{Bza}{B-A}\norm V V_2+O(t^3)
     =-e-HtUe+C|e|e+O(t^2|\widetilde j|+t^3).
\]
The sign flips for large $R$. The correction to $j^+=\rho j$ is
$O(t^2)$. For the last two lines use~\eqref{eq:big},
$(x/t)^2=E^2+O(|\widetilde j|)$ and $Y^+-Y=H(q^+-q)/(CRt)$.

\subsection{An invariant region for the iteration}

The first line of~\eqref{eq:four} moves $E$ toward $Y$.
The last moves $Y$ much more slowly, increasing it when $E$ is
small and decreasing it when $E$ is large. Consider the region
\begin{equation}\label{eq:strip}
 \tfrac12\le Y\le2,\qquad |E-Y|\le\tfrac14,\qquad
 |\widetilde j|\le\delta,\qquad |N-(E^2-1)|\le\delta'.
\end{equation}

\begin{figure}[htbp]\centering
\includegraphics[width=.88\linewidth]{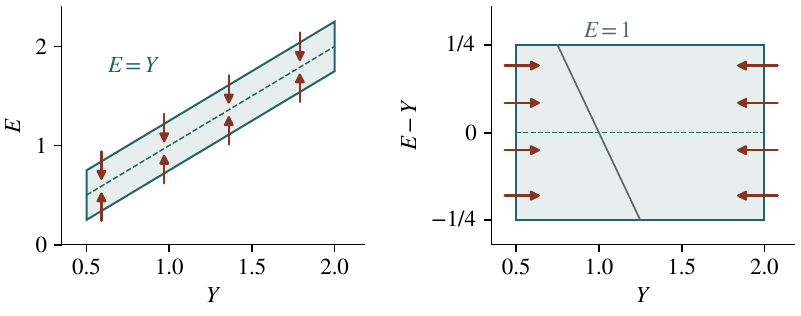}
\caption{A projection of the invariant region. Left, the alternating
amplitude moves toward the diagonal. Right, in coordinates
$(Y,E-Y)$ the slower change of $Y$ points inward at the two ends.
The arrows indicate signs of drift. Their lengths are schematic.}
\end{figure}

Choose $\delta'>0$ small, then $\delta>0$ small, then $R$ large.
All constants in~\eqref{eq:four} can be chosen on the common bounded
region with both tolerances at most one, where $1/4\le E\le9/4$.
The $\widetilde j$ bound persists since $\rho<1$. The new error in $N$ is at
most $\beta\delta'+O(\delta)+o(1)$ because $(E^+)^2-E^2=O(t)$.
The order of choices makes this at most $\delta'$.

In the last line of~\eqref{eq:four} bound the terms added to $E^2-1$ in absolute value by $1/8$ in total. For $Y\le5/8$, $E\le7/8$,
so $Y$ increases. For $Y\ge15/8$, $E\ge13/8$, so $Y$ decreases.
The change is less than $1/8$ everywhere. Thus $Y$ stays in its interval.

When $|E-Y|\ge1/8$, the magnitude of $CE(Y-E)$ is at least $C/32$.
The error in the first bracket and $|Y^+-Y|/t=O(R^{-6})$ together
can be kept below $C/64$. The difference $E-Y$ therefore moves toward
zero in both boundary strips. Its change has magnitude less than $1/8$
everywhere. This proves invariance of~\eqref{eq:strip}.

In the region, take $\delta\le1/16$. Then
$|x|/t\ge1/4-\delta$ and~\eqref{eq:big} gives $|g_2|\ge t/8>0$.
For each fixed learning rate $\eta$, this lower bound holds at
every iteration after entry.

\subsection{Entry into the region with zero initial momentum}

Take
\[
     q_0=y_0=R(1+tC/H),\qquad p_0=k_0=(1-A/B)t/R^2,\qquad M_0=0 .
\]
This gives $e_0=t$, $j_0=-At/B$, $Y_0=1$ and $N_0=0$.
For each fixed integer $n$, induction in~\eqref{eq:big}--\eqref{eq:four}
as $R\to\infty$ gives
\[
 e_n/t\to(-1)^n,\qquad \widetilde j_n\to-(A/B)\rho^n,\qquad
 Y_n\to1,\qquad N_n\to L_n,
\]
where $L_0=0$ and
\[
 L_{n+1}=\beta L_n+\alpha\left[\big((-1)^n-(A/B)\rho^n\big)^2-1\right].
\]
For this last limit use $(x_n/t)^2$ itself in~\eqref{eq:big}.
The forcing tends to zero, so $L_n\to0$ by the geometric recursion.
Choose one finite $n$ at which the limiting coordinates satisfy
all four bounds strictly. For all sufficiently large $R$ the actual
state at this $n$ belongs to the region. For this fixed $R$, the
iterates remain bounded and $\liminf_{j\to\infty}\norm{\nabla f(X_j)}>0$.

Finally $q_0k_0\to0$ and $q_0\to\infty$. The initial loss tends to
$2\log2$ by~\eqref{eq:bilinear}, and the initial gradient vanishes in
the limit by~\eqref{eq:big}. These are the two initial estimates
used in Theorem~\ref{thm:bilinear}.

\section{Polynomial bounds and formal proofs}\label{app:formulas}

For $p_j(t)=a_jt+b_jt^3+c_jt^5$ write $r_j(t)=a_j+b_jt^2+c_jt^4$.
For $t>0$, $\psi(t)/t$ is the product of $r_j(t_{j-1})$, where
$t_0=t$ and $t_j=p_j(t_{j-1})$. Thus it suffices to bound the
ratios on intervals containing the successive inputs.

\subsection{Bounds for the two coefficient sequences}

For~\eqref{eq:five} each input lies in $[0,5/4]$. Indeed the maximum
of the quintic there is below $5/4$ by the critical point test below.
On this interval $0.6386\le r_j(t)\le3.4445$, by completing the square
in $t^2$ and checking the endpoints. Thus $l=0.6386^5$ and
$A=3.4445^5$ suffice in~\eqref{eq:scalar-range}.
Peng, Wang and Yu~\cite[Proposition~3.3 and Appendix~D.2]{mPeng}
prove the stronger $l=17/25$ for any positive number of repetitions
on $0\le t\le1$. Once an iterate reaches $17/25$, it stays in
$[17/25,5/4]$. Below that threshold the quintic increases its input.

For Polar Express use the first five rows in Implementation~1 of
Amsel et al.~\cite[Appendix A]{ePolar} with $\nu=1.01$.
For a singular value $\sigma$ of $V$, start with
$t_0=\sigma/(\varepsilon+1.01\nF V)$. At each stage use
$t_j=\widetilde p_j(t_{j-1}/1.01)$, where the table gives the
coefficients of $\widetilde p_j$.
\begin{center}\small
\begin{tabular}{@{}rrrr@{}}
\toprule
$j$ & $\widetilde a_j$ & $\widetilde b_j$ & $\widetilde c_j$\\
\midrule
1 & $8.28721201814563$ & $-23.595886519098837$ & $17.300387312530933$\\
2 & $4.107059111542203$ & $-2.9478499167379106$ & $0.5448431082926601$\\
3 & $3.9486908534822946$ & $-2.908902115962949$ & $0.5518191394370137$\\
4 & $3.3184196573706015$ & $-2.488488024314874$ & $0.51004894012372$\\
5 & $2.300652019954817$ & $-1.6689039845747493$ & $0.4188073119525673$\\
\bottomrule
\end{tabular}
\end{center}
In particular $(a_j,b_j,c_j)=(\widetilde a_j/\nu,
\widetilde b_j/\nu^3,\widetilde c_j/\nu^5)$. For the successive input
radii use
\[
 (R_1,\ldots,R_5)=(100/101,\ 1.99172,\ 1.96597,\ 1.86573,\ 1.56042).
\]
To check $p_j([0,R_j])\subset[0,R_{j+1}]$ for $j<5$, evaluate at
both endpoints and at the square roots of the nonnegative roots
of $5c_js^2+3b_js+a_j=0$ in $[0,R_j^2]$.
For all five rows $b_j+c_jR_j^2<0$, giving the upper ratio $a_j$.
The lower ratio $a_j-b_j^2/(4c_j)$ is bounded below in succession by
$0.23,0.11,0.11,0.28,0.63$. Multiply the respective bounds to obtain
$l$ and $A$. These estimates trade sharpness for a short proof.
The experimental repeated quintic uses the coefficients of
\eqref{eq:five} without the factors in this table.

\subsection{Lean proofs}

The repository at \url{https://github.com/math-experiments/muon-iqc-lean}
contains Lean proofs of selected results and instructions for checking
them. The proof index gives the corresponding section and result numbers
and identifies the hypotheses used in each argument. The project uses
Lean~4.31.0~\cite{lean} and
mathlib~\cite{mathlib} at revision
\href{https://github.com/leanprover-community/mathlib4/tree/fabf563a7c95a166b8d7b6efca11c8b4dc9d911f}{\texttt{fabf563a7c95}}.

\section*{Declaration of AI use}

OpenAI Codex with GPT-6-Astra and Claude Fable assisted with literature
retrieval, proof exploration, numerical and formal checks, and manuscript
editing. The author assumes full
responsibility for the content.


\begingroup
\small
\begin{thebibliography}{102}
\bibitem{ePolar} N. Amsel, D. Persson, C. Musco, and R. M. Gower. \href{https://arxiv.org/abs/2505.16932v5}{The Polar Express: Optimal matrix sign methods and their application to the Muon algorithm}. First posted May 2025, arXiv:2505.16932v5. \href{https://proceedings.iclr.cc/paper_files/paper/2026/hash/df88b275bef31ac96c85f0c4013734fc-Abstract-Conference.html}{ICLR, 2026}.
\bibitem{apteDecay} A. Apte. \href{https://arxiv.org/abs/2607.23777v1}{Scale weight decay and train better}. arXiv:2607.23777, 2026.
\bibitem{arjevani2023lower} Y. Arjevani, Y. Carmon, J. C. Duchi, D. J. Foster, N. Srebro, and B. Woodworth. \href{https://doi.org/10.1007/s10107-022-01822-7}{Lower bounds for non-convex stochastic optimization}. Mathematical Programming 199, 165--214, 2023.
\bibitem{armijo} L. Armijo. \href{https://doi.org/10.2140/pjm.1966.16.1}{Minimization of functions having Lipschitz continuous first partial derivatives}. Pacific Journal of Mathematics 16, 1--3, 1966.
\bibitem{polyALM} D. Azagra, E. Le Gruyer, and C. Mudarra. \href{https://arxiv.org/abs/1706.02235}{Explicit formulas for $C^{1,1}$ and $C^{1,\omega}_{\mathrm{conv}}$ extensions of 1-jets in Hilbert and superreflexive spaces}. \href{https://doi.org/10.1016/j.jfa.2017.12.007}{Journal of Functional Analysis 274, 3003--3032, 2018}.
\bibitem{baillon} J.-B. Baillon and G. Haddad. \href{https://doi.org/10.1007/BF03007664}{Quelques propri\'et\'es des op\'erateurs angle-born\'es et $n$-cycliquement monotones}. Israel Journal of Mathematics 26, 137--150, 1977.
\bibitem{barakat2020momentum} A. Barakat and P. Bianchi. \href{https://proceedings.mlr.press/v129/barakat20a.html}{Convergence rates of a momentum algorithm with bounded adaptive step size for nonconvex optimization}. ACML, PMLR 129, 225--240, 2020. Earlier version under a different title, \href{https://arxiv.org/abs/1911.07596}{arXiv:1911.07596}.
\bibitem{bc} H. H. Bauschke and P. L. Combettes. \href{https://doi.org/10.68381/jca17051}{The Baillon--Haddad theorem revisited}. Journal of Convex Analysis 17, 781--787, 2010. \href{https://arxiv.org/abs/0906.0807}{Preprint}.
\bibitem{bpt} B. Bensaid, G. Po\"ette, and R. Turpault. \href{https://arxiv.org/abs/2407.15471v1}{Convergence of the iterates for momentum and RMSProp for local smooth functions: Adaptation is the key}. arXiv:2407.15471, 2024.
\bibitem{lberetti} T. Beretti, S. Dereich, T. Do, and A. Jentzen. \emph{Optimal higher order convergence rates for the MUON optimizer}. 2026. \href{https://arxiv.org/abs/2611.15825v2}{arXiv:2611.15825}.
\bibitem{eOld} J. Bernstein and L. Newhouse. \href{https://arxiv.org/abs/2409.20325v2}{Old optimizer, new norm: An anthology}. arXiv:2409.20325v2, 2024.
\bibitem{bernstein2025modular} J. Bernstein and L. Newhouse. \href{https://arxiv.org/abs/2410.21265}{Modular duality in deep learning}. \href{https://proceedings.mlr.press/v267/bernstein25a.html}{ICML, PMLR 267, 3920--3930, 2025}. arXiv:2410.21265.
\bibitem{bjorck1971} {\AA}. Bj\"orck and C. Bowie. \href{https://doi.org/10.1137/0708036}{An iterative algorithm for computing the best estimate of an orthogonal matrix}. SIAM Journal on Numerical Analysis 8, 358--364, 1971.
\bibitem{eCarlson} D. Carlson, V. Cevher, and L. Carin. \href{https://proceedings.mlr.press/v38/carlson15.html}{Stochastic spectral descent for restricted Boltzmann machines}. AISTATS, PMLR 38, 111--119, 2015.
\bibitem{mMVR} D. Chang, Y. Liu, H. Zhou, and G. Yuan. \href{https://arxiv.org/abs/2509.15816v6}{On the convergence of Muon and beyond}. Version 6, arXiv:2509.15816, 2026.
\bibitem{lchenlion} L. Chen, J. Li, and Q. Liu. \emph{Muon optimizes under spectral norm constraints}. 2025. \href{https://arxiv.org/abs/2506.15054v1}{arXiv:2506.15054}.
\bibitem{choudhury} S. Choudhury, X. Cheng, M. Tak\'a\v{c}, S. Na, and M. Kolar. \href{https://arxiv.org/abs/2605.06884v2}{Muon with Nesterov momentum: Heavy-tailed noise and (randomized) inexact polar decomposition}. arXiv:2605.06884, 2026.
\bibitem{covic} N. Covic, B. Lipshitz, A. Padula, and S. Visnjic. \href{https://arxiv.org/abs/2610.24305v1}{Muon operates beyond the edge of stability}. arXiv:2610.24305, 2026.
\bibitem{eMax} M. Crawshaw, C. Modi, M. Liu, and R. M. Gower. \href{https://arxiv.org/abs/2510.09827}{An exploration of non-Euclidean gradient descent: Muon and its many variants}. arXiv:2510.09827, Oct. 2025.
\bibitem{cutkosky2020momentum} A. Cutkosky and H. Mehta. \href{https://arxiv.org/abs/2002.03305v2}{Momentum improves normalized SGD}. ICML, 2020. arXiv:2002.03305.
\bibitem{lean} L. de Moura and S. Ullrich. \href{https://doi.org/10.1007/978-3-030-79876-5_37}{The Lean 4 theorem prover and programming language}. CADE 28, 2021.
\bibitem{lmuesterov} A. C. B. de Oliveira, D. D. Jatkar, G. S. Vicinansa, and E. D. Sontag. \emph{Convergence guarantees for Muon: New parameter regimes and generalizations}. 2026. \href{https://arxiv.org/abs/2609.30546v1}{arXiv:2609.30546}.
\bibitem{mDist} Y. Demidovich et al. \href{https://arxiv.org/abs/2605.18999v1}{Distance-aware Muon: Adaptive step scaling for normalized optimization}. arXiv:2605.18999, 2026.
\bibitem{dereich} S. Dereich, R. Graeber, A. Jentzen, and A. Riekert. \href{https://arxiv.org/abs/2509.10476v2}{Asymptotic stability properties and a priori bounds for Adam and other gradient descent optimization methods}. arXiv:2509.10476, 2025, revised 2026.
\bibitem{dinh} L. Dinh, R. Pascanu, S. Bengio, and Y. Bengio. \href{https://arxiv.org/abs/1703.04933}{Sharp minima can generalize for deep nets}. ICML, 2017.
\bibitem{lkns} T. Do, S. Dereich, and A. Jentzen. \emph{On MUON optimization: From non-convergence to an error analysis with Polar Express and the Newton--Schulz polynomial from implementations}. 2026. \href{https://arxiv.org/abs/2608.04607v1}{arXiv:2608.04607}.
\bibitem{silu} S. Elfwing, E. Uchibe, and K. Doya. \href{https://arxiv.org/abs/1702.03118v3}{Sigmoid-weighted linear units for neural network function approximation in reinforcement learning}. \href{https://doi.org/10.1016/j.neunet.2017.12.012}{Neural Networks 107, 3--11, 2018}.
\bibitem{fazlyab2018nonstrongly} M. Fazlyab, A. Ribeiro, M. Morari, and V. M. Preciado. \href{https://doi.org/10.1137/17M1136845}{Analysis of optimization algorithms via integral quadratic constraints: Nonstrongly convex problems}. SIAM Journal on Optimization 28(3), 2654--2689, 2018.
\bibitem{feng2026nag} Z. Feng and H. Yuan. \href{https://arxiv.org/abs/2603.21516}{Optimal local linear convergence of Nesterov's accelerated gradient method for $C^2$ functions under the Polyak--\L{}ojasiewicz inequality}. arXiv:2603.21516, 2026.
\bibitem{fox} C. Fox, L. Galli, M. Schmidt, and H. Rauhut. \href{https://opt-ml.org/papers/2024/paper16.pdf}{Nonmonotone line searches operate at the edge of stability}. OPT, 2024.
\bibitem{gan} E. Gan. \href{https://arxiv.org/abs/2611.28975v1}{Global stability and loss convergence in matrix factorization}. arXiv:2611.28975, 2026.
\bibitem{gitman2019} I. Gitman, H. Lang, P. Zhang, and L. Xiao. \href{https://arxiv.org/abs/1910.13962}{Understanding the role of momentum in stochastic gradient methods}. NeurIPS, 2019. arXiv:1910.13962.
\bibitem{gonon2026quadratics} A. Gonon, A.-A. Mu\c{s}at, and N. Boumal. \href{https://arxiv.org/abs/2602.11948v1}{Insights on Muon from simple quadratics}. arXiv:2602.11948, 2026.
\bibitem{polyGTD} B. Goujaud, A. Taylor, and A. Dieuleveut. \href{https://arxiv.org/abs/2307.11291v2}{Provable non-accelerations of the heavy-ball method}. \href{https://doi.org/10.1007/s10107-025-02269-2}{Mathematical Programming}, published online 2025. Numbering follows arXiv:2307.11291v2.
\bibitem{gramlich} D. Gramlich, C. W. Scherer, and C. Ebenbauer. \href{https://arxiv.org/abs/2608.06915v1}{Stochastic gradient descent with momentum: Analysis and synthesis via integral quadratic constraints}. arXiv:2608.06915, 2026.
\bibitem{gll} L. Grippo, F. Lampariello, and S. Lucidi. \href{https://doi.org/10.1137/0723046}{A nonmonotone line search technique for Newton's method}. SIAM Journal on Numerical Analysis 23, 707--716, 1986.
\bibitem{gupta2018shampoo} V. Gupta, T. Koren, and Y. Singer. \href{https://arxiv.org/abs/1802.09568}{Shampoo: Preconditioned stochastic tensor optimization}. ICML, 2018. arXiv:1802.09568.
\bibitem{angle} K. Gustafson. \href{https://doi.org/10.1016/S0024-3795(00)00170-1}{An extended operator trigonometry}. Linear Algebra and its Applications 319, 117--135, 2000.
\bibitem{higham2008} N. J. Higham. \href{https://doi.org/10.1137/1.9780898717778.ch8}{The polar decomposition}. Chapter 8 of \emph{Functions of Matrices: Theory and Computation}. SIAM, 2008.
\bibitem{mHu} B. Hu and L. Lessard. \href{https://proceedings.mlr.press/v70/hu17a.html}{Dissipativity theory for Nesterov's accelerated method}. ICML, 1549--1557, 2017.
\bibitem{hu2017stochastic} B. Hu, P. Seiler, and A. Rantzer. \href{https://proceedings.mlr.press/v65/hu17b.html}{A unified analysis of stochastic optimization methods using jump system theory and quadratic constraints}. COLT, PMLR 65, 1157--1189, 2017.
\bibitem{limuon} F. Huang, Y. Luo, and S. Chen. \href{https://arxiv.org/abs/2509.14562v5}{LiMuon: Light and fast Muon optimizer for large models}. arXiv:2509.14562, 2025, revised 2026.
\bibitem{mJGM} P. Jawanpuria, B. Garai, and B. Mishra. \href{https://arxiv.org/abs/2610.27747v1}{Constant step sizes for Muon-type spectral optimizers on strongly convex quadratics}. arXiv:2610.27747, 2026.
\bibitem{muonCode} K. Jordan and contributors. \href{https://github.com/KellerJordan/Muon/blob/f98f1cacc0263b04290753e32be8d498c1efc806/muon.py}{Muon reference implementation}, function \texttt{muon\_update}. Commit \texttt{f98f1ca}.
\bibitem{eJordan} K. Jordan, Y. Jin, V. Boza, J. You, F. Cesista, L. Newhouse, and J. Bernstein. \href{https://kellerjordan.github.io/posts/muon/}{Muon: An optimizer for hidden layers in neural networks}. Technical note, 8 Dec. 2024.
\bibitem{kns} H. Karimi, J. Nutini, and M. Schmidt. \href{https://arxiv.org/abs/1608.04636v4}{Linear convergence of gradient and proximal-gradient methods under the Polyak--\L{}ojasiewicz condition}. ECML PKDD, 2016. Revised 2020.
\bibitem{lkim} G. Y. Kim and M.-h. Oh. \emph{Convergence of Muon with Newton--Schulz}. ICLR, 2026. \href{https://arxiv.org/abs/2601.19156v1}{arXiv:2601.19156}.
\bibitem{kingma2015adam} D. P. Kingma and J. Ba. \href{https://arxiv.org/abs/1412.6980}{Adam: A method for stochastic optimization}. ICLR, 2015. arXiv:1412.6980.
\bibitem{kovalev2025trust} D. Kovalev. \href{https://arxiv.org/abs/2503.12645v2}{Understanding gradient orthogonalization for deep learning via non-Euclidean trust-region optimization}. arXiv:2503.12645, version 2 of Apr. 2025.
\bibitem{kovarik} Z. Kovarik. \href{https://doi.org/10.1137/0707031}{Some iterative methods for improving orthonormality}. SIAM Journal on Numerical Analysis 7, 386--389, 1970.
\bibitem{ePG} T. T.-K. Lau, Q. Long, and W. Su. \href{https://arxiv.org/abs/2505.21799v4}{PolarGrad: A class of matrix-gradient optimizers from a unifying preconditioning perspective}. arXiv:2505.21799, first posted May 2025, version 4 of Feb. 2026.
\bibitem{mLRP} L. Lessard, B. Recht, and A. Packard. \href{https://doi.org/10.1137/15M1009597}{Analysis and design of optimization algorithms via integral quadratic constraints}. SIAM Journal on Optimization 26, 57--95, 2016.
\bibitem{lessard2022csm} L. Lessard. \href{https://doi.org/10.1109/MCS.2022.3157115}{The analysis of optimization algorithms: A dissipativity approach}. IEEE Control Systems Magazine 42(3), 58--72, 2022.
\bibitem{li2026shampoo} H. Li, Y. Dong, and Z. Lin. \href{https://arxiv.org/abs/2601.07326v4}{Convergence rate analysis of the AdamW-style Shampoo: Unifying one-sided and two-sided preconditioning}. arXiv:2601.07326, 2026.
\bibitem{eLiHong} J. Li and M. Hong. \href{https://arxiv.org/abs/2502.02900v1}{A note on the convergence of Muon and further}. First version, Feb. 2025. Retitled \href{https://arxiv.org/abs/2502.02900v2}{A note on the convergence of Muon} in version 2.
\bibitem{li2026finite} M. Li and T. Tsuchiya. \href{https://arxiv.org/abs/2608.26288}{Muon with finite Newton--Schulz: The smoothing benefit in nonsmooth nonconvex optimization}. arXiv:2608.26288, 2026.
\bibitem{llitan} P. Li and V. Y. F. Tan. \emph{Last-iterate stationarity of Muon with finitely many Newton--Schulz iterations}. 2026. \href{https://arxiv.org/abs/2610.34158v2}{arXiv:2610.34158v2}.
\bibitem{eNor} Z. Li, L. Liu, C. Liang, W. Chen, and T. Zhao. \href{https://arxiv.org/abs/2510.05491}{NorMuon: Making Muon more efficient and scalable}. First posted Oct. 2025, arXiv:2510.05491. \href{https://proceedings.mlr.press/v306/li26dh.html}{ICML, 2026}.
\bibitem{eMoon} J. Liu et al. \href{https://arxiv.org/abs/2502.16982}{Muon is scalable for LLM training}. arXiv:2502.16982, Feb. 2025.
\bibitem{adamw} I. Loshchilov and F. Hutter. \href{https://arxiv.org/abs/1711.05101v3}{Decoupled weight decay regularization}. ICLR, 2019.
\bibitem{ma} J. Ma and D. Yarats. \href{https://arxiv.org/abs/1810.06801v4}{Quasi-hyperbolic momentum and Adam for deep learning}. ICLR, 2019.
\bibitem{mathlib} The mathlib Community. \href{https://doi.org/10.1145/3372885.3373824}{The Lean mathematical library}. CPP, 2020.
\bibitem{mMR} A. Megretski and A. Rantzer. \href{https://doi.org/10.1109/9.587335}{System analysis via integral quadratic constraints}. IEEE Transactions on Automatic Control 42, 819--830, 1997.
\bibitem{meng} S. Y. Meng, A. Orvieto, D. Y. Cao, and C. De Sa. \href{https://arxiv.org/abs/2406.05033v3}{Gradient descent on logistic regression with non-separable data and large step sizes}. arXiv:2406.05033, 2024, revised 2026.
\bibitem{moalemi2026passivity} S. Moalemi and J. R. Forbes. \href{https://arxiv.org/abs/2608.05492v1}{A passivity-based analysis of first-order momentum-based methods}. arXiv:2608.05492, 2026.
\bibitem{nagashima} S. Nagashima and H. Iiduka. \href{https://arxiv.org/abs/2601.19400v3}{Improved convergence rates of Muon optimizer for nonconvex optimization}. arXiv:2601.19400, 2026.
\bibitem{bNesterov} Y. Nesterov. \href{https://doi.org/10.1007/978-1-4419-8853-9}{Introductory Lectures on Convex Optimization: A Basic Course}. Kluwer, 2004.
\bibitem{polyPTA} D. Pasechnyuk-Vilensky and M. Tak\'a\v c. \href{https://arxiv.org/abs/2610.09912v2}{Two answers on heavy-ball dynamics}. arXiv:2610.09912, 2026.
\bibitem{polyPTB} D. Pasechnyuk-Vilensky and M. Tak\'a\v c. \href{https://arxiv.org/abs/2611.13584v1}{Exact (non-)accelerations of heavy-ball discretizations}. arXiv:2611.13584, 2026.
\bibitem{mPeng} H. Peng, H. Wang, and Y. Yu. \href{https://arxiv.org/abs/2609.39595v1}{Convergence of practical Muon with finite Newton--Schulz iterations and Nesterov momentum}. arXiv:2609.39595, 2026.
\bibitem{eScion} T. Pethick, W. Xie, K. Antonakopoulos, Z. Zhu, A. Silveti-Falls, and V. Cevher. \href{https://proceedings.mlr.press/v267/pethick25a.html}{Training deep learning models with norm-constrained LMOs}. ICML, PMLR 267, 49069--49104, 2025.
\bibitem{polyak} B. T. Polyak. \href{https://doi.org/10.1016/0041-5553(63)90382-3}{Gradient methods for the minimisation of functionals}. USSR Computational Mathematics and Mathematical Physics 3, 864--878, 1963.
\bibitem{rockafellar} R. T. Rockafellar. \href{https://doi.org/10.2140/pjm.1966.17.497}{Characterization of the subdifferentials of convex functions}. Pacific Journal of Mathematics 17, 497--510, 1966.
\bibitem{roy} A. Roy and S. Chakraborty. \href{https://arxiv.org/abs/2610.03306v1}{Training-loss guarantees for Muon with finite-step Newton--Schulz orthogonalization}. arXiv:2610.03306, 2026.
\bibitem{safaryan2021sign} M. Safaryan and P. Richt\'arik. \href{https://proceedings.mlr.press/v139/safaryan21a.html}{Stochastic sign descent methods: New algorithms and better theory}. ICML, PMLR 139, 9224--9234, 2021.
\bibitem{sato2025critical} N. Sato, H. Naganuma, and H. Iiduka. \href{https://arxiv.org/abs/2507.01598v5}{Convergence bound and critical batch size of Muon optimizer}. arXiv:2507.01598, first posted July 2025, version 5 of June 2026.
\bibitem{scherer2021synthesis} C. Scherer and C. Ebenbauer. \href{https://doi.org/10.1137/21M1398598}{Convex synthesis of accelerated gradient algorithms}. SIAM Journal on Control and Optimization 59(6), 4615--4645, 2021. \href{https://arxiv.org/abs/2102.06520}{arXiv:2102.06520}.
\bibitem{sfyraki2025lions} M.-E. Sfyraki and J.-K. Wang. \href{https://arxiv.org/abs/2506.04192v4}{Lions and Muons: Optimization via stochastic Frank--Wolfe under heavy-tailed noise}. arXiv:2506.04192, 2025, revised 2026.
\bibitem{swiglu} N. Shazeer. \href{https://arxiv.org/abs/2002.05202}{GLU variants improve transformer}. arXiv:2002.05202, 2020.
\bibitem{shen2025muon} W. Shen, R. Huang, M. Huang, C. Shen, and J. Zhang. \href{https://arxiv.org/abs/2505.23737v3}{On the convergence analysis of Muon}. arXiv:2505.23737, 2025, revised 2026.
\bibitem{shulgin} E. Shulgin, S. AlRashed, P. Richt\'arik, and F. Orabona. \href{https://proceedings.mlr.press/v300/shulgin26a.html}{Beyond the ideal: Analyzing the inexact Muon update}. AISTATS, PMLR 300, 5167--5175, 2026.
\bibitem{shulginPolar} E. Shulgin, S. Laing, A. Orvieto, and P. Richt\'arik. \href{https://arxiv.org/abs/2610.30280v1}{A quadratic lens on Muon's polar update: Benefits, pitfalls, and the role of Newton--Schulz}. arXiv:2610.30280, 2026.
\bibitem{taoLower} H. Tao, D. Yu, D. Zou, and L. Zhang. \href{https://arxiv.org/abs/2611.41906}{When and why Muon wins: A complexity-theoretic separation from SGD}. arXiv:2611.41906, 2026.
\bibitem{taylor2017pep} A. B. Taylor, J. M. Hendrickx, and F. Glineur. \href{https://doi.org/10.1007/s10107-016-1009-3}{Smooth strongly convex interpolation and exact worst-case performance of first-order methods}. Mathematical Programming 161, 307--345, 2017.
\bibitem{taylorComposite} A. B. Taylor, J. M. Hendrickx, and F. Glineur. \href{https://doi.org/10.1137/16M108104X}{Exact worst-case performance of first-order methods for composite convex optimization}. SIAM Journal on Optimization 27, 1283--1313, 2017. \href{https://arxiv.org/abs/1512.07516v4}{Corrected Theorem~3.10, 2019}.
\bibitem{taylor2018lyapunov} A. Taylor, B. Van Scoy, and L. Lessard. \href{https://proceedings.mlr.press/v80/taylor18a.html}{Lyapunov functions for first-order methods: Tight automated convergence guarantees}. ICML, PMLR 80, 4897--4906, 2018.
\bibitem{eTuddenham} M. Tuddenham, A. Pr\"ugel-Bennett, and J. Hare. \href{https://arxiv.org/abs/2202.07052}{Orthogonalising gradients to speed up neural network optimisation}. arXiv:2202.07052, 2022.
\bibitem{upadhyaya2025lyapunov} M. Upadhyaya, S. Banert, A. B. Taylor, and P. Giselsson. \href{https://doi.org/10.1007/s10107-024-02061-8}{Automated tight Lyapunov analysis for first-order methods}. Mathematical Programming 209, 133--170, 2025.
\bibitem{vaswani2017attention} A. Vaswani, N. Shazeer, N. Parmar, J. Uszkoreit, L. Jones, A. N. Gomez, \L. Kaiser, and I. Polosukhin. \href{https://arxiv.org/abs/1706.03762}{Attention is all you need}. Advances in Neural Information Processing Systems 30, 2017.
\bibitem{attentionGauge} H. Wang and K. Wang. \href{https://proceedings.mlr.press/v282/wang26a.html}{Complete characterization of gauge symmetries in transformer architectures}. PMLR 282, 2026.
\bibitem{wang2026practical} H. Wang, Y. Wu, M. Liwang, X. Yi, and Y. Hong. \href{https://arxiv.org/abs/2609.33152v1}{Convergence of practical Muon}. arXiv:2609.33152, 2026.
\bibitem{wangarch} Y. Wang. \href{https://arxiv.org/abs/2606.23364v1}{Convergence of gradient descent for general neural network architectures beyond the NTK regime}. arXiv:2606.23364, 2026.
\bibitem{wells} J. C. Wells. \href{https://doi.org/10.4310/jdg/1214431488}{Differentiable functions on Banach spaces with Lipschitz derivatives}. Journal of Differential Geometry 8, 135--152, 1973.
\bibitem{willems1972} J. C. Willems. \href{https://doi.org/10.1007/BF00276493}{Dissipative dynamical systems. Part I. General theory}. Archive for Rational Mechanics and Analysis 45, 321--351, 1972.
\bibitem{xie2026noise} X. Xie. \href{https://arxiv.org/abs/2609.32861}{Muon under gradient noise and the limits of orthogonalization near optima}. arXiv:2609.32861, 2026.
\bibitem{lopt} G. Yuan. \emph{OptMuon: Closed-loop orthogonalized momentum methods for stochastic optimization with zero-noise optimality}. 2026. \href{https://arxiv.org/abs/2606.08783v2}{arXiv:2606.08783}.
\bibitem{zames} G. Zames and P. L. Falb. \href{https://doi.org/10.1137/0306007}{Stability conditions for systems with monotone and slope-restricted nonlinearities}. SIAM Journal on Control 6, 89--108, 1968.
\bibitem{rms} B. Zhang and R. Sennrich. \href{https://arxiv.org/abs/1910.07467}{Root mean square layer normalization}. NeurIPS, 2019.
\bibitem{zhanghager} H. Zhang and W. W. Hager. \href{https://doi.org/10.1137/S1052623403428208}{A nonmonotone line search technique and its application to unconstrained optimization}. SIAM Journal on Optimization 14, 1043--1056, 2004.
\bibitem{zhanghong} J. Zhang and M. Hong. \href{https://arxiv.org/abs/2010.03194v2}{First-order algorithms without Lipschitz gradient: A sequential local optimization approach}. \href{https://doi.org/10.1287/ijoo.2021.0029}{INFORMS Journal on Optimization 6, 118--136, 2024}. Numbering follows arXiv:2010.03194v2, 2024.
\bibitem{mRow} J. Zhang and T. Lin. \href{https://arxiv.org/abs/2609.39114v1}{The row normalization puzzle in Muon}. arXiv:2609.39114, 2026.
\bibitem{eAdaGo} M. Zhang, Y. Liu, and H. Schaeffer. \href{https://arxiv.org/abs/2509.02981v2}{AdaGrad meets Muon: Adaptive stepsizes for orthogonal updates}. arXiv:2509.02981, Sept. 2025.
\end{thebibliography}

\endgroup
\end{document}